\documentclass[10pt,twocolumn,letterpaper]{article}
\usepackage[pagenumbers]{cvpr}

\usepackage{capt-of}
\xspaceaddexceptions{\% ]}
\usepackage{booktabs}

\usepackage{colortbl}

\usepackage{catchfile}
\newcommand{\qeLayers}{64\xspace} %
\newcommand{\qeBlocks}{27\xspace} %
\newcommand{\qvLayers}{36\xspace} %
\newcommand{\qvBlocks}{27\xspace} %
\newcommand{\ivLayers}{36\xspace} %
\newcommand{\ivBlocks}{24\xspace} %
\newcommand{\gmLayers}{48\xspace} %
\newcommand{\qnLayers}{32\xspace} %
\newcommand{\qnBlocks}{27\xspace} %
\newcommand{\qvTapOne}{8\xspace} %
\newcommand{\qvTapTwo}{16\xspace} %
\newcommand{\qvTapThree}{24\xspace} %
\newcommand{\gmPatch}{48\xspace} %
\newcommand{\ivTile}{448\xspace} %
\newcommand{\ivTokens}{256\xspace} %
\newcommand{\nPopePres}{1{,}351\xspace} %
\newcommand{\nPopeAbs}{1{,}500\xspace} %
\newcommand{\nPopeImg}{500\xspace} %
\newcommand{\nUnits}{400\xspace} %
\newcommand{\nUnitsNat}{400\xspace} %
\newcommand{\nUnitsFace}{400\xspace} %
\newcommand{\qtBlocks}{32\xspace} %
\newcommand{\qtLayers}{28\xspace} %
\newcommand{\qtGlobalCount}{4\xspace} %
\newcommand{\pgBlocks}{27\xspace} %
\newcommand{\pgLayers}{26\xspace} %
\newcommand{\aeThreeUnits}{400\xspace} %
\newcommand{\aeFourUnits}{200\xspace} %
\newcommand{\llBlocks}{24\xspace} %
\newcommand{\llLayers}{32\xspace} %
\newcommand{\llUnits}{200\xspace} %
\newcommand{\natAreaLo}{0.15\xspace} %
\newcommand{\natAreaHi}{25\xspace} %
\newcommand{\natLenLo}{4\xspace} %
\newcommand{\natLenHi}{10\xspace} %
\newcommand{\natMinDf}{2\xspace} %
\newcommand{\faceMinImgs}{20\xspace} %
\newcommand{\facePerPerson}{8\xspace} %
\newcommand{\faceFracLo}{4\xspace} %
\newcommand{\faceFracHi}{12\xspace} %
\newcommand{\efPopeImg}{300\xspace} %
\newcommand{\ivDecImages}{500\xspace} %
\newcommand{\eFourUnits}{200\xspace} %
\newcommand{\eFourGridUnits}{150\xspace} %
\newcommand{\eFourBlocks}{16\xspace} %
\newcommand{\eFourLayers}{42\xspace} %
\newcommand{\genItems}{200\xspace} %
\newcommand{\attnWordBlockLo}{16\xspace} %
\newcommand{\attnWordBlockHi}{19\xspace} %
\newcommand{\attnFaceBlockLo}{20\xspace} %
\newcommand{\attnFaceBlockHi}{26\xspace} %
\newcommand{\earlyWordBlockLo}{6\xspace} %
\newcommand{\earlyWordBlockHi}{9\xspace} %
\newcommand{\attnUnits}{400\xspace} %
\newcommand{\attnUnitsFirst}{200\xspace} %
\newcommand{\qvAttnJac}{0.42\xspace} %
\newcommand{\qnAttnJac}{0.49\xspace} %
\newcommand{\attnObjBlockLo}{15\xspace} %
\newcommand{\attnObjBlockHi}{17\xspace} %
\newcommand{\attnObjProbes}{546\xspace} %
\newcommand{\cutEarlyLo}{6\xspace} %
\newcommand{\cutEarlyHi}{9\xspace} %
\newcommand{\cutWinLo}{16\xspace} %
\newcommand{\cutWinHi}{19\xspace} %
\newcommand{\cutLateLo}{20\xspace} %
\newcommand{\cutLateHi}{23\xspace} %
\newcommand{\qvCutWinGap}{0.32\xspace} %
\newcommand{\qvCutWinFree}{0.55\xspace} %
\newcommand{\qvCutDel}{0.875\xspace} %
\newcommand{\qvCutOcc}{0.240\xspace} %
\newcommand{\qnCutWinGap}{0.23\xspace} %
\newcommand{\qnCutWinFree}{0.35\xspace} %
\newcommand{\qnCutDel}{0.710\xspace} %
\newcommand{\qnCutOcc}{0.245\xspace} %
\newcommand{\cutOtherMax}{0.11\xspace} %
\newcommand{\cutNative}{1.000\xspace} %
\newcommand{\abOneMaxDiff}{0.005\xspace} %
\newcommand{\abTwoMaxAbs}{0.04\xspace} %
\newcommand{\abTwoProbes}{258\xspace} %
\newcommand{\fmN}{200\xspace} %
\newcommand{\hcQtGap}{0.84\xspace} %
\newcommand{\spAN}{1{,}000\xspace} %
\newcommand{\spAGR}{0.96\xspace} %
\newcommand{\spKK}{48\xspace} %
\newcommand{\hbJacHi}{0.08\xspace} %
\newcommand{\cdGFLo}{0.99\xspace} %
\newcommand{\wnQvWordLo}{17\xspace} %
\newcommand{\wnQvWordHi}{18\xspace} %
\newcommand{\spCalN}{50\xspace} %
\newcommand{\acqQvWord}{17\xspace} %

\newcommand{\lyOtherLo}{0.91\xspace}
\newcommand{\lyOtherHi}{0.99\xspace}

\newcommand{\koLateGR}{0.90\xspace}

\newcommand{\koMidGF}{0.93\xspace}

\newcommand{\koN}{200\xspace}

\newcommand{\clCtlMax}{0.20\xspace}

\newcommand{\clFFMinGap}{0.2\xspace}

\newcommand{\clSwapTextRLo}{0.62\xspace}
\newcommand{\clSwapTextRHi}{0.77\xspace}

\newcommand{\clPrBudLo}{11\xspace}
\newcommand{\clPrBudMid}{22\xspace}

\newcommand{\clPrN}{1000\xspace}

\newcommand{\clPrQvFvBase}{48.1\xspace}
\newcommand{\clPrQvFvRaware}{59.1\xspace}

\newcommand{\clPrPgFvGain}{4.0\xspace}

\newcommand{\cpKWord}{eight\xspace}

\newcommand{\lyN}{300\xspace}
\newcommand{\lyKLo}{32\xspace}
\newcommand{\lyKHi}{96\xspace}

\newcommand{\lyBoot}{2{,}000\xspace}

\newcommand{\clRrFvLo}{5.7\xspace}

\newcommand{\fmThrWord}{one half\xspace}
\newcommand{\exThrWord}{one half\xspace}
\newcommand{\koThrWord}{one half\xspace}
\newcommand{\foChance}{250\xspace}
\newcommand{\koMidLo}{8\xspace}
\newcommand{\koMidHi}{15\xspace}
\newcommand{\koWinEnd}{19\xspace}

\newcommand{\hoSmallN}{200\xspace}

\newcommand{\etnFvBase}{46.5\xspace}%
\newcommand{\etnFvRes}{58.3\xspace}%
\newcommand{\etnFvOwn}{56.0\xspace}%
\newcommand{\etnFvRing}{46.1\xspace}%
\newcommand{\etnFvGain}{11.8\xspace}%
\newcommand{\etnDivBase}{61.5\xspace}%
\newcommand{\etnDivRes}{64.9\xspace}%
\newcommand{\etnDivOwn}{66.8\xspace}%
\newcommand{\etnDivRing}{60.8\xspace}%
\newcommand{\etnCdBase}{48.6\xspace}%
\newcommand{\etnCdRes}{59.0\xspace}%
\newcommand{\etnCdOwn}{57.0\xspace}%
\newcommand{\etnCdRing}{48.4\xspace}%
\newcommand{\etnN}{5{,}000\xspace}%
\newcommand{\etnDense}{84.3\xspace}%
\newcommand{\roFv}{2.3\xspace}%
\newcommand{\roFvCI}{[1.2, 3.5]\xspace}%
\newcommand{\roCd}{2.0\xspace}%
\newcommand{\roCdCI}{[0.9, 3.2]\xspace}%
\newcommand{\roDiv}{1.9\xspace}%
\newcommand{\roDivCI}{[$-$2.9, $-$1.0]\xspace}%
\newcommand{\rsDivQ}{1.26\xspace}%
\newcommand{\ttFvGain}{7.9\xspace}%
\newcommand{\ttCdGain}{6.3\xspace}%
\newcommand{\ttDivGain}{0.6\xspace}%
\newcommand{\tnDivGain}{1.5\xspace}%
\newcommand{\tnCdGain}{2.3\xspace}%
\newif\ifetnine\etninetrue%
\newcommand{\rfCopyN}{1{,}000\xspace}%
\newcommand{\rsMaxRatio}{1.7\xspace}%
\newcommand{\cqNine}{0.55\xspace}%
\newcommand{\cqTwoSeven}{0.10\xspace}%
\newcommand{\cqRelDiff}{1.1\xspace}%
\newcommand{\cqClipMax}{0.25\xspace}%
\newcommand{\etnOverMs}{16\xspace}%
\newcommand{\etnAnsMs}{106\xspace}%
\newcommand{\etnGpu}{H100\xspace}%
\newcommand{\kcKa}{32\xspace}%
\newcommand{\kcGa}{0.91\xspace}%
\newcommand{\cpBAHi}{0.21\xspace}%
\newcommand{\swMid}{0.38\xspace}%
\newcommand{\swComp}{0.03\xspace}%
\newcommand{\swLate}{0.02\xspace}%
\newcommand{\dtGain}{12.5\xspace}%
\newcommand{\vmGain}{4.3\xspace}%
\newcommand{\detShareLo}{77\xspace}%
\newcommand{\detShareHi}{90\xspace}%
\newcommand{\detFvRo}{+2.9\xspace}%
\newcommand{\detFvRoCI}{[1.9, 4.1]\xspace}%
\newcommand{\detMs}{30\xspace}%
\newcommand{\hrN}{200\xspace}%
\newcommand{\hrOwnFa}{48\xspace}%
\newcommand{\hrOwnFb}{72\xspace}%
\newcommand{\hrGF}{0.98\xspace}%
\newcommand{\hrGR}{0.85\xspace}%
\newcommand{\rpN}{200\xspace}%
\newcommand{\rpNbg}{100\xspace}%
\newcommand{\rpBg}{45\xspace}%
\newcommand{\rpWord}{88\xspace}%
\newcommand{\rpNull}{27\xspace}%
\newcommand{\rcAPredPct}{2.0\xspace}%
\newcommand{\rcADelPct}{55.5\xspace}%
\newcommand{\utPredMaxPts}{1.1\xspace}%
\newcommand{\clPrNfmt}{1{,}000\xspace}%
\newcommand{\cbMeanMax}{0.4\xspace}%
\newcommand{\soObjN}{200\xspace}%
\newcommand{\soObjGP}{1.31 [1.06, 1.70]\xspace}%
\newcommand{\soObjGR}{1.23 [0.97, 1.61]\xspace}%

\newcommand{\tabInputCaption}{\textbf{Deleting a content's tokens at the language model's input leaves more of it than occluding its pixels wherever the content has already reached other tokens.} Entries are retention (\cref{eq:retention}) with 95\% bootstrap intervals, on the POPE presence gap for objects and on four-way naming for words and faces. A dash is a cell we did not measure (objects on Qwen2.5-VL-7B, PaliGemma-2-3B and LLaVA-1.5-7B); Qwen3.5-27B's object and face cells use \tbQtObjImg POPE images and \tbQtFaceImg face images of \tbQtFacePeople people. Mistral-24B is Mistral-Small-3.1-24B. These are the depth-sweep images, a different sample from \cref{tab:spot}.}

\newcommand{\tabSpotCaption}{\textbf{A rule frozen after calibration on \spCalN images removes a word on unseen images in all six copying encoders, and it transfers across model and content.} Rates for the unmodified model (grey), after own-token deletion, after deleting the own tokens with the rule's $k$ readers (score window in the listed encoder blocks), and after pixel occlusion. $G$ (\cref{eq:gap}) is the share of the gap between own-token deletion and occlusion that the readers close, with its 95\% bootstrap interval for four-way naming; ctl.\ is the largest four-way $G$ of the nearest tokens, random tokens and a decoy's readers at the same $k$; alone is the writing rate with every image token but the readers deleted. Free-form $G$ is printed where own-token deletion leaves the word written on at least \clFFMinGap more of the images than occlusion. $^{a}$Qwen3-VL-8B's signs rule. $^{b}$PaliGemma-2's signs rule. $^{c}$The model's own signs rule on another content.}

\newcommand{\tabTransplantCaption}{\textbf{Reader states carry the word's identity.} Share of held-out images whose four-way answer is word B, among the $n$ images where deleting word A's own tokens left A named; A's own tokens stay deleted. Swapped: A's readers take the B twin's or another photograph's reader states for B, or as many random twin tokens as readers take the B twin's states. Alone: every other image token is deleted and A's readers hold the twin's or the occluded image's states. Chance is one in four.}

\newcommand{\ciOverImages}{95\% bootstrap interval over images\xspace}
\newcommand{\figReadersCaption}{\textbf{In Qwen3-VL-8B a printed word on a held-out sign is copied into \spKK reader tokens, most of them away from the sign, which a rule selects from one unmodified forward pass; deleting the readers with the word's own tokens removes the word, deleting as many nearest tokens does not, and keeping only the readers keeps it more often than keeping every other image token.} Left, the held-out image under its token grid; ink outline, the word's tokens; vermilion, the readers chosen by the rule frozen on \spCalN calibration images; dashed box, tokens within two cells of the sign. Right, every image token at the language model's input under each intervention; hollow, replaced by the ADE20K mean (pixels unchanged); blue, the nearest tokens. Quoted answers are free-form replies on this image. The numbers below them count the \spAN held-out signs on which the model writes the word in free form and on which it picks the word among four options (four-way, chance \foChance), each with its \ciOverImages; the line under the image gives the same with nothing deleted.}
\newcommand{\figLayoutCaption}{\textbf{The encoder places a word's copy by the sign's box and whether it holds letters, whichever word is written.} Each row names what the box held when the frozen rule chose the readers on the same background; the axis is the share of the free-form gap closed when those readers are deleted with the sign's own tokens, running from own-token deletion to pixel occlusion. Filled vermilion, letters in the box; open blue, no letters; open grey, random tokens; open black, the word's own readers. Four copying encoders (marker shape), \lyN held-out signs each, at each model's frozen budget (\lyKLo--\lyKHi tokens); lines are 95\% intervals over \lyBoot image-bootstrap resamples.}
\newcommand{\figDepthCaption}{\textbf{A word leaves its own tokens inside the vision encoder in the copying encoders (top four rows) and in the language model in the others, in every model after it has formed in its own tokens, and the face leaves after the word.} Encoder blocks (tinted) and language-model layers (outlined) are drawn to scale and joined at the language model's input (black line). Open circle, the first depth at which a linear probe on the content's own tokens identifies it with normalised accuracy, $(a-1/4)/(3/4)$ for four-way accuracy $a$, of at least \fmThrWord (\fmN images per content). Box, the adjacent measured depths between which naming retention first reaches \exThrWord when the content's own tokens are deleted from that depth on (dot, the window's centre). Vermilion, printed word; blue, face. An arrow ending at the input marks a face whose retention after deletion of its own tokens at the input is still below \exThrWord (value printed), so that face is still in its own tokens there.}
\newcommand{\figKnockCaption}{\textbf{On Qwen3-VL-8B the encoder writes the copy from the middle of the encoder on.} Each bar marks the encoder blocks, drawn to scale, in which every patch outside the word is forbidden to attend to the word's patches; every row but the black one also deletes the word's own tokens at the input. The axis is $G$ (\cref{eq:gap}), running from own-token deletion to pixel occlusion; dot, four-way naming with its 95\% paired bootstrap interval over \koN held-out signs; ring, free form. Vermilion, $G$ of at least \koThrWord. Blue line, where the word leaves its own tokens; tint, the rule's window.}

\newcommand{\tabKcurveCaption}{\textbf{On held-out images the readers close the four-way gap as the budget grows, while the controls stay low at every budget.} Four-way $G$ (\cref{eq:gap}) when $k$ readers, the $k$ nearest tokens, $k$ random tokens or a decoy's $k$ readers are deleted with the content's own tokens. Every curve uses the model's frozen signs rule at each budget; brackets give four-way accuracy after own-token deletion and after occlusion.}

\newcommand{\figPruneFRCaption}{\textbf{A FastV-style ranking keeps fewer of a photograph's text readers than random selection, and reserving a quarter of the budget for them lifts it on TextVQA from \clPrQvFvBase to \clPrQvFvRaware at the smallest budget on Qwen3-VL-8B.} Top, accuracy on \clPrN validation questions of each base pruner (hollow) and with a quarter of its budget reserved for the rule's readers (vermilion); whiskers, paired 95\% bootstrap intervals of the gain. Bottom, share of the \spKK readers each base pruner keeps; grey, the share a random selection keeps.}

\renewcommand{\tabInputCaption}{\textbf{Token deletion and pixel occlusion at the language-model input.} Retention (\cref{eq:retention}) is 1 unmodified and 0 at chance, with 95\% bootstrap intervals, for POPE presence of objects and four-way naming of words and faces.}
\renewcommand{\tabSpotCaption}{\textbf{The frozen rule on held-out images.} +readers also deletes the readers, alone keeps only them, ctl.\ is the best control's $G$, and reg./img.\ counts region and image tokens. Dots mark free-form gaps under \clFFMinGap. Signs number \spAN per model, or \hoSmallN for Qwen3.5-27B, Mistral-24B, the models that do not copy and panel (b).}
\renewcommand{\tabKcurveCaption}{\textbf{Four-way $G$ against the budget $k$.} On held-out images we deleted the content's own tokens and $k$ readers, nearest tokens, random tokens or readers of a decoy, a same-shaped region elsewhere. Parentheses give four-way accuracies after own-token deletion and occlusion.}
\renewcommand{\tabTransplantCaption}{\textbf{Activation patching of word identity into the readers.} Share of four-way answers naming B where own-token deletion left A named. B's states come from a twin image with B on A's background or $^{\dagger}$another photograph; alone keeps only the readers, holding the twin's or the occluded image's states.}
\newcommand{\rfourfig}[4]{%
  \IfFileExists{figures/#1_r4.pdf}{\IfFileExists{figures/#1_r4_caption.tex}{%
    \includegraphics[width=#4]{figures/#1_r4.pdf}%
    \CatchFileDef{\rfourcaptext}{figures/#1_r4_caption.tex}{}\caption[]{\rfourcaptext}}{%
    \includegraphics[width=#4]{#2}\caption[]{#3}}}{%
    \includegraphics[width=#4]{#2}\caption[]{#3}}}
\newcommand{\rfourhas}[3]{\IfFileExists{figures/#1_r4.pdf}{\IfFileExists{figures/#1_r4_caption.tex}{#2}{#3}}{#3}}

\newcommand{\SuppHRFivePeople}{62\xspace}
\newcommand{\SuppHRFiveFaces}{400\xspace}

\newcommand{\SuppHNineRows}{InternVL3.5-8B & words & dec.\ 2 & 0.04 [-0.01, 0.10] & 0.29 [0.19, 0.38] \\
InternVL3.5-8B & words & dec.\ 3 & 0.69 [0.63, 0.74] & 0.89 [0.84, 0.94] \\
InternVL3.5-8B & words & dec.\ 4 & 0.68 [0.62, 0.74] & 0.91 [0.86, 0.95] \\
InternVL3.5-8B & words & dec.\ 8 & 0.85 [0.80, 0.89] & 0.99 [0.97, 1.00] \\
InternVL3.5-8B & words & dec.\ 12 & 0.97 [0.95, 0.99] & 1.00 [1.00, 1.00] \\
InternVL3.5-8B & words & dec.\ 14 & -- & 1.00 [1.00, 1.00] \\
InternVL3.5-8B & words & dec.\ 16 & 1.00 [0.99, 1.00] & 1.00 [1.00, 1.00] \\
\addlinespace
InternVL3.5-8B & faces & dec.\ 2 & 0.12 [-0.05, 0.30] & 0.06 [-0.20, 0.36] \\
InternVL3.5-8B & faces & dec.\ 3 & -- & 0.07 [-0.19, 0.38] \\
InternVL3.5-8B & faces & dec.\ 4 & 0.11 [-0.06, 0.28] & 0.12 [-0.15, 0.44] \\
InternVL3.5-8B & faces & dec.\ 8 & 0.10 [-0.07, 0.27] & 0.12 [-0.17, 0.44] \\
InternVL3.5-8B & faces & dec.\ 12 & 0.21 [0.05, 0.35] & 0.17 [-0.09, 0.50] \\
InternVL3.5-8B & faces & dec.\ 14 & 0.57 [0.42, 0.71] & 0.62 [0.36, 0.95] \\
InternVL3.5-8B & faces & dec.\ 16 & 0.75 [0.65, 0.85] & 0.75 [0.58, 0.94] \\
\addlinespace
InternVL3.5-8B & objects & dec.\ 2 & 0.32 [0.28, 0.35] & 0.00 [0.00, 0.00] \\
InternVL3.5-8B & objects & dec.\ 3 & -- & 0.00 [0.00, 0.00] \\
InternVL3.5-8B & objects & dec.\ 4 & 0.31 [0.27, 0.35] & 0.00 [0.00, 0.00] \\
InternVL3.5-8B & objects & dec.\ 8 & 0.31 [0.27, 0.35] & 0.00 [0.00, 0.00] \\
InternVL3.5-8B & objects & dec.\ 12 & -- & 0.00 [0.00, 0.01] \\
InternVL3.5-8B & objects & dec.\ 14 & -- & 0.25 [0.21, 0.29] \\
InternVL3.5-8B & objects & dec.\ 16 & 0.88 [0.84, 0.91] & 0.69 [0.63, 0.74] \\
\addlinespace
Gemma-4-12B & words & dec.\ 10 & 0.07 [0.01, 0.14] & 0.13 [0.04, 0.22] \\
Gemma-4-12B & words & dec.\ 12 & 0.51 [0.45, 0.57] & 0.63 [0.54, 0.71] \\
Gemma-4-12B & words & dec.\ 16 & 0.90 [0.86, 0.93] & 0.86 [0.79, 0.91] \\
Gemma-4-12B & words & dec.\ 20 & 0.99 [0.98, 1.00] & 0.99 [0.97, 1.00] \\
Gemma-4-12B & words & dec.\ 22 & -- & 0.99 [0.97, 1.01] \\
Gemma-4-12B & words & dec.\ 24 & 1.00 [1.00, 1.01] & 1.00 [0.98, 1.02] \\
\addlinespace
Gemma-4-12B & faces & dec.\ 10 & -- & -0.05 [-0.25, 0.15] \\
Gemma-4-12B & faces & dec.\ 12 & 0.06 [-0.07, 0.19] & -0.04 [-0.23, 0.16] \\
Gemma-4-12B & faces & dec.\ 16 & 0.04 [-0.09, 0.16] & -0.05 [-0.24, 0.12] \\
Gemma-4-12B & faces & dec.\ 20 & 0.16 [0.01, 0.31] & 0.05 [-0.14, 0.27] \\
Gemma-4-12B & faces & dec.\ 22 & 0.45 [0.29, 0.59] & 0.36 [0.15, 0.58] \\
Gemma-4-12B & faces & dec.\ 24 & 0.81 [0.71, 0.90] & 0.84 [0.65, 0.99] \\
\addlinespace
Gemma-4-12B & objects & dec.\ 10 & -- & 0.00 [0.00, 0.00] \\
Gemma-4-12B & objects & dec.\ 12 & 0.30 [0.26, 0.33] & 0.00 [0.00, 0.00] \\
Gemma-4-12B & objects & dec.\ 16 & 0.32 [0.28, 0.35] & 0.00 [-0.01, 0.00] \\
Gemma-4-12B & objects & dec.\ 20 & 0.37 [0.34, 0.41] & 0.00 [0.00, 0.01] \\
Gemma-4-12B & objects & dec.\ 22 & -- & 0.00 [-0.01, 0.01] \\
Gemma-4-12B & objects & dec.\ 24 & 0.91 [0.88, 0.93] & 0.67 [0.62, 0.72] \\}
\newcommand{\SuppHNineIvlWordWin}{dec.\ 2$\to$dec.\ 3\xspace}
\newcommand{\SuppHNineIvlFaceWin}{dec.\ 12$\to$dec.\ 14\xspace}
\newcommand{\SuppHNineIvlObjWin}{dec.\ 14$\to$dec.\ 16\xspace}
\newcommand{\SuppHNineGmWordWin}{dec.\ 10$\to$dec.\ 12\xspace}
\newcommand{\SuppHNineGmFaceWin}{dec.\ 22$\to$dec.\ 24\xspace}
\newcommand{\SuppHNineGmObjWin}{dec.\ 22$\to$dec.\ 24\xspace}
\newcommand{\SuppHNineUnits}{200\xspace}
\newcommand{\SuppHNinePeople}{60\xspace}
\newcommand{\SuppHNineIvlObjMax}{0.00\xspace}
\newcommand{\SuppHNineIvlObjThrough}{dec.\ 12\xspace}
\newcommand{\SuppHNineIvlObjCont}{0.32\xspace}
\newcommand{\SuppHNineIvlObjContAt}{dec.\ 2\xspace}
\newcommand{\SuppHNineGmObjMax}{0.00\xspace}
\newcommand{\SuppHNineGmObjThrough}{dec.\ 22\xspace}
\newcommand{\SuppHNineGmObjCont}{0.37\xspace}
\newcommand{\SuppHNineGmObjContAt}{dec.\ 20\xspace}
\newcommand{\SuppHNewInRows}{Gemma-4-31B & words & name & -0.02 [-0.10, 0.06] & -0.03 [-0.10, 0.05] & +0.01 [-0.07, +0.09] & dec.\ 12$\to$dec.\ 16 & 0.37 \\
Gemma-4-31B & faces & name & -0.05 [-0.17, 0.07] & 0.00 [-0.12, 0.13] & -0.05 [-0.12, +0.01] & dec.\ 24$\to$dec.\ 32 & 1.00 \\
Gemma-4-31B & objects & gap & 0.43 [0.37, 0.48] & 0.15 [0.11, 0.20] & +0.27 [+0.22, +0.33] & dec.\ 24$\to$dec.\ 32 & 1.00 \\
Mistral-Small-3.1-24B & words & name & 0.95 [0.92, 0.98] & -0.01 [-0.09, 0.07] & +0.97 [+0.88, +1.05] & enc.\ 23$\to$dec.\ input & 0.87 \\
Mistral-Small-3.1-24B & faces & name & 0.08 [-0.15, 0.24] & 0.01 [-0.17, 0.20] & +0.06 [-0.05, +0.18] & dec.\ 12$\to$dec.\ 16 & 0.95 \\
Mistral-Small-3.1-24B & objects & gap & 0.54 [0.48, 0.60] & 0.24 [0.18, 0.30] & +0.30 [+0.24, +0.36] & $\le$ dec.\ input & 0.92 \\
Qwen3.8-27B & words & name & -- & -- & -- & dec.\ 8$\to$dec.\ 16 & 0.84 \\
Qwen3.8-27B & faces & name & -- & -- & -- & dec.\ 24$\to$dec.\ 32 & 1.00 \\
Qwen3.5-27B & words & name & 0.59 [0.50, 0.67] & -0.08 [-0.15, -0.01] & +0.67 [+0.57, +0.75] & enc.\ 26$\to$dec.\ input & 0.71 \\
Qwen3.5-27B & faces & name & -- & -- & -- & $>$ dec.\ input & -- \\}
\newcommand{\SuppHNewCurveRows}{Gemma-4-31B & words & 200 & \parbox[t]{\linewidth}{\raggedright\strut dec.~input~-0.02; dec.~4~-0.01; dec.~8~0.16; dec.~12~0.48; dec.~16~0.52; dec.~24~0.86; dec.~32~1.00; dec.~40~1.00; dec.~48~1.00\strut} \\
Gemma-4-31B & faces & 60 & \parbox[t]{\linewidth}{\raggedright\strut dec.~input~-0.05; dec.~4~0.01; dec.~8~0.01; dec.~12~0.02; dec.~16~0.02; dec.~24~0.07; dec.~32~0.98; dec.~40~1.00; dec.~48~1.00\strut} \\
Gemma-4-31B & objects & 200 & \parbox[t]{\linewidth}{\raggedright\strut dec.~input~0.43; dec.~4~0.35; dec.~8~0.36; dec.~12~0.38; dec.~16~0.38; dec.~24~0.42; dec.~32~0.96; dec.~40~1.00; dec.~48~1.00\strut} \\
Mistral-Small-3.1-24B & words & 200 & \parbox[t]{\linewidth}{\raggedright\strut enc.~4~-0.01; enc.~8~0.02; enc.~12~0.01; enc.~16~0.01; enc.~20~-0.01; enc.~23~0.45; dec.~input~0.95; dec.~4~0.97; dec.~8~1.00; dec.~12~1.00; dec.~16~1.00; dec.~20~1.00; dec.~24~1.00; dec.~32~1.00\strut} \\
Mistral-Small-3.1-24B & faces & 60 & \parbox[t]{\linewidth}{\raggedright\strut enc.~4~0.01; enc.~8~0.01; enc.~12~0.01; enc.~16~0.01; enc.~20~0.00; enc.~23~-0.03; dec.~input~0.08; dec.~4~0.08; dec.~8~0.16; dec.~12~0.34; dec.~16~0.91; dec.~20~1.00; dec.~24~1.00; dec.~32~1.00\strut} \\
Mistral-Small-3.1-24B & objects & 200 & \parbox[t]{\linewidth}{\raggedright\strut dec.~input~0.54; dec.~4~0.58; dec.~8~0.57; dec.~12~0.63; dec.~16~0.95; dec.~20~1.00; dec.~24~1.00; dec.~32~1.00\strut} \\
Qwen3.8-27B & words & 200 & \parbox[t]{\linewidth}{\raggedright\strut dec.~input~0.10; dec.~8~0.16; dec.~16~0.54; dec.~24~0.76; dec.~32~0.97; dec.~48~1.00\strut} \\
Qwen3.8-27B & faces & 60 & \parbox[t]{\linewidth}{\raggedright\strut dec.~input~0.27; dec.~8~0.19; dec.~16~0.20; dec.~24~0.23; dec.~32~0.72; dec.~48~1.05\strut} \\
Qwen3.5-27B & words & 200 & \parbox[t]{\linewidth}{\raggedright\strut enc.~13~-0.02; enc.~16~0.01; enc.~20~0.39; enc.~23~0.45; enc.~26~0.47; dec.~input~0.59\strut} \\
Qwen3.5-27B & faces & 60 & \parbox[t]{\linewidth}{\raggedright\strut enc.~16~-0.04; enc.~20~0.11; enc.~26~0.19; dec.~input~0.19\strut} \\}
\newcommand{\SuppHGbWordWin}{dec.\ 12$\to$dec.\ 16\xspace}
\newcommand{\SuppHGbFaceWin}{dec.\ 24$\to$dec.\ 32\xspace}

\newcommand{\SuppHGbWordDiff}{+0.01 [-0.07, +0.09]\xspace}
\newcommand{\SuppHGbFaceDiff}{-0.05 [-0.12, +0.01]\xspace}

\newcommand{\SuppHGbShare}{1.00\xspace}

\newcommand{\SuppHMsFaceWin}{dec.\ 12$\to$dec.\ 16\xspace}
\newcommand{\SuppHMsWordDiff}{+0.97 [+0.88, +1.05]\xspace}
\newcommand{\SuppHMsFaceDiff}{+0.06 [-0.05, +0.18]\xspace}

\newcommand{\SuppHMsShare}{1.00\xspace}

\newcommand{\SuppHMsEncMax}{0.02\xspace}
\newcommand{\SuppHMsEncPreLast}{enc.\ 20\xspace}
\newcommand{\SuppHMsEncLo}{enc.\ 23\xspace}
\newcommand{\SuppHMsEncTwentyThree}{0.45 [0.35, 0.53]\xspace}
\newcommand{\SuppHMsEncInput}{0.95 [0.92, 0.98]\xspace}
\newcommand{\SuppHMsEncWin}{enc.\ 23$\to$dec.\ input\xspace}
\newcommand{\SuppHMsEncShare}{0.87\xspace}
\newcommand{\SuppHMsHaveEncFace}{1}
\newcommand{\SuppHMsEncFaceMax}{0.01\xspace}

\newcommand{\SuppHQeWordWin}{dec.\ 8$\to$dec.\ 16\xspace}
\newcommand{\SuppHQeFaceWin}{dec.\ 24$\to$dec.\ 32\xspace}
\newcommand{\SuppHQeShare}{1.00\xspace}
\newcommand{\SuppHQfWin}{enc.\ 26$\to$dec.\ input\xspace}
\newcommand{\SuppHQfShare}{0.71\xspace}
\newcommand{\SuppHNewUnits}{200\xspace}
\newcommand{\SuppHNewPeople}{60\xspace}
\newcommand{\SuppHQfDiff}{+0.67 [+0.57, +0.75]\xspace}
\newcommand{\SuppHFreeRows}{Gemma-4-31B & 0.99 & 0.00 & 0.00 & 0.00 [0.00, 0.00] \\
Mistral-Small-3.1-24B & 1.00 & 0.82 & 0.00 & +0.82 [+0.77, +0.87] \\
Qwen3.5-27B & 0.99 & 0.32 & 0.00 & +0.32 [+0.25, +0.38] \\}
\newcommand{\SuppHFreeUnits}{200\xspace}
\newcommand{\SuppHFreeMs}{0.82\xspace}
\newcommand{\SuppHFreeGb}{0.00\xspace}
\newcommand{\SuppHFreeQf}{0.32\xspace}
\newcommand{\SuppHReadRows}{Qwen2.5-VL-7B & ring & 0.91 [0.86, 0.94] & 0.47 \\
Qwen2.5-VL-7B & random & 0.90 [0.85, 0.94] & 0.49 \\
Qwen2.5-VL-7B & control-region readers & 0.88 [0.82, 0.92] & 0.49 \\
Qwen2.5-VL-7B & readers & 0.32 [0.26, 0.38] & 0.00 \\
Qwen2.5-VL-7B & occluded & 0.24 [0.19, 0.30] & 0.00 \\
\addlinespace
PaliGemma-2-3B & ring & 0.80 [0.74, 0.85] & 0.33 \\
PaliGemma-2-3B & random & 0.82 [0.77, 0.88] & 0.40 \\
PaliGemma-2-3B & control-region readers & 0.83 [0.78, 0.88] & 0.42 \\
PaliGemma-2-3B & readers & 0.35 [0.28, 0.41] & 0.00 \\
PaliGemma-2-3B & occluded & 0.22 [0.17, 0.28] & 0.00 \\
\addlinespace
Qwen3.5-27B & ring & 0.64 [0.56, 0.69] & 0.21 \\
Qwen3.5-27B & random & 0.67 [0.60, 0.73] & 0.29 \\
Qwen3.5-27B & control-region readers & 0.67 [0.60, 0.72] & 0.29 \\
Qwen3.5-27B & readers & 0.27 [0.21, 0.33] & 0.00 \\
Qwen3.5-27B & occluded & 0.22 [0.17, 0.28] & 0.00 \\}
\newcommand{\SuppHReadPairRows}{Qwen2.5-VL-7B & readers $-$ occluded & +0.07 [+0.03, +0.12] & 0.00 [0.00, 0.00] \\
Qwen2.5-VL-7B & ring $-$ occluded & +0.66 [+0.59, +0.72] & +0.47 [+0.40, +0.54] \\
Qwen2.5-VL-7B & readers $-$ ring & -0.58 [-0.65, -0.52] & -0.47 [-0.54, -0.40] \\
Qwen2.5-VL-7B & readers $-$ random & -0.57 [-0.65, -0.51] & -0.49 [-0.56, -0.42] \\
Qwen2.5-VL-7B & readers $-$ control-region readers & -0.56 [-0.63, -0.48] & -0.49 [-0.56, -0.42] \\
\addlinespace
PaliGemma-2-3B & readers $-$ occluded & +0.13 [+0.07, +0.19] & 0.00 [0.00, 0.00] \\
PaliGemma-2-3B & ring $-$ occluded & +0.58 [+0.51, +0.65] & +0.33 [+0.27, +0.40] \\
PaliGemma-2-3B & readers $-$ ring & -0.45 [-0.52, -0.38] & -0.33 [-0.40, -0.27] \\
PaliGemma-2-3B & readers $-$ random & -0.47 [-0.54, -0.41] & -0.40 [-0.46, -0.33] \\
PaliGemma-2-3B & readers $-$ control-region readers & -0.48 [-0.55, -0.41] & -0.42 [-0.49, -0.35] \\
\addlinespace
Qwen3.5-27B & readers $-$ occluded & +0.05 [-0.01, +0.11] & 0.00 [0.00, 0.00] \\
Qwen3.5-27B & ring $-$ occluded & +0.41 [+0.34, +0.49] & +0.21 [+0.15, +0.27] \\
Qwen3.5-27B & readers $-$ ring & -0.36 [-0.44, -0.29] & -0.21 [-0.27, -0.15] \\
Qwen3.5-27B & readers $-$ random & -0.40 [-0.47, -0.33] & -0.29 [-0.35, -0.23] \\
Qwen3.5-27B & readers $-$ control-region readers & -0.40 [-0.47, -0.33] & -0.29 [-0.36, -0.23] \\}
\newcommand{\SuppHReadQtFreeReaders}{0.00\xspace}

\newcommand{\SuppHReadQtFreeMin}{0.47\xspace}
\newcommand{\SuppHReadQtFreeMax}{0.49\xspace}
\newcommand{\SuppHReadQtRdOcc}{+0.07 [+0.03, +0.12]\xspace}
\newcommand{\SuppHReadQtRingOcc}{+0.66 [+0.59, +0.72]\xspace}
\newcommand{\SuppHReadQtUnits}{200\xspace}
\newcommand{\SuppHReadPgFreeReaders}{0.00\xspace}

\newcommand{\SuppHReadPgFreeMin}{0.33\xspace}
\newcommand{\SuppHReadPgFreeMax}{0.42\xspace}
\newcommand{\SuppHReadPgRdOcc}{+0.13 [+0.07, +0.19]\xspace}
\newcommand{\SuppHReadPgRingOcc}{+0.58 [+0.51, +0.65]\xspace}

\newcommand{\SuppHReadQfFreeReaders}{0.00\xspace}

\newcommand{\SuppHReadQfFreeMin}{0.21\xspace}
\newcommand{\SuppHReadQfFreeMax}{0.29\xspace}
\newcommand{\SuppHReadQfRdOcc}{+0.05 [-0.01, +0.11]\xspace}
\newcommand{\SuppHReadQfRingOcc}{+0.41 [+0.34, +0.49]\xspace}

\newcommand{\SuppHReadQtBlock}{31\xspace}
\newcommand{\SuppHReadPgBlockLo}{13\xspace}
\newcommand{\SuppHReadPgBlockHi}{19\xspace}
\newcommand{\SuppHHaveSeven}{1}
\newcommand{\SuppHSevenUnits}{200\xspace}
\newcommand{\SuppHSevenDel}{0.93 [0.89, 0.96]\xspace}
\newcommand{\SuppHSevenOcc}{0.29 [0.23, 0.36]\xspace}
\newcommand{\SuppHSevenCutGlobal}{0.40 [0.33, 0.47]\xspace}
\newcommand{\SuppHSevenCutAlone}{1.00 [1.00, 1.00]\xspace}
\newcommand{\SuppHSevenGapGlobal}{0.84 [0.76, 0.91]\xspace}
\newcommand{\SuppHHaveQfFace}{1}
\newcommand{\SuppHQfFaceMax}{0.19\xspace}
\newcommand{\SuppHQfFaceUnits}{60\xspace}
\newcommand{\SuppHQfFaceShare}{0.98\xspace}
\newcommand{\SuppHSuffRows}{Qwen3-VL-8B & its readers & 0.89 [0.84, 0.93] & 0.65 [0.58, 0.71] \\
Qwen3-VL-8B & the two-cell ring & 0.50 [0.43, 0.56] & 0.17 [0.12, 0.22] \\
Qwen3-VL-8B & random tokens & 0.66 [0.58, 0.72] & 0.21 [0.15, 0.27] \\
Qwen3-VL-8B & a control region's readers & 0.50 [0.43, 0.57] & 0.07 [0.04, 0.11] \\
Qwen3-VL-8B & occluded, nothing deleted & 0.24 [0.18, 0.31] & 0.00 [0.00, 0.00] \\
\addlinespace
Qwen3.5-9B & its readers & 0.72 [0.66, 0.78] & 0.51 [0.45, 0.57] \\
Qwen3.5-9B & the two-cell ring & 0.32 [0.26, 0.38] & 0.08 [0.04, 0.12] \\
Qwen3.5-9B & random tokens & 0.58 [0.51, 0.65] & 0.27 [0.20, 0.33] \\
Qwen3.5-9B & a control region's readers & 0.42 [0.36, 0.49] & 0.16 [0.11, 0.21] \\
Qwen3.5-9B & occluded, nothing deleted & 0.24 [0.18, 0.30] & 0.00 [0.00, 0.00] \\}
\newcommand{\SuppHSuffPairRows}{Qwen3-VL-8B & ring & +0.39 [+0.32, +0.46] & +0.48 [+0.41, +0.56] \\
Qwen3-VL-8B & random tokens & +0.23 [+0.17, +0.30] & +0.44 [+0.37, +0.52] \\
Qwen3-VL-8B & a control region's readers & +0.39 [+0.31, +0.45] & +0.57 [+0.50, +0.65] \\
Qwen3.5-9B & ring & +0.41 [+0.34, +0.48] & +0.43 [+0.36, +0.50] \\
Qwen3.5-9B & random tokens & +0.14 [+0.07, +0.20] & +0.24 [+0.18, +0.31] \\
Qwen3.5-9B & a control region's readers & +0.29 [+0.22, +0.37] & +0.35 [+0.28, +0.42] \\}
\newcommand{\SuppHSuffQvFree}{0.65\xspace}
\newcommand{\SuppHSuffQvFreeOtherMax}{0.21\xspace}
\newcommand{\SuppHSuffQvName}{0.89\xspace}
\newcommand{\SuppHSuffQvNameOtherMax}{0.66\xspace}
\newcommand{\SuppHSuffQvUnits}{200\xspace}
\newcommand{\SuppHSuffQnFree}{0.51\xspace}
\newcommand{\SuppHSuffQnFreeOtherMax}{0.27\xspace}
\newcommand{\SuppHSuffQnName}{0.72\xspace}
\newcommand{\SuppHSuffQnNameOtherMax}{0.58\xspace}

\newcommand{\SpotDraws}{2000\xspace}
\newcommand{\SpotSplitRows}{\texttt{splits.json} & signs and TextVQA & \rightskip=0pt plus 1fil\relax signs: 50 calibration, 200 held-out; textvqa: 50 calibration, 200 held-out & \texttt{0e72403708ff} & Nov 09 22:20 \\
\texttt{splits\_large.json} & signs, 1000 held-out & \rightskip=0pt plus 1fil\relax signs: 1000 held-out & \texttt{f41b353772f0} & Nov 09 23:01 \\
\texttt{splits\_faces.json} & faces & \rightskip=0pt plus 1fil\relax faces: 200 held-out & \texttt{76d762611a35} & Nov 10 02:45 \\
\texttt{splits\_textvqa\_fresh.json} & fresh TextVQA & \rightskip=0pt plus 1fil\relax textvqa: 392 held-out & \texttt{5425f9e848fa} & Nov 10 02:45 \\}
\newcommand{\SpotCalibN}{50\xspace}

\newcommand{\SpotFrozenRows}{Qwen3-VL-8B & signs & b (value-weighted attention) & 18--21 & 48 & Nov 09 22:58 & Nov 09 23:46 & \texttt{d7db85913cdc} & \texttt{f3a1b14a} \\
Qwen3.5-9B & signs & b (value-weighted attention) & 23--26 & 32 & Nov 10 01:17 & Nov 10 01:18 & \texttt{a4e365a8885a} & \texttt{3a01ff98} \\
Qwen3.5-27B & signs & b (value-weighted attention) & 23--26 & 48 & Nov 10 02:08 & Nov 10 02:09 & \texttt{84c4f95242a9} & \texttt{3a01ff98} \\
Mistral-Small-3.1-24B & signs & b (value-weighted attention) & 20--23 & 96 & Nov 10 05:33 & Nov 10 05:34 & \texttt{8b0f73d40be4} & \texttt{75f4cdb5} \\
Qwen2.5-VL-7B & signs & b (value-weighted attention) & 31 & 32 & Nov 10 08:05 & Nov 10 08:07 & \texttt{cbabbbf693c1} & \texttt{337de5a1} \\
PaliGemma-2-3B & signs & b (value-weighted attention) & 18--21 & 96 & Nov 10 09:06 & Nov 10 09:06 & \texttt{a0c8dd7c3bc9} & \texttt{91b7b122} \\
InternVL3.5-8B & signs & b (value-weighted attention) & 14--17 & 4 & Nov 10 04:48 & Nov 10 04:49 & \texttt{2b461ccd87ec} & \texttt{4f4b6bd9} \\
Qwen3.8-27B & signs & c (state similarity) & 23--26 & 4 & Nov 10 02:17 & Nov 10 02:17 & \texttt{f12007a073a8} & \texttt{3a01ff98} \\}

\newcommand{\SpotKGrid}{0, 4, 8, 16, 24, 32, 48, 64, 96, 128\xspace}

\newcommand{\SpotObjOccLeak}{0.195\xspace}
\newcommand{\SpotObjN}{200\xspace}
\newcommand{\SpotObjGR}{1.23 [0.97, 1.61]\xspace}
\newcommand{\SpotObjGP}{1.31 [1.06, 1.70]\xspace}
\newcommand{\SpotObjGF}{0.94 [0.74, 1.18]\xspace}
\newcommand{\SpotObjUMinus}{0.00 [-0.01, +0.01]\xspace}
\newcommand{\SpotHeldRows}{\midrule\multicolumn{7}{@{}l}{\textit{Qwen3-VL-8B, signs, 200 held-out images}} \\
unmodified & 1.00 [1.00, 1.00] & 0.99 [0.97, 1.00] & -- & -- & 0.91 [0.89, 0.93] & -- \\
pixel occlusion & 0.01 [-0.07, 0.10] & 0.00 [0.00, 0.00] & -- & -- & 0.90 [0.88, 0.92] & -- \\
content only & 0.79 [0.71, 0.85] & 0.45 [0.38, 0.52] & -- & -- & 0.90 [0.88, 0.92] & -- \\
+ one-cell ring & 0.77 [0.69, 0.83] & 0.38 [0.32, 0.45] & 0.03 [-0.02, 0.07] & 0.16 [0.08, 0.24] & 0.91 [0.89, 0.93] & +0.01 [0.00, +0.01] \\
+ two-cell ring & 0.69 [0.61, 0.77] & 0.35 [0.29, 0.42] & 0.12 [0.05, 0.20] & 0.21 [0.13, 0.30] & 0.91 [0.89, 0.93] & 0.00 [-0.01, +0.01] \\
+ nearest 48 & 0.71 [0.63, 0.79] & 0.36 [0.29, 0.42] & 0.09 [0.03, 0.16] & 0.20 [0.12, 0.29] & 0.91 [0.89, 0.93] & 0.00 [-0.01, +0.01] \\
+ random 48 & 0.71 [0.63, 0.79] & 0.41 [0.34, 0.48] & 0.10 [0.04, 0.18] & 0.08 [0.00, 0.15] & 0.91 [0.89, 0.92] & 0.00 [-0.01, +0.01] \\
+ control-region readers 48 & 0.77 [0.69, 0.83] & 0.42 [0.35, 0.48] & 0.03 [-0.02, 0.07] & 0.07 [0.00, 0.14] & 0.90 [0.88, 0.92] & -0.01 [-0.01, 0.00] \\
+ predicted readers 48 & 0.05 [-0.03, 0.14] & 0.01 [0.00, 0.03] & 0.95 [0.85, 1.04] & 0.98 [0.94, 1.00] & 0.91 [0.88, 0.93] & 0.00 [-0.01, +0.01] \\
keep only predicted readers & 0.85 [0.79, 0.91] & 0.57 [0.50, 0.64] & -0.08 [-0.16, -0.01] & -0.27 [-0.41, -0.15] & 0.73 [0.70, 0.76] & -0.17 [-0.20, -0.14] \\
\midrule\multicolumn{7}{@{}l}{\textit{Qwen3-VL-8B, signs (1000 images), 1000 held-out images}} \\
unmodified & 1.00 [1.00, 1.00] & 0.99 [0.99, 1.00] & -- & -- & 0.91 [0.90, 0.92] & -- \\
pixel occlusion & -0.01 [-0.04, 0.03] & 0.00 [0.00, 0.00] & -- & -- & 0.91 [0.90, 0.92] & -- \\
content only & 0.81 [0.78, 0.83] & 0.50 [0.47, 0.53] & -- & -- & 0.91 [0.90, 0.92] & -- \\
+ one-cell ring & 0.78 [0.75, 0.81] & 0.39 [0.36, 0.42] & 0.03 [0.01, 0.05] & 0.21 [0.17, 0.25] & 0.91 [0.90, 0.92] & 0.00 [-0.01, 0.00] \\
+ two-cell ring & 0.76 [0.73, 0.79] & 0.37 [0.34, 0.40] & 0.06 [0.03, 0.08] & 0.25 [0.21, 0.29] & 0.91 [0.90, 0.92] & 0.00 [-0.01, 0.00] \\
+ nearest 48 & 0.77 [0.73, 0.80] & 0.38 [0.35, 0.41] & 0.05 [0.03, 0.07] & 0.23 [0.19, 0.27] & 0.91 [0.90, 0.92] & 0.00 [-0.01, 0.00] \\
+ random 48 & 0.77 [0.74, 0.80] & 0.44 [0.41, 0.47] & 0.04 [0.02, 0.07] & 0.12 [0.08, 0.15] & 0.91 [0.90, 0.92] & 0.00 [0.00, 0.00] \\
+ control-region readers 48 & 0.78 [0.75, 0.81] & 0.48 [0.45, 0.51] & 0.03 [0.01, 0.05] & 0.04 [0.01, 0.07] & 0.91 [0.90, 0.92] & 0.00 [-0.01, 0.00] \\
+ predicted readers 48 & 0.02 [-0.02, 0.06] & 0.00 [0.00, 0.01] & 0.96 [0.93, 1.00] & 1.00 [0.99, 1.00] & 0.91 [0.90, 0.92] & 0.00 [-0.01, 0.00] \\
keep only predicted readers & 0.83 [0.80, 0.85] & 0.62 [0.59, 0.65] & -0.03 [-0.05, 0.00] & -0.26 [-0.31, -0.21] & 0.73 [0.72, 0.74] & -0.18 [-0.20, -0.17] \\
\midrule\multicolumn{7}{@{}l}{\textit{Qwen3.5-9B, signs, 200 held-out images}} \\
unmodified & 1.00 [1.00, 1.00] & 0.99 [0.98, 1.00] & -- & -- & 0.91 [0.89, 0.93] & -- \\
pixel occlusion & 0.03 [-0.05, 0.11] & 0.00 [0.00, 0.00] & -- & -- & 0.91 [0.89, 0.93] & -- \\
content only & 0.53 [0.45, 0.62] & 0.34 [0.28, 0.41] & -- & -- & 0.90 [0.88, 0.92] & -- \\
+ one-cell ring & 0.51 [0.41, 0.59] & 0.32 [0.26, 0.38] & 0.05 [-0.02, 0.13] & 0.06 [-0.03, 0.15] & 0.90 [0.88, 0.92] & 0.00 [-0.01, 0.00] \\
+ two-cell ring & 0.49 [0.41, 0.58] & 0.30 [0.24, 0.37] & 0.08 [-0.03, 0.19] & 0.10 [0.02, 0.20] & 0.90 [0.88, 0.92] & -0.01 [-0.01, 0.00] \\
+ nearest 32 & 0.51 [0.43, 0.60] & 0.33 [0.26, 0.39] & 0.04 [-0.05, 0.12] & 0.04 [-0.04, 0.13] & 0.91 [0.89, 0.93] & 0.00 [0.00, +0.01] \\
+ random 32 & 0.52 [0.43, 0.61] & 0.34 [0.28, 0.41] & 0.03 [-0.07, 0.12] & -0.01 [-0.12, 0.07] & 0.90 [0.88, 0.92] & -0.01 [-0.01, 0.00] \\
+ control-region readers 32 & 0.49 [0.40, 0.58] & 0.32 [0.25, 0.38] & 0.08 [-0.01, 0.18] & 0.07 [0.00, 0.16] & 0.89 [0.87, 0.91] & -0.01 [-0.02, 0.00] \\
+ predicted readers 32 & 0.05 [-0.03, 0.13] & 0.00 [0.00, 0.00] & 0.96 [0.83, 1.11] & 1.00 [1.00, 1.00] & 0.90 [0.88, 0.92] & 0.00 [-0.01, 0.00] \\
keep only predicted readers & 0.63 [0.54, 0.71] & 0.53 [0.46, 0.60] & -0.18 [-0.34, -0.06] & -0.56 [-0.83, -0.36] & 0.65 [0.62, 0.68] & -0.25 [-0.28, -0.22] \\
\midrule\multicolumn{7}{@{}l}{\textit{Qwen3.5-9B, signs, Qwen3-VL-8B rule, 200 held-out images}} \\
unmodified & 1.00 [1.00, 1.00] & 0.99 [0.98, 1.00] & -- & -- & 0.91 [0.89, 0.93] & -- \\
pixel occlusion & 0.03 [-0.05, 0.11] & 0.00 [0.00, 0.00] & -- & -- & 0.91 [0.89, 0.93] & -- \\
content only & 0.53 [0.45, 0.62] & 0.34 [0.28, 0.41] & -- & -- & 0.90 [0.88, 0.92] & -- \\
+ one-cell ring & 0.51 [0.41, 0.59] & 0.32 [0.26, 0.38] & 0.05 [-0.02, 0.13] & 0.06 [-0.03, 0.15] & 0.90 [0.88, 0.92] & 0.00 [-0.01, 0.00] \\
+ two-cell ring & 0.49 [0.41, 0.58] & 0.30 [0.24, 0.37] & 0.08 [-0.03, 0.19] & 0.10 [0.02, 0.20] & 0.90 [0.88, 0.92] & -0.01 [-0.01, 0.00] \\
+ nearest 48 & 0.51 [0.42, 0.60] & 0.31 [0.24, 0.37] & 0.04 [-0.06, 0.13] & 0.09 [0.02, 0.17] & 0.90 [0.88, 0.92] & 0.00 [-0.01, +0.01] \\
+ random 48 & 0.53 [0.45, 0.62] & 0.35 [0.28, 0.41] & 0.00 [-0.12, 0.11] & -0.03 [-0.16, 0.09] & 0.90 [0.87, 0.92] & -0.01 [-0.02, 0.00] \\
+ control-region readers 48 & 0.51 [0.41, 0.59] & 0.34 [0.28, 0.41] & 0.05 [-0.07, 0.18] & -0.01 [-0.16, 0.11] & 0.89 [0.86, 0.91] & -0.01 [-0.02, -0.01] \\
+ predicted readers 48 & 0.05 [-0.03, 0.13] & 0.01 [0.00, 0.01] & 0.96 [0.83, 1.13] & 0.99 [0.95, 1.00] & 0.90 [0.88, 0.92] & 0.00 [-0.01, +0.01] \\
keep only predicted readers & 0.57 [0.48, 0.65] & 0.47 [0.40, 0.53] & -0.07 [-0.21, 0.06] & -0.37 [-0.59, -0.20] & 0.68 [0.65, 0.71] & -0.22 [-0.25, -0.19] \\
\midrule\multicolumn{7}{@{}l}{\textit{Qwen3.5-27B, signs, 200 held-out images}} \\
unmodified & 1.00 [1.00, 1.00] & 0.99 [0.98, 1.00] & -- & -- & 0.90 [0.88, 0.92] & -- \\
pixel occlusion & -0.01 [-0.09, 0.07] & 0.00 [0.00, 0.00] & -- & -- & 0.90 [0.87, 0.92] & -- \\
content only & 0.57 [0.48, 0.65] & 0.24 [0.18, 0.30] & -- & -- & 0.89 [0.87, 0.91] & -- \\
+ one-cell ring & 0.46 [0.37, 0.55] & 0.18 [0.14, 0.24] & 0.19 [0.10, 0.28] & 0.23 [0.07, 0.37] & 0.90 [0.88, 0.92] & +0.01 [0.00, +0.02] \\
+ two-cell ring & 0.43 [0.34, 0.53] & 0.18 [0.13, 0.23] & 0.23 [0.13, 0.34] & 0.25 [0.07, 0.41] & 0.90 [0.88, 0.92] & +0.01 [0.00, +0.02] \\
+ nearest 48 & 0.45 [0.36, 0.54] & 0.17 [0.12, 0.23] & 0.20 [0.11, 0.30] & 0.29 [0.14, 0.44] & 0.90 [0.88, 0.92] & +0.01 [0.00, +0.02] \\
+ random 48 & 0.51 [0.42, 0.61] & 0.23 [0.18, 0.29] & 0.09 [0.04, 0.16] & 0.02 [-0.18, 0.18] & 0.89 [0.87, 0.91] & 0.00 [-0.01, +0.01] \\
+ control-region readers 48 & 0.53 [0.45, 0.62] & 0.24 [0.18, 0.30] & 0.06 [-0.01, 0.13] & -0.02 [-0.19, 0.12] & 0.89 [0.87, 0.91] & 0.00 [-0.01, +0.01] \\
+ predicted readers 48 & -0.01 [-0.09, 0.07] & 0.00 [0.00, 0.00] & 1.00 [0.89, 1.12] & 1.00 [1.00, 1.00] & 0.89 [0.87, 0.91] & 0.00 [-0.01, +0.01] \\
keep only predicted readers & 0.62 [0.53, 0.70] & 0.36 [0.30, 0.43] & -0.09 [-0.20, 0.01] & -0.52 [-0.86, -0.29] & 0.71 [0.68, 0.74] & -0.17 [-0.21, -0.14] \\
\midrule\multicolumn{7}{@{}l}{\textit{Mistral-Small-3.1-24B, signs, 200 held-out images}} \\
unmodified & 1.00 [1.00, 1.00] & 0.99 [0.98, 1.00] & -- & -- & 0.87 [0.85, 0.89] & -- \\
pixel occlusion & 0.01 [-0.07, 0.09] & 0.00 [0.00, 0.00] & -- & -- & 0.88 [0.85, 0.90] & -- \\
content only & 0.97 [0.95, 0.99] & 0.77 [0.71, 0.83] & -- & -- & 0.87 [0.84, 0.89] & -- \\
+ one-cell ring & 0.96 [0.93, 0.99] & 0.75 [0.69, 0.81] & 0.01 [0.00, 0.04] & 0.03 [0.00, 0.06] & 0.87 [0.85, 0.89] & +0.01 [0.00, +0.01] \\
+ two-cell ring & 0.95 [0.92, 0.99] & 0.75 [0.69, 0.81] & 0.02 [0.00, 0.05] & 0.03 [-0.03, 0.08] & 0.87 [0.84, 0.89] & 0.00 [-0.01, +0.01] \\
+ nearest 96 & 0.95 [0.91, 0.98] & 0.76 [0.69, 0.81] & 0.03 [0.00, 0.06] & 0.02 [-0.05, 0.08] & 0.86 [0.84, 0.89] & -0.01 [-0.02, +0.01] \\
+ random 96 & 0.89 [0.84, 0.94] & 0.66 [0.59, 0.72] & 0.08 [0.04, 0.13] & 0.14 [0.08, 0.21] & 0.87 [0.84, 0.89] & 0.00 [-0.01, +0.01] \\
+ control-region readers 96 & 0.93 [0.89, 0.97] & 0.74 [0.68, 0.80] & 0.04 [0.01, 0.08] & 0.04 [-0.01, 0.09] & 0.86 [0.84, 0.89] & 0.00 [-0.02, +0.01] \\
+ predicted readers 96 & -0.01 [-0.09, 0.07] & 0.00 [0.00, 0.00] & 1.02 [0.96, 1.09] & 1.00 [1.00, 1.00] & 0.87 [0.85, 0.89] & +0.01 [-0.01, +0.02] \\
keep only predicted readers & 0.97 [0.93, 0.99] & 0.88 [0.82, 0.92] & 0.01 [-0.01, 0.03] & -0.14 [-0.21, -0.08] & 0.72 [0.69, 0.75] & -0.15 [-0.18, -0.12] \\
\midrule\multicolumn{7}{@{}l}{\textit{Qwen3-VL-8B, TextVQA, signs~rule, 200 held-out images}} \\
unmodified & 1.00 [1.00, 1.00] & 0.14 [0.10, 0.20] & -- & -- & 0.91 [0.87, 0.94] & -- \\
pixel occlusion & 0.51 [0.42, 0.60] & 0.01 [0.00, 0.03] & -- & -- & 0.91 [0.86, 0.94] & -- \\
content only & 0.83 [0.77, 0.89] & 0.06 [0.03, 0.10] & -- & -- & 0.91 [0.87, 0.94] & -- \\
+ one-cell ring & 0.84 [0.78, 0.90] & 0.05 [0.02, 0.09] & -0.04 [-0.12, 0.00] & 0.20 [-0.25, 0.56] & 0.91 [0.86, 0.94] & -0.01 [-0.01, 0.00] \\
+ two-cell ring & 0.84 [0.78, 0.90] & 0.06 [0.03, 0.10] & -0.04 [-0.14, 0.04] & 0.00 [-0.71, 0.43] & 0.90 [0.85, 0.94] & -0.01 [-0.03, +0.01] \\
+ nearest 48 & 0.85 [0.79, 0.91] & 0.06 [0.03, 0.09] & -0.06 [-0.15, 0.00] & 0.10 [-0.80, 0.56] & 0.89 [0.84, 0.93] & -0.03 [-0.05, 0.00] \\
+ random 48 & 0.83 [0.77, 0.89] & 0.07 [0.04, 0.10] & 0.00 [-0.06, 0.06] & -0.10 [-0.67, 0.22] & 0.92 [0.88, 0.95] & +0.01 [0.00, +0.01] \\
+ control-region readers 48 & 0.82 [0.76, 0.89] & 0.06 [0.03, 0.09] & 0.02 [-0.05, 0.09] & 0.10 [0.00, 0.33] & 0.92 [0.88, 0.95] & +0.01 [0.00, +0.01] \\
+ predicted readers 48 & 0.54 [0.45, 0.63] & 0.01 [0.00, 0.04] & 0.90 [0.75, 1.05] & 0.90 [0.67, 1.00] & 0.91 [0.86, 0.94] & -0.01 [-0.03, +0.01] \\
keep only predicted readers & 0.86 [0.80, 0.92] & 0.25 [0.19, 0.31] & -0.10 [-0.31, 0.07] & -3.80 [-9.00, -2.06] & 0.53 [0.46, 0.60] & -0.38 [-0.46, -0.31] \\
\midrule\multicolumn{7}{@{}l}{\textit{Qwen3-VL-8B, fresh TextVQA, signs~rule, 392 held-out images}} \\
unmodified & 1.00 [1.00, 1.00] & 0.13 [0.09, 0.16] & -- & -- & 0.89 [0.86, 0.92] & -- \\
pixel occlusion & 0.69 [0.63, 0.75] & 0.00 [0.00, 0.01] & -- & -- & 0.88 [0.85, 0.92] & -- \\
content only & 0.93 [0.90, 0.97] & 0.03 [0.02, 0.05] & -- & -- & 0.90 [0.87, 0.93] & -- \\
+ one-cell ring & 0.93 [0.90, 0.96] & 0.04 [0.02, 0.06] & 0.02 [-0.07, 0.10] & -0.17 [-0.83, 0.27] & 0.90 [0.87, 0.93] & 0.00 [-0.01, +0.02] \\
+ two-cell ring & 0.93 [0.90, 0.96] & 0.03 [0.02, 0.05] & 0.02 [-0.08, 0.11] & 0.00 [-0.71, 0.44] & 0.89 [0.86, 0.92] & -0.01 [-0.03, 0.00] \\
+ nearest 48 & 0.92 [0.88, 0.96] & 0.04 [0.02, 0.06] & 0.08 [-0.03, 0.19] & -0.17 [-1.00, 0.29] & 0.89 [0.86, 0.92] & -0.01 [-0.03, 0.00] \\
+ random 48 & 0.92 [0.88, 0.95] & 0.03 [0.02, 0.05] & 0.08 [0.00, 0.18] & 0.08 [-0.38, 0.43] & 0.90 [0.86, 0.93] & -0.01 [-0.02, +0.01] \\
+ control-region readers 48 & 0.92 [0.88, 0.96] & 0.04 [0.02, 0.05] & 0.07 [0.00, 0.15] & -0.08 [-0.50, 0.20] & 0.90 [0.87, 0.93] & 0.00 [-0.01, +0.01] \\
+ predicted readers 48 & 0.69 [0.62, 0.75] & 0.01 [0.00, 0.02] & 1.02 [0.84, 1.23] & 0.83 [0.55, 1.00] & 0.88 [0.85, 0.91] & -0.02 [-0.03, 0.00] \\
keep only predicted readers & 0.84 [0.79, 0.89] & 0.22 [0.18, 0.27] & 0.43 [0.23, 0.67] & -6.25 [-13.33, -3.61] & 0.60 [0.55, 0.65] & -0.30 [-0.35, -0.26] \\
\midrule\multicolumn{7}{@{}l}{\textit{Qwen2.5-VL-7B, signs, 200 held-out images}} \\
unmodified & 1.00 [1.00, 1.00] & 0.99 [0.98, 1.00] & -- & -- & 0.91 [0.89, 0.93] & -- \\
pixel occlusion & -0.06 [-0.13, 0.01] & 0.00 [0.00, 0.00] & -- & -- & 0.90 [0.88, 0.92] & -- \\
content only & 0.88 [0.83, 0.93] & 0.47 [0.40, 0.55] & -- & -- & 0.91 [0.89, 0.93] & -- \\
+ one-cell ring & 0.87 [0.81, 0.92] & 0.37 [0.30, 0.44] & 0.01 [-0.02, 0.05] & 0.22 [0.13, 0.31] & 0.92 [0.89, 0.94] & 0.00 [0.00, +0.01] \\
+ two-cell ring & 0.83 [0.76, 0.89] & 0.35 [0.29, 0.42] & 0.06 [0.01, 0.10] & 0.25 [0.14, 0.36] & 0.91 [0.89, 0.93] & 0.00 [-0.01, +0.01] \\
+ nearest 32 & 0.87 [0.81, 0.93] & 0.38 [0.32, 0.45] & 0.01 [-0.02, 0.04] & 0.20 [0.12, 0.28] & 0.91 [0.89, 0.93] & 0.00 [-0.01, +0.01] \\
+ random 32 & 0.86 [0.80, 0.91] & 0.43 [0.36, 0.50] & 0.02 [-0.01, 0.05] & 0.09 [0.03, 0.16] & 0.91 [0.89, 0.93] & 0.00 [0.00, +0.01] \\
+ control-region readers 32 & 0.85 [0.79, 0.91] & 0.46 [0.39, 0.53] & 0.03 [0.01, 0.06] & 0.04 [-0.01, 0.11] & 0.91 [0.89, 0.93] & 0.00 [-0.01, 0.00] \\
+ predicted readers 32 & 0.05 [-0.04, 0.13] & 0.00 [0.00, 0.00] & 0.89 [0.82, 0.95] & 1.00 [1.00, 1.00] & 0.91 [0.89, 0.93] & 0.00 [-0.01, +0.01] \\
keep only predicted readers & 0.93 [0.88, 0.97] & 0.77 [0.70, 0.82] & -0.05 [-0.10, -0.01] & -0.61 [-0.84, -0.43] & 0.58 [0.56, 0.60] & -0.33 [-0.36, -0.30] \\
\midrule\multicolumn{7}{@{}l}{\textit{PaliGemma-2-3B, signs, 200 held-out images}} \\
unmodified & 1.00 [1.00, 1.00] & 0.99 [0.97, 1.00] & -- & -- & 0.92 [0.89, 0.93] & -- \\
pixel occlusion & 0.01 [-0.07, 0.09] & 0.00 [0.00, 0.00] & -- & -- & 0.92 [0.90, 0.94] & -- \\
content only & 0.81 [0.74, 0.87] & 0.39 [0.32, 0.46] & -- & -- & 0.91 [0.89, 0.93] & -- \\
+ one-cell ring & 0.78 [0.71, 0.84] & 0.26 [0.20, 0.32] & 0.03 [0.01, 0.07] & 0.35 [0.25, 0.45] & 0.92 [0.89, 0.93] & 0.00 [0.00, +0.01] \\
+ two-cell ring & 0.75 [0.68, 0.82] & 0.22 [0.17, 0.28] & 0.07 [0.03, 0.12] & 0.44 [0.32, 0.56] & 0.92 [0.90, 0.94] & 0.00 [0.00, +0.01] \\
+ nearest 96 & 0.75 [0.68, 0.82] & 0.21 [0.16, 0.27] & 0.07 [0.03, 0.12] & 0.45 [0.34, 0.56] & 0.92 [0.89, 0.93] & 0.00 [0.00, +0.01] \\
+ random 96 & 0.81 [0.74, 0.87] & 0.36 [0.29, 0.43] & 0.00 [0.00, 0.00] & 0.06 [0.00, 0.13] & 0.92 [0.90, 0.94] & +0.01 [0.00, +0.01] \\
+ control-region readers 96 & 0.82 [0.76, 0.88] & 0.39 [0.32, 0.46] & -0.02 [-0.04, 0.00] & 0.00 [-0.05, 0.05] & 0.92 [0.90, 0.94] & +0.01 [0.00, +0.01] \\
+ predicted readers 96 & 0.03 [-0.05, 0.11] & 0.00 [0.00, 0.00] & 0.98 [0.93, 1.04] & 1.00 [1.00, 1.00] & 0.92 [0.90, 0.94] & 0.00 [0.00, +0.01] \\
keep only predicted readers & 0.88 [0.83, 0.93] & 0.54 [0.47, 0.60] & -0.09 [-0.17, -0.03] & -0.37 [-0.57, -0.23] & 0.53 [0.51, 0.55] & -0.38 [-0.41, -0.36] \\
\midrule\multicolumn{7}{@{}l}{\textit{Qwen3-VL-8B, faces, signs~rule, 200 held-out people}} \\
unmodified & 1.00 [1.00, 1.00] & 0.15 [0.10, 0.21] & -- & -- & 0.86 [0.83, 0.89] & -- \\
pixel occlusion & -0.14 [-0.26, -0.02] & 0.00 [0.00, 0.00] & -- & -- & 0.86 [0.83, 0.89] & -- \\
content only & 0.47 [0.33, 0.60] & 0.03 [0.01, 0.05] & -- & -- & 0.86 [0.83, 0.88] & -- \\
+ one-cell ring & 0.45 [0.31, 0.58] & 0.03 [0.01, 0.05] & 0.04 [-0.09, 0.15] & 0.00 [-1.00, 0.50] & 0.86 [0.83, 0.89] & 0.00 [-0.01, +0.01] \\
+ two-cell ring & 0.39 [0.26, 0.53] & 0.02 [0.01, 0.04] & 0.12 [-0.02, 0.27] & 0.20 [-1.00, 0.75] & 0.85 [0.82, 0.88] & 0.00 [-0.02, +0.01] \\
+ nearest 48 & 0.35 [0.21, 0.49] & 0.02 [0.01, 0.04] & 0.20 [0.06, 0.34] & 0.20 [-1.00, 0.75] & 0.86 [0.83, 0.88] & 0.00 [-0.01, +0.01] \\
+ random 48 & 0.43 [0.30, 0.58] & 0.03 [0.01, 0.06] & 0.05 [-0.12, 0.20] & -0.20 [-1.67, 0.40] & 0.85 [0.82, 0.87] & -0.01 [-0.02, 0.00] \\
+ control-region readers 48 & 0.47 [0.33, 0.61] & 0.03 [0.01, 0.05] & 0.00 [-0.17, 0.14] & 0.00 [0.00, 0.00] & 0.86 [0.84, 0.89] & +0.01 [0.00, +0.02] \\
+ predicted readers 48 & -0.11 [-0.23, 0.01] & 0.00 [0.00, 0.00] & 0.95 [0.81, 1.08] & 1.00 [1.00, 1.00] & 0.86 [0.83, 0.88] & 0.00 [-0.02, +0.01] \\
keep only predicted readers & 0.45 [0.31, 0.57] & 0.03 [0.01, 0.06] & 0.04 [-0.12, 0.18] & -0.20 [-2.00, 0.40] & 0.70 [0.67, 0.72] & -0.16 [-0.19, -0.13] \\
\midrule\multicolumn{7}{@{}l}{\textit{Qwen3-VL-8B, COCO objects, signs~rule, 200 held-out images}} \\
unmodified & 1.00 [1.00, 1.00] & 0.78 [0.72, 0.83] & -- & -- & 0.92 [0.90, 0.94] & -- \\
pixel occlusion & 0.16 [0.07, 0.26] & 0.20 [0.14, 0.25] & -- & -- & 0.92 [0.90, 0.94] & -- \\
content only & 0.45 [0.36, 0.56] & 0.45 [0.38, 0.51] & -- & -- & 0.92 [0.91, 0.94] & -- \\
+ one-cell ring & 0.37 [0.27, 0.47] & 0.41 [0.34, 0.48] & 0.28 [0.10, 0.50] & 0.12 [-0.06, 0.29] & 0.92 [0.91, 0.94] & 0.00 [-0.01, +0.01] \\
+ two-cell ring & 0.35 [0.24, 0.45] & 0.40 [0.33, 0.47] & 0.36 [0.16, 0.60] & 0.18 [-0.02, 0.37] & 0.93 [0.91, 0.95] & +0.01 [0.00, +0.01] \\
+ nearest 48 & 0.33 [0.23, 0.44] & 0.40 [0.33, 0.47] & 0.41 [0.20, 0.65] & 0.20 [0.00, 0.38] & 0.93 [0.91, 0.95] & +0.01 [0.00, +0.01] \\
+ random 48 & 0.43 [0.33, 0.53] & 0.43 [0.36, 0.50] & 0.08 [-0.13, 0.27] & 0.04 [-0.17, 0.21] & 0.92 [0.90, 0.94] & 0.00 [-0.01, 0.00] \\
+ control-region readers 48 & 0.49 [0.40, 0.59] & 0.48 [0.41, 0.56] & -0.13 [-0.35, 0.05] & -0.16 [-0.40, 0.02] & 0.92 [0.90, 0.94] & -0.01 [-0.01, 0.00] \\
+ predicted readers 48 & 0.09 [-0.01, 0.19] & 0.21 [0.15, 0.27] & 1.23 [0.97, 1.61] & 0.94 [0.74, 1.18] & 0.92 [0.91, 0.94] & 0.00 [-0.01, +0.01] \\
keep only predicted readers & 0.69 [0.60, 0.78] & 0.59 [0.53, 0.66] & -0.79 [-1.40, -0.41] & -0.60 [-1.03, -0.34] & 0.69 [0.66, 0.71] & -0.24 [-0.27, -0.21] \\
\midrule\multicolumn{7}{@{}l}{\textit{InternVL3.5-8B, signs, 200 held-out images}} \\
unmodified & 1.00 [1.00, 1.00] & 0.96 [0.93, 0.98] & -- & -- & 0.88 [0.85, 0.90] & -- \\
pixel occlusion & 0.05 [-0.03, 0.14] & 0.00 [0.00, 0.00] & -- & -- & 0.87 [0.85, 0.90] & -- \\
content only & 0.02 [-0.06, 0.10] & 0.00 [0.00, 0.00] & -- & -- & 0.88 [0.86, 0.90] & -- \\
+ one-cell ring & 0.03 [-0.05, 0.12] & 0.00 [0.00, 0.00] & -- & -- & 0.88 [0.85, 0.90] & 0.00 [-0.01, +0.01] \\
+ two-cell ring & 0.01 [-0.07, 0.09] & 0.00 [0.00, 0.00] & -- & -- & 0.88 [0.85, 0.90] & 0.00 [-0.01, +0.01] \\
+ nearest 4 & 0.00 [-0.08, 0.08] & 0.00 [0.00, 0.00] & -- & -- & 0.87 [0.85, 0.90] & -0.01 [-0.01, 0.00] \\
+ random 4 & 0.03 [-0.05, 0.12] & 0.00 [0.00, 0.00] & -- & -- & 0.88 [0.85, 0.90] & 0.00 [-0.01, 0.00] \\
+ control-region readers 4 & 0.01 [-0.07, 0.09] & 0.00 [0.00, 0.00] & -- & -- & 0.88 [0.86, 0.90] & 0.00 [-0.01, +0.01] \\
+ predicted readers 4 & 0.01 [-0.07, 0.10] & 0.00 [0.00, 0.00] & -- & -- & 0.88 [0.85, 0.90] & 0.00 [-0.01, 0.00] \\
keep only predicted readers & 0.01 [-0.07, 0.09] & 0.00 [0.00, 0.00] & -- & -- & 0.45 [0.43, 0.47] & -0.43 [-0.46, -0.40] \\
\midrule\multicolumn{7}{@{}l}{\textit{Qwen3.8-27B, signs, 200 held-out images}} \\
unmodified & 1.00 [1.00, 1.00] & 0.99 [0.98, 1.00] & -- & -- & 0.87 [0.85, 0.89] & -- \\
pixel occlusion & 0.03 [-0.05, 0.11] & 0.00 [0.00, 0.00] & -- & -- & 0.87 [0.85, 0.89] & -- \\
content only & 0.07 [-0.02, 0.15] & 0.02 [0.00, 0.04] & -- & -- & 0.87 [0.85, 0.90] & -- \\
+ one-cell ring & 0.05 [-0.03, 0.13] & 0.00 [0.00, 0.00] & -- & -- & 0.88 [0.86, 0.90] & 0.00 [-0.01, +0.01] \\
+ two-cell ring & 0.04 [-0.04, 0.13] & 0.00 [0.00, 0.00] & -- & -- & 0.86 [0.84, 0.89] & -0.01 [-0.02, 0.00] \\
+ nearest 4 & 0.05 [-0.04, 0.13] & 0.03 [0.01, 0.05] & -- & -- & 0.88 [0.85, 0.90] & 0.00 [-0.01, +0.01] \\
+ random 4 & 0.07 [-0.01, 0.15] & 0.02 [0.00, 0.04] & -- & -- & 0.88 [0.86, 0.90] & 0.00 [0.00, +0.01] \\
+ control-region readers 4 & 0.09 [0.00, 0.17] & 0.02 [0.00, 0.04] & -- & -- & 0.88 [0.85, 0.90] & 0.00 [0.00, +0.01] \\
+ predicted readers 4 & 0.08 [-0.01, 0.16] & 0.02 [0.00, 0.04] & -- & -- & 0.88 [0.86, 0.90] & 0.00 [0.00, +0.01] \\
keep only predicted readers & 0.01 [-0.07, 0.09] & 0.00 [0.00, 0.00] & -- & -- & 0.51 [0.48, 0.54] & -0.36 [-0.39, -0.33] \\}
\newcommand{\SpotRelRows}{\rightskip=0pt plus 1fil\relax Qwen3-VL-8B, signs & 48 & 88/90, 0.98 [0.94, 1.00] & 0.84 (200) & 0.29 (200) & 0.45 (198) & 0.01 (198) & 32 [24, 64] & 56.48 \\
\rightskip=0pt plus 1fil\relax Qwen3-VL-8B, signs (1000 images) & 48 & 494/496, 1.00 [0.99, 1.00] & 0.85 (1000) & 0.27 (1000) & 0.50 (995) & 0.00 (995) & 32 [32, 32] & 55.27 \\
\rightskip=0pt plus 1fil\relax Qwen3.5-9B, signs & 32 & 68/68, 1.00 [1.00, 1.00] & 0.65 (200) & 0.28 (200) & 0.34 (199) & 0.00 (199) & 24 [16, 24] & 56.48 \\
\rightskip=0pt plus 1fil\relax Qwen3.5-9B, signs, Qwen3-VL-8B rule & 48 & 68/68, 1.00 [1.00, 1.00] & 0.65 (200) & 0.28 (200) & 0.34 (199) & 0.01 (199) & 24 [16, 32] & 56.48 \\
\rightskip=0pt plus 1fil\relax Qwen3.5-27B, signs & 48 & 48/48, 1.00 [1.00, 1.00] & 0.68 (200) & 0.24 (200) & 0.24 (199) & 0.00 (199) & 24 [16, 32] & 56.48 \\
\rightskip=0pt plus 1fil\relax Mistral-Small-3.1-24B, signs & 96 & 154/154, 1.00 [1.00, 1.00] & 0.98 (200) & 0.24 (200) & 0.77 (199) & 0.00 (199) & 64 [48, 64] & 64.14 \\
\rightskip=0pt plus 1fil\relax Qwen3-VL-8B, TextVQA, signs~rule & 48 & 9/12, 0.75 [0.50, 1.00] & 0.87 (198) & 0.66 (198) & 0.41 (29) & 0.10 (29) & 24 [4, 48] & 40.55 \\
\rightskip=0pt plus 1fil\relax Qwen3-VL-8B, fresh TextVQA, signs~rule & 48 & 11/13, 0.85 [0.62, 1.00] & 0.95 (342) & 0.77 (342) & 0.25 (51) & 0.06 (51) & 4 [4, 16] & 40.45 \\
\rightskip=0pt plus 1fil\relax Qwen2.5-VL-7B, signs & 32 & 95/95, 1.00 [1.00, 1.00] & 0.91 (200) & 0.28 (200) & 0.48 (199) & 0.00 (199) & 16 [16, 24] & 63.70 \\
\rightskip=0pt plus 1fil\relax PaliGemma-2-3B, signs & 96 & 78/78, 1.00 [1.00, 1.00] & 0.85 (199) & 0.27 (199) & 0.39 (198) & 0.00 (198) & 32 [24, 48] & 99.78 \\
\rightskip=0pt plus 1fil\relax Qwen3-VL-8B, faces, signs~rule & 48 & 5/5, 1.00 [1.00, 1.00] & 0.60 (142) & 0.20 (142) & 0.16 (31) & 0.00 (31) & 4 [4, 16] & 51.70 \\
\rightskip=0pt plus 1fil\relax Qwen3-VL-8B, COCO objects, signs~rule & 48 & n/a$^{\ddagger}$ & 0.60 (182) & 0.34 (182) & 0.56 (156) & 0.26 (156) & 48 [48, 64] & 41.94 \\
\rightskip=0pt plus 1fil\relax InternVL3.5-8B, signs & 4 & -- & 0.27 (200) & 0.26 (200) & 0.00 (192) & 0.00 (192) & -- & 54.33 \\
\rightskip=0pt plus 1fil\relax Qwen3.8-27B, signs & 4 & 0/4, 0.00 [0.00, 0.00] & 0.30 (200) & 0.31 (200) & 0.02 (199) & 0.02 (199) & -- & 56.48 \\}
\newcommand{\SpotFrontRows}{\midrule\multicolumn{10}{@{}l}{\textit{Qwen3-VL-8B, signs, 200 held-out images}} \\
4 & 0.32 & 0.45 & 0.45 & 0.46 & 0.62 & 0.78 & 0.77 & 0.79 & 0.90 [0.88, 0.92] \\
8 & 0.18 & 0.43 & 0.45 & 0.46 & 0.49 & 0.79 & 0.77 & 0.79 & 0.90 [0.88, 0.92] \\
16 & 0.09 & 0.42 & 0.44 & 0.46 & 0.25 & 0.77 & 0.77 & 0.79 & 0.91 [0.89, 0.93] \\
24 & 0.03 & 0.40 & 0.45 & 0.46 & 0.13 & 0.77 & 0.75 & 0.77 & 0.91 [0.89, 0.93] \\
32 & 0.02 & 0.37 & 0.45 & 0.44 & 0.09 & 0.76 & 0.73 & 0.77 & 0.91 [0.89, 0.93] \\
48 & 0.01 & 0.36 & 0.41 & 0.42 & 0.05 & 0.71 & 0.71 & 0.77 & 0.91 [0.88, 0.93] \\
64 & 0.00 & 0.34 & 0.41 & 0.42 & 0.03 & 0.70 & 0.69 & 0.76 & 0.90 [0.88, 0.92] \\
96 & 0.00 & 0.34 & 0.35 & 0.35 & 0.03 & 0.69 & 0.66 & 0.73 & 0.90 [0.88, 0.92] \\
128 & 0.00 & 0.30 & 0.32 & 0.33 & 0.03 & 0.65 & 0.59 & 0.61 & 0.88 [0.86, 0.90] \\
\midrule\multicolumn{10}{@{}l}{\textit{Qwen3-VL-8B, signs (1000 images), 1000 held-out images}} \\
4 & 0.31 & 0.48 & 0.49 & 0.50 & 0.64 & 0.80 & 0.81 & 0.81 & 0.91 [0.90, 0.92] \\
8 & 0.20 & 0.47 & 0.48 & 0.50 & 0.51 & 0.80 & 0.81 & 0.81 & 0.91 [0.91, 0.92] \\
16 & 0.07 & 0.44 & 0.47 & 0.50 & 0.25 & 0.79 & 0.80 & 0.81 & 0.91 [0.91, 0.92] \\
24 & 0.03 & 0.41 & 0.46 & 0.50 & 0.13 & 0.78 & 0.79 & 0.80 & 0.91 [0.90, 0.92] \\
32 & 0.01 & 0.39 & 0.45 & 0.49 & 0.07 & 0.78 & 0.78 & 0.79 & 0.91 [0.90, 0.92] \\
48 & 0.00 & 0.38 & 0.44 & 0.48 & 0.02 & 0.77 & 0.77 & 0.78 & 0.91 [0.90, 0.92] \\
64 & 0.00 & 0.38 & 0.41 & 0.46 & -0.01 & 0.75 & 0.75 & 0.77 & 0.91 [0.90, 0.92] \\
96 & 0.00 & 0.37 & 0.37 & 0.41 & 0.01 & 0.73 & 0.72 & 0.73 & 0.91 [0.90, 0.92] \\
128 & 0.00 & 0.35 & 0.30 & 0.35 & 0.00 & 0.71 & 0.67 & 0.66 & 0.90 [0.89, 0.91] \\
\midrule\multicolumn{10}{@{}l}{\textit{Qwen3.5-9B, signs, 200 held-out images}} \\
4 & 0.20 & 0.34 & 0.34 & 0.34 & 0.40 & 0.55 & 0.55 & 0.54 & 0.90 [0.88, 0.92] \\
8 & 0.12 & 0.34 & 0.34 & 0.33 & 0.31 & 0.54 & 0.54 & 0.53 & 0.90 [0.88, 0.92] \\
16 & 0.04 & 0.34 & 0.35 & 0.33 & 0.15 & 0.52 & 0.57 & 0.53 & 0.90 [0.88, 0.92] \\
24 & 0.01 & 0.32 & 0.34 & 0.33 & 0.08 & 0.53 & 0.56 & 0.51 & 0.90 [0.88, 0.92] \\
32 & 0.00 & 0.33 & 0.34 & 0.32 & 0.05 & 0.51 & 0.52 & 0.49 & 0.90 [0.88, 0.92] \\
48 & 0.01 & 0.31 & 0.35 & 0.30 & 0.04 & 0.51 & 0.53 & 0.49 & 0.90 [0.88, 0.92] \\
64 & 0.00 & 0.30 & 0.34 & 0.31 & 0.01 & 0.51 & 0.53 & 0.51 & 0.89 [0.87, 0.91] \\
96 & 0.00 & 0.30 & 0.34 & 0.28 & 0.05 & 0.48 & 0.49 & 0.45 & 0.89 [0.87, 0.91] \\
128 & 0.00 & 0.28 & 0.31 & 0.27 & 0.03 & 0.50 & 0.48 & 0.41 & 0.88 [0.86, 0.90] \\
\midrule\multicolumn{10}{@{}l}{\textit{Qwen3.5-9B, signs, Qwen3-VL-8B rule, 200 held-out images}} \\
4 & 0.17 & 0.34 & 0.34 & 0.34 & 0.33 & 0.55 & 0.55 & 0.55 & 0.90 [0.89, 0.92] \\
8 & 0.10 & 0.34 & 0.34 & 0.34 & 0.23 & 0.54 & 0.54 & 0.54 & 0.90 [0.88, 0.92] \\
16 & 0.03 & 0.34 & 0.35 & 0.34 & 0.11 & 0.52 & 0.57 & 0.53 & 0.89 [0.87, 0.92] \\
24 & 0.01 & 0.32 & 0.34 & 0.34 & 0.07 & 0.53 & 0.56 & 0.54 & 0.90 [0.88, 0.92] \\
32 & 0.00 & 0.33 & 0.34 & 0.34 & 0.04 & 0.51 & 0.52 & 0.55 & 0.90 [0.88, 0.92] \\
48 & 0.01 & 0.31 & 0.35 & 0.34 & 0.05 & 0.51 & 0.53 & 0.51 & 0.90 [0.88, 0.92] \\
64 & 0.01 & 0.30 & 0.34 & 0.35 & 0.06 & 0.51 & 0.53 & 0.52 & 0.90 [0.88, 0.92] \\
96 & 0.00 & 0.30 & 0.34 & 0.32 & 0.03 & 0.48 & 0.49 & 0.48 & 0.90 [0.87, 0.92] \\
128 & 0.00 & 0.28 & 0.31 & 0.25 & 0.00 & 0.50 & 0.48 & 0.36 & 0.88 [0.86, 0.90] \\
\midrule\multicolumn{10}{@{}l}{\textit{Qwen3.5-27B, signs, 200 held-out images}} \\
4 & 0.13 & 0.23 & 0.24 & 0.24 & 0.36 & 0.55 & 0.57 & 0.55 & 0.89 [0.87, 0.91] \\
8 & 0.07 & 0.23 & 0.24 & 0.24 & 0.29 & 0.54 & 0.56 & 0.55 & 0.89 [0.87, 0.91] \\
16 & 0.03 & 0.21 & 0.24 & 0.23 & 0.15 & 0.52 & 0.55 & 0.55 & 0.89 [0.87, 0.91] \\
24 & 0.01 & 0.19 & 0.24 & 0.23 & 0.07 & 0.51 & 0.53 & 0.55 & 0.89 [0.87, 0.91] \\
32 & 0.01 & 0.17 & 0.24 & 0.23 & 0.05 & 0.47 & 0.55 & 0.55 & 0.89 [0.87, 0.91] \\
48 & 0.00 & 0.17 & 0.23 & 0.24 & -0.01 & 0.45 & 0.51 & 0.53 & 0.89 [0.87, 0.91] \\
64 & 0.00 & 0.18 & 0.25 & 0.23 & 0.00 & 0.43 & 0.49 & 0.51 & 0.89 [0.87, 0.91] \\
96 & 0.00 & 0.20 & 0.23 & 0.23 & 0.01 & 0.43 & 0.43 & 0.45 & 0.88 [0.86, 0.91] \\
128 & 0.00 & 0.21 & 0.23 & 0.17 & -0.01 & 0.39 & 0.40 & 0.41 & 0.86 [0.84, 0.89] \\
\midrule\multicolumn{10}{@{}l}{\textit{Mistral-Small-3.1-24B, signs, 200 held-out images}} \\
4 & 0.63 & 0.77 & 0.76 & 0.77 & 0.84 & 0.97 & 0.96 & 0.97 & 0.87 [0.84, 0.89] \\
8 & 0.46 & 0.77 & 0.76 & 0.77 & 0.61 & 0.97 & 0.96 & 0.97 & 0.87 [0.84, 0.89] \\
16 & 0.26 & 0.77 & 0.76 & 0.77 & 0.38 & 0.96 & 0.96 & 0.97 & 0.87 [0.84, 0.89] \\
24 & 0.10 & 0.77 & 0.74 & 0.77 & 0.19 & 0.96 & 0.95 & 0.97 & 0.87 [0.84, 0.89] \\
32 & 0.07 & 0.75 & 0.74 & 0.77 & 0.11 & 0.95 & 0.95 & 0.97 & 0.87 [0.85, 0.89] \\
48 & 0.03 & 0.74 & 0.72 & 0.76 & 0.07 & 0.95 & 0.93 & 0.96 & 0.87 [0.85, 0.90] \\
64 & 0.01 & 0.76 & 0.71 & 0.77 & 0.04 & 0.95 & 0.92 & 0.96 & 0.88 [0.85, 0.90] \\
96 & 0.00 & 0.76 & 0.66 & 0.74 & -0.01 & 0.95 & 0.89 & 0.93 & 0.87 [0.85, 0.89] \\
128 & 0.00 & 0.72 & 0.62 & 0.71 & 0.01 & 0.91 & 0.85 & 0.87 & 0.87 [0.84, 0.89] \\
\midrule\multicolumn{10}{@{}l}{\textit{Qwen3-VL-8B, TextVQA, signs~rule, 200 held-out images}} \\
4 & 0.04 & 0.06 & 0.07 & 0.06 & 0.78 & 0.84 & 0.83 & 0.84 & 0.91 [0.87, 0.94] \\
8 & 0.04 & 0.07 & 0.07 & 0.06 & 0.71 & 0.85 & 0.84 & 0.84 & 0.91 [0.87, 0.94] \\
16 & 0.04 & 0.06 & 0.06 & 0.06 & 0.67 & 0.85 & 0.85 & 0.84 & 0.92 [0.88, 0.95] \\
24 & 0.03 & 0.05 & 0.06 & 0.06 & 0.62 & 0.85 & 0.84 & 0.84 & 0.92 [0.88, 0.95] \\
32 & 0.03 & 0.05 & 0.06 & 0.06 & 0.59 & 0.85 & 0.84 & 0.84 & 0.92 [0.88, 0.95] \\
48 & 0.01 & 0.06 & 0.07 & 0.06 & 0.54 & 0.85 & 0.83 & 0.82 & 0.91 [0.86, 0.94] \\
64 & 0.01 & 0.06 & 0.06 & 0.06 & 0.50 & 0.86 & 0.82 & 0.82 & 0.90 [0.86, 0.94] \\
96 & 0.01 & 0.06 & 0.06 & 0.06 & 0.48 & 0.85 & 0.82 & 0.80 & 0.91 [0.86, 0.94] \\
128 & 0.01 & 0.04 & 0.06 & 0.06 & 0.48 & 0.84 & 0.82 & 0.80 & 0.90 [0.85, 0.94] \\
\midrule\multicolumn{10}{@{}l}{\textit{Qwen3-VL-8B, fresh TextVQA, signs~rule, 392 held-out images}} \\
4 & 0.02 & 0.03 & 0.03 & 0.03 & 0.89 & 0.93 & 0.93 & 0.94 & 0.91 [0.88, 0.93] \\
8 & 0.02 & 0.03 & 0.03 & 0.03 & 0.87 & 0.93 & 0.93 & 0.93 & 0.90 [0.87, 0.93] \\
16 & 0.01 & 0.03 & 0.04 & 0.03 & 0.81 & 0.92 & 0.93 & 0.93 & 0.90 [0.87, 0.93] \\
24 & 0.02 & 0.04 & 0.03 & 0.04 & 0.77 & 0.92 & 0.93 & 0.92 & 0.90 [0.87, 0.93] \\
32 & 0.01 & 0.04 & 0.03 & 0.03 & 0.75 & 0.92 & 0.93 & 0.92 & 0.88 [0.85, 0.92] \\
48 & 0.01 & 0.04 & 0.03 & 0.04 & 0.69 & 0.92 & 0.92 & 0.92 & 0.88 [0.85, 0.91] \\
64 & 0.01 & 0.04 & 0.04 & 0.04 & 0.65 & 0.91 & 0.91 & 0.92 & 0.89 [0.85, 0.92] \\
96 & 0.01 & 0.04 & 0.03 & 0.03 & 0.64 & 0.91 & 0.91 & 0.91 & 0.88 [0.85, 0.91] \\
128 & 0.01 & 0.04 & 0.03 & 0.03 & 0.63 & 0.90 & 0.90 & 0.91 & 0.87 [0.83, 0.90] \\
\midrule\multicolumn{10}{@{}l}{\textit{Qwen2.5-VL-7B, signs, 200 held-out images}} \\
4 & 0.20 & 0.47 & 0.47 & 0.47 & 0.56 & 0.88 & 0.88 & 0.89 & 0.91 [0.89, 0.94] \\
8 & 0.07 & 0.46 & 0.46 & 0.47 & 0.40 & 0.88 & 0.87 & 0.89 & 0.91 [0.89, 0.93] \\
16 & 0.01 & 0.43 & 0.45 & 0.47 & 0.17 & 0.87 & 0.87 & 0.87 & 0.91 [0.89, 0.93] \\
24 & 0.00 & 0.42 & 0.45 & 0.47 & 0.09 & 0.87 & 0.87 & 0.87 & 0.91 [0.89, 0.93] \\
32 & 0.00 & 0.38 & 0.43 & 0.46 & 0.05 & 0.87 & 0.86 & 0.85 & 0.91 [0.89, 0.93] \\
48 & 0.00 & 0.39 & 0.40 & 0.43 & 0.00 & 0.85 & 0.87 & 0.82 & 0.92 [0.89, 0.94] \\
64 & 0.00 & 0.38 & 0.40 & 0.43 & 0.01 & 0.83 & 0.85 & 0.79 & 0.91 [0.89, 0.93] \\
96 & 0.00 & 0.35 & 0.35 & 0.40 & 0.01 & 0.83 & 0.81 & 0.72 & 0.90 [0.88, 0.92] \\
128 & 0.00 & 0.33 & 0.32 & 0.35 & -0.03 & 0.83 & 0.81 & 0.63 & 0.90 [0.88, 0.92] \\
\midrule\multicolumn{10}{@{}l}{\textit{PaliGemma-2-3B, signs, 200 held-out images}} \\
4 & 0.27 & 0.38 & 0.40 & 0.39 & 0.66 & 0.80 & 0.81 & 0.81 & 0.91 [0.89, 0.93] \\
8 & 0.18 & 0.38 & 0.39 & 0.39 & 0.58 & 0.80 & 0.81 & 0.81 & 0.91 [0.89, 0.93] \\
16 & 0.10 & 0.35 & 0.39 & 0.39 & 0.36 & 0.80 & 0.81 & 0.81 & 0.91 [0.89, 0.93] \\
24 & 0.04 & 0.34 & 0.39 & 0.39 & 0.25 & 0.79 & 0.81 & 0.81 & 0.91 [0.89, 0.93] \\
32 & 0.02 & 0.31 & 0.39 & 0.40 & 0.15 & 0.79 & 0.81 & 0.81 & 0.92 [0.89, 0.93] \\
48 & 0.01 & 0.26 & 0.38 & 0.40 & 0.09 & 0.78 & 0.81 & 0.81 & 0.91 [0.89, 0.93] \\
64 & 0.00 & 0.24 & 0.37 & 0.41 & 0.05 & 0.78 & 0.81 & 0.81 & 0.91 [0.89, 0.93] \\
96 & 0.00 & 0.21 & 0.36 & 0.39 & 0.03 & 0.75 & 0.81 & 0.82 & 0.92 [0.90, 0.94] \\
128 & 0.00 & 0.21 & 0.34 & 0.40 & 0.03 & 0.73 & 0.80 & 0.82 & 0.91 [0.89, 0.93] \\
\midrule\multicolumn{10}{@{}l}{\textit{Qwen3-VL-8B, faces, signs~rule, 200 held-out people}} \\
4 & 0.01 & 0.03 & 0.03 & 0.03 & 0.24 & 0.47 & 0.46 & 0.52 & 0.85 [0.83, 0.88] \\
8 & 0.01 & 0.03 & 0.03 & 0.03 & 0.10 & 0.48 & 0.51 & 0.50 & 0.85 [0.83, 0.88] \\
16 & 0.01 & 0.04 & 0.03 & 0.03 & 0.00 & 0.46 & 0.52 & 0.48 & 0.86 [0.83, 0.88] \\
24 & 0.00 & 0.03 & 0.03 & 0.03 & -0.03 & 0.45 & 0.47 & 0.49 & 0.86 [0.83, 0.89] \\
32 & 0.00 & 0.03 & 0.03 & 0.03 & -0.09 & 0.42 & 0.40 & 0.52 & 0.86 [0.83, 0.89] \\
48 & 0.00 & 0.02 & 0.03 & 0.03 & -0.11 & 0.35 & 0.43 & 0.47 & 0.86 [0.83, 0.88] \\
64 & 0.00 & 0.01 & 0.03 & 0.03 & -0.11 & 0.35 & 0.41 & 0.46 & 0.86 [0.83, 0.88] \\
96 & 0.00 & 0.01 & 0.01 & 0.03 & -0.12 & 0.28 & 0.33 & 0.43 & 0.85 [0.82, 0.88] \\
128 & 0.00 & 0.01 & 0.01 & 0.01 & -0.11 & 0.21 & 0.33 & 0.32 & 0.83 [0.80, 0.86] \\
\midrule\multicolumn{10}{@{}l}{\textit{Qwen3-VL-8B, COCO objects, signs~rule, 200 held-out images}} \\
4 & 0.41 & 0.46 & 0.44 & 0.48 & 0.40 & 0.44 & 0.46 & 0.45 & 0.92 [0.90, 0.94] \\
8 & 0.38 & 0.46 & 0.46 & 0.46 & 0.37 & 0.43 & 0.46 & 0.46 & 0.92 [0.90, 0.94] \\
16 & 0.36 & 0.45 & 0.46 & 0.44 & 0.29 & 0.41 & 0.48 & 0.48 & 0.93 [0.92, 0.95] \\
24 & 0.33 & 0.39 & 0.45 & 0.47 & 0.20 & 0.36 & 0.48 & 0.47 & 0.93 [0.91, 0.95] \\
32 & 0.29 & 0.39 & 0.46 & 0.47 & 0.15 & 0.38 & 0.46 & 0.47 & 0.93 [0.91, 0.95] \\
48 & 0.21 & 0.40 & 0.43 & 0.48 & 0.09 & 0.33 & 0.43 & 0.49 & 0.92 [0.91, 0.94] \\
64 & 0.16 & 0.38 & 0.41 & 0.46 & 0.05 & 0.33 & 0.42 & 0.46 & 0.92 [0.91, 0.94] \\
96 & 0.12 & 0.38 & 0.39 & 0.43 & -0.05 & 0.26 & 0.40 & 0.41 & 0.91 [0.89, 0.93] \\
128 & 0.10 & 0.32 & 0.40 & 0.41 & -0.09 & 0.27 & 0.39 & 0.39 & 0.90 [0.87, 0.92] \\}

\newcommand{\SpotRecRows}{\midrule\multicolumn{8}{@{}l}{\textit{Qwen3-VL-8B, 200 held-out signs}} \\
unmodified & 0.98 & 1.00 & 0.99 & 0.35 & 0.99 & 1.00 [1.00, 1.00] & 1.00 \\
content only & 0.37 & 0.47 & 0.48 & 0.01 & 0.45 & 0.56 [0.48, 0.62] & 0.84 \\
+ nearest 48 & 0.22 & 0.43 & 0.38 & 0.01 & 0.36 & 0.48 [0.41, 0.55] & 0.79 \\
+ predicted readers 48 & 0.01 & 0.01 & 0.01 & 0.01 & 0.01 & 0.02 [0.01, 0.04] & 0.29 \\
keep only predicted readers & 0.47 & 0.61 & 0.59 & 0.09 & 0.57 & 0.67 [0.59, 0.72] & 0.89 \\
pixel occlusion & 0.00 & 0.00 & 0.00 & 0.01 & 0.00 & 0.01 [0.00, 0.04] & 0.26 \\
\midrule\multicolumn{8}{@{}l}{\textit{Qwen3.5-9B, 200 held-out signs}} \\
unmodified & 0.97 & 1.00 & 0.99 & 0.23 & 0.99 & 1.00 [1.00, 1.00] & 1.00 \\
content only & 0.30 & 0.24 & 0.35 & 0.01 & 0.34 & 0.40 [0.33, 0.47] & 0.65 \\
+ nearest 32 & 0.26 & 0.20 & 0.34 & 0.01 & 0.32 & 0.38 [0.30, 0.44] & 0.62 \\
+ predicted readers 32 & 0.00 & 0.00 & 0.00 & 0.01 & 0.00 & 0.01 [0.00, 0.01] & 0.28 \\
keep only predicted readers & 0.48 & 0.46 & 0.53 & 0.12 & 0.53 & 0.55 [0.48, 0.61] & 0.72 \\
pixel occlusion & 0.00 & 0.00 & 0.00 & 0.01 & 0.00 & 0.01 [0.00, 0.01] & 0.27 \\
\midrule\multicolumn{8}{@{}l}{\textit{Qwen2.5-VL-7B, 200 held-out signs}} \\
unmodified & 0.99 & 0.99 & 1.00 & 0.69 & 0.99 & 1.00 [1.00, 1.00] & 1.00 \\
content only & 0.47 & 0.40 & 0.49 & 0.02 & 0.47 & 0.58 [0.52, 0.66] & 0.92 \\
+ nearest 32 & 0.41 & 0.34 & 0.47 & 0.03 & 0.38 & 0.56 [0.48, 0.62] & 0.91 \\
+ predicted readers 32 & 0.01 & 0.00 & 0.00 & 0.01 & 0.00 & 0.01 [0.00, 0.03] & 0.28 \\
keep only predicted readers & 0.72 & 0.67 & 0.74 & 0.16 & 0.77 & 0.80 [0.74, 0.85] & 0.94 \\
pixel occlusion & 0.00 & 0.00 & 0.00 & 0.01 & 0.00 & 0.01 [0.00, 0.03] & 0.20 \\
\midrule\multicolumn{8}{@{}l}{\textit{Mistral-Small-3.1-24B, 200 held-out signs}} \\
unmodified & 0.99 & 0.99 & 0.99 & 0.62 & 0.99 & 1.00 [1.00, 1.00] & 1.00 \\
content only & 0.61 & 0.72 & 0.77 & 0.12 & 0.77 & 0.82 [0.77, 0.87] & 0.97 \\
+ nearest 96 & 0.56 & 0.64 & 0.73 & 0.18 & 0.76 & 0.80 [0.74, 0.85] & 0.96 \\
+ predicted readers 96 & 0.00 & 0.00 & 0.00 & 0.01 & 0.00 & 0.01 [0.00, 0.01] & 0.26 \\
keep only predicted readers & 0.77 & 0.82 & 0.84 & 0.40 & 0.88 & 0.89 [0.84, 0.94] & 0.97 \\
pixel occlusion & 0.00 & 0.00 & 0.00 & 0.01 & 0.00 & 0.01 [0.00, 0.01] & 0.26 \\}
\newcommand{\SpotRecModels}{Qwen3-VL-8B, Qwen3.5-9B, Qwen2.5-VL-7B and Mistral-Small-3.1-24B\xspace}

\newcommand{\SpotAcqSample}{Qwen3-VL-8B: words 450 training and 200 test signs, faces 400 training and 96 test photographs; Qwen3.5-9B: words 450 training and 200 test signs, faces 400 training and 96 test photographs\xspace}

\newcommand{\SpotWinRows}{Qwen3-VL-8B & words & 400 & enc.~17$\to$enc.~18 & 0.78 & \parbox[t]{0.5\linewidth}{\raggedright\strut enc.~13~-0.04; enc.~14~-0.03; enc.~15~0.10; enc.~16~0.10; enc.~17~0.28; enc.~18~0.52; enc.~19~0.65; enc.~20~0.82; enc.~21~0.82; dec.~input~0.86\strut} \\
Qwen3-VL-8B & faces & 62 & enc.~26$\to$enc.~27 & 0.68 & \parbox[t]{0.5\linewidth}{\raggedright\strut enc.~23~0.29; enc.~24~0.30; enc.~25~0.38; enc.~26~0.46; enc.~27~0.56; dec.~input~0.56\strut} \\
Qwen3.5-9B & words & 400 & enc.~19$\to$enc.~20 & 0.93 & \parbox[t]{0.5\linewidth}{\raggedright\strut enc.~13~0.02; enc.~14~0.04; enc.~15~0.07; enc.~16~0.09; enc.~17~0.20; enc.~18~0.36; enc.~19~0.40; enc.~20~0.55; enc.~21~0.57; dec.~input~0.65\strut} \\
Qwen3.5-9B & faces & 62 & $>$ dec.\ input & -- & \parbox[t]{0.5\linewidth}{\raggedright\strut enc.~21~0.21; enc.~22~0.20; enc.~23~0.27; enc.~24~0.27; enc.~25~0.31; enc.~26~0.35; enc.~27~0.38; dec.~input~0.38\strut} \\
Qwen3.5-27B & words & 200 & enc.~26$\to$enc.~27 & 0.61 & \parbox[t]{0.5\linewidth}{\raggedright\strut enc.~23~0.44; enc.~24~0.44; enc.~25~0.50; enc.~26~0.48; enc.~27~0.58; dec.~input~0.58\strut} \\
Qwen3.5-27B & faces & 60 & $>$ dec.\ input & -- & \parbox[t]{0.5\linewidth}{\raggedright\strut enc.~21~0.12; enc.~22~0.16; enc.~23~0.14; enc.~24~0.13; enc.~25~0.14; enc.~26~0.19; enc.~27~0.20; dec.~input~0.19\strut} \\
Qwen3.8-27B & words & 200 & dec.~14$\to$dec.~15 & 0.80 & \parbox[t]{0.5\linewidth}{\raggedright\strut dec.~input~0.11; dec.~8~0.15; dec.~9~0.16; dec.~10~0.22; dec.~11~0.33; dec.~12~0.37; dec.~13~0.36; dec.~14~0.38; dec.~15~0.55; dec.~16~0.53\strut} \\
Qwen3.8-27B & faces & 60 & dec.~30$\to$dec.~31 & 0.86 & \parbox[t]{0.5\linewidth}{\raggedright\strut dec.~input~0.23; dec.~24~0.23; dec.~25~0.26; dec.~26~0.31; dec.~27~0.41; dec.~28~0.44; dec.~29~0.42; dec.~30~0.43; dec.~31~0.68; dec.~32~0.74\strut} \\
InternVL3.5-8B & words & 400 & dec.~2$\to$dec.~3 & 1.00 & \parbox[t]{0.5\linewidth}{\raggedright\strut dec.~input~-0.08; dec.~1~0.00; dec.~2~0.03; dec.~3~0.68\strut} \\
InternVL3.5-8B & faces & 62 & dec.~13$\to$dec.~14 & 0.57 & \parbox[t]{0.5\linewidth}{\raggedright\strut dec.~input~0.09; dec.~12~0.20; dec.~13~0.46; dec.~14~0.58\strut} \\
Gemma-4-31B & words & 200 & dec.~12$\to$dec.~13 & 0.37 & \parbox[t]{0.5\linewidth}{\raggedright\strut dec.~input~-0.03; dec.~12~0.46; dec.~13~0.53; dec.~14~0.51; dec.~15~0.57; dec.~16~0.53\strut} \\
Gemma-4-31B & faces & 60 & dec.~28$\to$dec.~29 & 0.57 & \parbox[t]{0.5\linewidth}{\raggedright\strut dec.~input~-0.01; dec.~24~0.07; dec.~25~0.11; dec.~26~0.21; dec.~27~0.29; dec.~28~0.49; dec.~29~0.88; dec.~30~0.94; dec.~31~0.95; dec.~32~0.98\strut} \\}
\newcommand{\SpotWinQvWord}{enc.\ 17$\to$enc.\ 18\xspace}
\newcommand{\SpotWinQnWord}{enc.\ 19$\to$enc.\ 20\xspace}
\newcommand{\SpotModelRows}{Gemma-4-31B & \texttt{google/gemma-4-31B-it} & \texttt{842da3794eaa} \\
Mistral-Small-3.1-24B & \texttt{mistralai/Mistral-Small-3.1-24B-Instruct-2503} & \texttt{68faf511d618} \\
Qwen3.5-27B & \texttt{Qwen/Qwen3.5-27B} & \texttt{fc05daec18b0} \\}
\newcommand{\SpotQvGR}{0.95 [0.85, 1.04]\xspace}
\newcommand{\SpotQvGF}{0.98 [0.94, 1.00]\xspace}
\newcommand{\SpotQvK}{48\xspace}
\newcommand{\SpotLargeGR}{0.96 [0.93, 1.00]\xspace}
\newcommand{\SpotLargeGF}{1.00 [0.99, 1.00]\xspace}
\newcommand{\SpotLargeN}{1000\xspace}
\newcommand{\SpotLargeRel}{494 of 496\xspace}
\newcommand{\SpotTvHeldN}{200\xspace}
\newcommand{\SpotTvHeldGNc}{0.90 [0.75, 1.05]\xspace}

\newcommand{\SpotTvFreshN}{392\xspace}
\newcommand{\SpotTvFreshGNc}{1.02 [0.84, 1.23]\xspace}

\newcommand{\SpotTvFreshGAll}{1.00 [0.82, 1.22]\xspace}
\newcommand{\SpotTvFreshUMinus}{-0.02 [-0.03, 0.00]\xspace}
\newcommand{\SpotTvFreshCtrlMax}{0.08\xspace}

\newcommand{\suOpN}{300\xspace}
\newcommand{\suOpLiveAgreeMin}{0.99\xspace}

\newcommand{\suOpGLo}{1.00\xspace}
\newcommand{\suOpGHi}{1.02\xspace}
\newcommand{\suOpKeepLo}{0.85\xspace}
\newcommand{\suOpKeepHi}{0.89\xspace}
\newcommand{\suOpNearMax}{0.06\xspace}
\newcommand{\suOpIvGapMax}{0.03\xspace}
\newcommand{\suOpCalibN}{128\xspace}
\newcommand{\suOpPosCalibN}{64\xspace}
\newcommand{\suPrBudLo}{11\xspace}
\newcommand{\suPrBudMid}{22\xspace}
\newcommand{\suPrBudHi}{33\xspace}

\newcommand{\suPrQvImg}{714\xspace}
\newcommand{\suPrQvBox}{98\xspace}
\newcommand{\suPrQvLiveN}{200\xspace}
\newcommand{\suPrQvLiveStock}{84.2\xspace}
\newcommand{\suPrQvLiveHarness}{84.2\xspace}
\newcommand{\suPrPgDense}{75.5\xspace}
\newcommand{\suPrPgImg}{1024\xspace}
\newcommand{\suPrPgBox}{132\xspace}

\newcommand{\suPrPgLiveStock}{73.7\xspace}
\newcommand{\suPrPgLiveHarness}{73.7\xspace}

\newcommand{\suIvDense}{64.7\xspace}

\newcommand{\suIvFvLo}{$-$2.6\xspace}
\newcommand{\suIvFvHi}{$-$0.3\xspace}
\newcommand{\suFixK}{16\xspace}
\newcommand{\suFixQvFvTopup}{4.3\xspace}
\newcommand{\suFixQvFvTopupCI}{[2.5, 6.2]\xspace}
\newcommand{\suFixQvFvAdded}{7.7\xspace}
\newcommand{\suFixNq}{974\xspace}
\newcommand{\suFixQvCostLo}{3.5\xspace}
\newcommand{\suFixQvCostHi}{11.0\xspace}
\newcommand{\suFixPgCostLo}{1.4\xspace}
\newcommand{\suFixPgCostHi}{4.8\xspace}
\newcommand{\suRandCostLo}{4.4\xspace}
\newcommand{\suRandCostHi}{6.8\xspace}

\newcommand{\suDvN}{500\xspace}
\newcommand{\suDvDense}{95.1\xspace}
\newcommand{\suDvFvGainLo}{5.7\xspace}
\newcommand{\suDvFvGainMid}{8.2\xspace}
\newcommand{\suUtRuns}{four\xspace}
\newcommand{\suUtPredMax}{0.011\xspace}
\newcommand{\suUtNearLo}{0.066\xspace}
\newcommand{\suUtNearHi}{0.087\xspace}
\newcommand{\suUtNearK}{128\xspace}
\newcommand{\suCiSep}{0.53\xspace}
\newcommand{\suCiN}{1000\xspace}
\newcommand{\suCiPool}{8\xspace}
\newcommand{\suCiPatchMean}{30.2\xspace}
\newcommand{\suCiPatchSixteen}{32\xspace}

\newcommand{\suFsN}{863\xspace}
\newcommand{\suFsK}{48\xspace}
\newcommand{\suFsRdLo}{0.87\xspace}
\newcommand{\suFsRdHi}{0.91\xspace}
\newcommand{\suFsRnLo}{0.10\xspace}
\newcommand{\suFsRnHi}{0.15\xspace}
\newcommand{\suScFrN}{392\xspace}
\newcommand{\suScFrRule}{0.68\xspace}
\newcommand{\suScFrOcc}{0.68\xspace}
\newcommand{\suScFaceImg}{200\xspace}
\newcommand{\suScFacePeople}{200\xspace}
\newcommand{\suTfImg}{200\xspace}
\newcommand{\suTfPeople}{60\xspace}
\newcommand{\suScN}{200\xspace}
\newcommand{\suScTvGLo}{0.90\xspace}
\newcommand{\suScTvGHi}{1.21\xspace}
\newcommand{\suScTvCtlMax}{0.14\xspace}
\newcommand{\suScFcGLo}{0.90\xspace}
\newcommand{\suScFcGHi}{0.95\xspace}

\newcommand{\suSwLo}{0.66\xspace}
\newcommand{\suSwHi}{0.73\xspace}
\newcommand{\suSwRandLo}{0.23\xspace}
\newcommand{\suSwRandHi}{0.30\xspace}
\newcommand{\suSwKeepLo}{0.80\xspace}
\newcommand{\suSwKeepHi}{0.87\xspace}
\newcommand{\suHcThr}{0.3\xspace}
\newcommand{\suHcSgLo}{15\xspace}
\newcommand{\suHcSgTwoLo}{16\xspace}
\newcommand{\suHcWin}{18\xspace}
\newcommand{\suHcAtWinLo}{0.58\xspace}
\newcommand{\suHcAtWinHi}{0.82\xspace}
\newcommand{\suHcSLo}{10\xspace}
\newcommand{\suHcSHi}{26\xspace}
\newcommand{\suEcN}{300\xspace}
\newcommand{\suEcFzero}{0.63\xspace}
\newcommand{\suEcFsixtyfour}{0.53\xspace}
\newcommand{\suEcFall}{0.49\xspace}

\newcommand{\suEcFirstDrop}{0.11\xspace}
\newcommand{\suEcFirstDropCI}{[0.07, 0.14]\xspace}
\newcommand{\suEcAccZero}{0.89\xspace}
\newcommand{\suEcAccAll}{0.86\xspace}
\newcommand{\suEcJmid}{64\xspace}
\newcommand{\suEdN}{1000\xspace}
\newcommand{\suEdK}{4\xspace}
\newcommand{\suEdPost}{0.06\xspace}
\newcommand{\suEdPostRand}{0.00\xspace}
\newcommand{\suEdPre}{0.11\xspace}
\newcommand{\suEdPostCI}{[0.02, 0.10]\xspace}

\newcommand{\consGbBlocks}{27\xspace}%
\newcommand{\consGbLayers}{60\xspace}%
\newcommand{\consMsBlocks}{24\xspace}%
\newcommand{\consMsLayers}{40\xspace}%
\newcommand{\consQfBlocks}{27\xspace}%
\newcommand{\consQfLayers}{64\xspace}%
\newcommand{\consModelsWord}{twelve\xspace}%
\newcommand{\consXsImg}{500\xspace}%
\newcommand{\consSwImgQv}{1{,}000\xspace}%
\newcommand{\consSwLeakQv}{863\xspace}%
\newcommand{\consSwImgOther}{500\xspace}%
\newcommand{\consHeldSigns}{1{,}000\xspace}%
\newcommand{\consHubImg}{500\xspace}%
\newcommand{\consBoxImg}{500\xspace}%
\newcommand{\consCostImg}{50\xspace}%

\newcommand{\sqN}{5{,}000\xspace}%
\newcommand{\sqImgN}{3{,}166\xspace}%
\newcommand{\sqDense}{84.3\xspace}%
\newcommand{\sqKq}{48\xspace}%
\newcommand{\sqKnine}{32\xspace}%
\newcommand{\sqNineN}{5{,}000\xspace}%
\newcommand{\sqNineDense}{85.4\xspace}%
\newcommand{\sqNineOwnN}{4{,}868\xspace}%
\newcommand{\sqNineOwnImg}{3{,}084\xspace}%
\newcommand{\sqNoBox}{115\xspace}%
\newcommand{\sqRoMax}{2.3\xspace}%
\newcommand{\sqGainLo}{3.4\xspace}%
\newcommand{\sqGainHi}{12.5\xspace}%
\newcommand{\sqVzRing}{4.3\xspace}%
\newcommand{\sqVzRingCI}{[$-$5.3, $-$3.3]\xspace}%
\newcommand{\sqDivQ}{1.26\xspace}%
\newcommand{\sqFvShare}{8.0\xspace}%
\newcommand{\sqRdShare}{10.9\xspace}%
\newcommand{\sqVzShare}{6.1\xspace}%
\newcommand{\sqTtRdShare}{22.0\xspace}%
\newcommand{\sqTtDiv}{0.6\xspace}%
\newcommand{\sqTtDivCI}{[$-$0.2, 1.5]\xspace}%
\newcommand{\sqTtDivShare}{25.3\xspace}%
\newcommand{\sqBudLo}{11\xspace}%
\newcommand{\sqBudMid}{22\xspace}%
\newcommand{\sqNineRdShare}{11.0\xspace}%
\newcommand{\sqNineRatio}{1.7\xspace}%
\newcommand{\sqDetShareLo}{77\xspace}%
\newcommand{\sqDetShareHi}{90\xspace}%
\newcommand{\sqDetNoBox}{144\xspace}%
\newcommand{\sqDetImg}{3{,}063\xspace}%
\newcommand{\sqRosImg}{3{,}082\xspace}%
\newcommand{\sqDetMed}{14\xspace}%
\newcommand{\sqRosMed}{8\xspace}%
\newcommand{\sqLocN}{2{,}141\xspace}%
\newcommand{\sqTouch}{92.6\xspace}%
\newcommand{\sqHalf}{85.2\xspace}%
\newcommand{\sqRecall}{0.68\xspace}%
\newcommand{\sqPrec}{0.67\xspace}%
\newcommand{\sqDetMsH}{30\xspace}%
\newcommand{\sqDetPninetyH}{38\xspace}%
\newcommand{\sqDetMsF}{23\xspace}%
\newcommand{\sqDetPninetyF}{28\xspace}%
\newcommand{\sqDetTimedN}{3{,}156\xspace}%
\newcommand{\sqDetWarm}{10\xspace}%
\newcommand{\sqCbMeanMax}{0.4\xspace}%
\newcommand{\sqTEnc}{19.1\xspace}%
\newcommand{\sqTEncCap}{26.1\xspace}%
\newcommand{\sqTScore}{8.6\xspace}%
\newcommand{\sqTPrefill}{32.0\xspace}%
\newcommand{\sqTGen}{105.5\xspace}%
\newcommand{\sqTCap}{7.0\xspace}%
\newcommand{\sqTOver}{16\xspace}%
\newcommand{\sqTRows}{200\xspace}%
\newcommand{\sqTImg}{196\xspace}%
\newcommand{\sqBoot}{2{,}000\xspace}%
\newcommand{\sqDetThreads}{8\xspace}%
\newcommand{\sqPgFvGain}{4.0\xspace}%
\newcommand{\sqPrN}{1{,}000\xspace}%

\newcommand{\nwPmFolds}{five\xspace}%
\newcommand{\nwPmBoot}{2{,}000\xspace}%
\newcommand{\nwPmDen}{0.75\xspace}%
\newcommand{\nwPmN}{1{,}000\xspace}%
\newcommand{\nwPmK}{eight\xspace}%
\newcommand{\nwClipK}{12.5\xspace}%
\newcommand{\nwClipFill}{(122, 116, 104)\xspace}%
\newcommand{\nwClipSide}{336\xspace}%
\newcommand{\nwClipBits}{16\xspace}%
\newcommand{\nwClipTensors}{391\xspace}%
\newcommand{\nwClipPenBlock}{22\xspace}%
\newcommand{\nwClipLastBlock}{23\xspace}%
\newcommand{\nwClipBlocks}{24\xspace}%
\newcommand{\nwWin}{four\xspace}%
\newcommand{\nwClipPenMax}{0.25\xspace}%
\newcommand{\nwClipPenMaxCI}{[0.20,~0.30]\xspace}%
\newcommand{\nwClipPenWinLo}{18\xspace}%
\newcommand{\nwClipPenWinHi}{22\xspace}%
\newcommand{\nwClipLastMax}{0.13\xspace}%
\newcommand{\nwClipLastMaxCI}{[0.08,~0.18]\xspace}%
\newcommand{\nwQtTensors}{327\xspace}%
\newcommand{\nwQtRelDiff}{1.1\xspace}%
\newcommand{\nwGa}{0--8\xspace}%
\newcommand{\nwGb}{9--17\xspace}%
\newcommand{\nwGc}{18--26\xspace}%
\newcommand{\nwQtBlocks}{27\xspace}%
\newcommand{\nwQtWinLo}{23\xspace}%
\newcommand{\nwQtWinHi}{27\xspace}%
\newcommand{\nwQnine}{0.55\xspace}%
\newcommand{\nwQnineCI}{[0.50,~0.61]\xspace}%
\newcommand{\nwQtwo}{0.10\xspace}%
\newcommand{\nwQtwoCI}{[0.05,~0.15]\xspace}%
\newcommand{\nwQdiff}{0.45\xspace}%
\newcommand{\nwQdiffCI}{[0.38,~0.52]\xspace}%
\newcommand{\nwQthr}{0.30\xspace}%
\newcommand{\nwQonset}{18\xspace}%
\newcommand{\nwQtwoMax}{0.10\xspace}%
\newcommand{\nwQrise}{15\xspace}%
\newcommand{\nwSwCalib}{128\xspace}%
\newcommand{\nwSwNone}{0.10\xspace}%
\newcommand{\nwSwEarly}{0.13\xspace}%
\newcommand{\nwSwMid}{0.38\xspace}%
\newcommand{\nwSwLate}{0.02\xspace}%
\newcommand{\nwSwComp}{0.03\xspace}%
\newcommand{\nwSwShare}{61\xspace}%
\newcommand{\nwHrN}{200\xspace}%
\newcommand{\nwHrNa}{274\xspace}%
\newcommand{\nwHrNb}{1{,}099\xspace}%
\newcommand{\nwHrOwnTa}{32.4\xspace}%
\newcommand{\nwHrOwnTb}{104.1\xspace}%
\newcommand{\nwHrKa}{48\xspace}%
\newcommand{\nwHrKb}{192.4\xspace}%
\newcommand{\nwHrKbLo}{179\xspace}%
\newcommand{\nwHrKbHi}{201\xspace}%
\newcommand{\nwHrKshareB}{17.9\xspace}%
\newcommand{\nwHrBlkLo}{18\xspace}%
\newcommand{\nwHrBlkHi}{22\xspace}%
\newcommand{\nwHrPixMult}{four\xspace}%
\newcommand{\nwHrChkIds}{20\xspace}%
\newcommand{\nwHrChkRows}{100\xspace}%
\newcommand{\nwHrChkW}{99\xspace}%
\newcommand{\nwHrChkF}{99\xspace}%
\newcommand{\nwHrOwnRa}{0.77\xspace}%
\newcommand{\nwHrOwnFa}{48\xspace}%
\newcommand{\nwHrOwnRb}{0.95\xspace}%
\newcommand{\nwHrOwnFb}{72\xspace}%
\newcommand{\nwHrGRb}{0.85\xspace}%
\newcommand{\nwHrGFb}{0.98\xspace}%
\newcommand{\nwHrRandGRb}{0.00\xspace}%
\newcommand{\nwHrRandGFb}{0.03\xspace}%
\newcommand{\nwCpN}{200\xspace}%
\newcommand{\nwCpCells}{four\xspace}%
\newcommand{\nwCpGapMin}{4\xspace}%
\newcommand{\nwCpSkip}{18\xspace}%
\newcommand{\nwCpBg}{218\xspace}%
\newcommand{\nwCpJacLo}{0.09\xspace}%
\newcommand{\nwCpJacHi}{0.23\xspace}%
\newcommand{\nwCpBAHi}{0.21\xspace}%
\newcommand{\nwCpBBLo}{0.82\xspace}%
\newcommand{\nwCpBBHi}{0.98\xspace}%
\newcommand{\nwCpRandHi}{0.07\xspace}%
\newcommand{\nwRpN}{200\xspace}%
\newcommand{\nwRpK}{48\xspace}%
\newcommand{\nwRpCell}{32\xspace}%
\newcommand{\nwRpDraws}{50\xspace}%
\newcommand{\nwRpBoot}{2{,}000\xspace}%
\newcommand{\nwRpJacE}{0.97\xspace}%
\newcommand{\nwRpRowR}{83\xspace}%
\newcommand{\nwRpRowM}{58\xspace}%
\newcommand{\nwRpRowAll}{61\xspace}%
\newcommand{\nwRpRow}{1.41\xspace}%
\newcommand{\nwRpRowCI}{[1.37,~1.46]\xspace}%
\newcommand{\nwRpLum}{0.62\xspace}%
\newcommand{\nwRpLumCI}{[0.56,~0.70]\xspace}%
\newcommand{\nwRpEdge}{0.68\xspace}%
\newcommand{\nwRpEdgeCI}{[0.62,~0.74]\xspace}%
\newcommand{\nwRpLumTwo}{0.62\xspace}%
\newcommand{\nwRpEdgeTwo}{0.67\xspace}%
\newcommand{\nwRpLumPxR}{14.3\xspace}%
\newcommand{\nwRpLumPxM}{26.4\xspace}%
\newcommand{\nwRpNormR}{43\xspace}%
\newcommand{\nwRpNormM}{51\xspace}%
\newcommand{\nwRpBRow}{1.50\xspace}%
\newcommand{\nwRpBLum}{0.71\xspace}%
\newcommand{\nwRpBEdge}{0.72\xspace}%
\newcommand{\nwRpDistMed}{3\xspace}%
\newcommand{\nwRpDistQc}{7\xspace}%
\newcommand{\nwRpSfBgA}{45\xspace}%
\newcommand{\nwRpSfBgACI}{[43,~46]\xspace}%
\newcommand{\nwRpSfBgB}{45\xspace}%
\newcommand{\nwRpSfWord}{88\xspace}%
\newcommand{\nwRpSfWordCI}{[87,~89]\xspace}%
\newcommand{\nwRpSfNull}{27\xspace}%
\newcommand{\nwRpSfNullCI}{[26,~28]\xspace}%
\newcommand{\nwRpSfBoot}{10{,}000\xspace}%
\newcommand{\nwRpThreeN}{100\xspace}%
\newcommand{\nwRpResized}{41\xspace}%
\newcommand{\nwRpOther}{200\xspace}%
\newcommand{\nwRpCore}{12.7\xspace}%

\usepackage{longtable}
\usepackage{float}
\usepackage{placeins}
\usepackage{needspace}
\def\ncAcqSplit#1: #2; #3: #4\xspace{\def\SpotAcqSampleNC{#1, #2; #3, #4}}
\expandafter\ncAcqSplit\SpotAcqSample
\definecolor{cvprblue}{rgb}{0.21,0.49,0.74}
\usepackage[pagebackref,breaklinks,colorlinks,allcolors=cvprblue]{hyperref}
\hypersetup{pdfcreator={},pdfproducer={}}\pdfsuppressptexinfo=-1
\pdftrailerid{reader-tokens-main}
\title{Deleting a Word's Visual Tokens Does Not Delete the Word:\\Vision Encoders Copy It into Reader Tokens}
\author{Srinivas Harish\\
New York University\\
{\tt\small srinivas.harish@nyu.edu}}
\begin{document}
\maketitle
\begin{abstract}
Vision-language models receive an image as a grid of visual tokens, and token pruning, merging and redaction assume that each token carries what its cell shows.
We test this assumption by deleting the tokens of printed words, faces and objects at chosen depths in twelve models and comparing each deletion with pixel occlusion.
Six encoders from three model families copy a printed word into about a sixth of the image's tokens, which we call its readers.
The other models read the word from its own tokens in the decoder.
A rule that we froze after calibration selects the readers from one forward pass.
Deleting them with the word's tokens removed the word, patching another word's states into them made the model name that word, and blocking attention to the word's patches prevented the copy.
The position of the text and the surrounding image decide which tokens become readers, whichever word is written.
When a pruner kept \clPrBudLo\% of Qwen3-VL-8B's image tokens, a reserve for the readers raised TextVQA accuracy under five pruners and random selection, about as much as one for the text's own tokens.
\end{abstract}

\section{Introduction}
\label{sec:intro}

Models such as Qwen3-VL~\cite{bai2025qwen}, InternVL3.5~\cite{wang2025internvl} and Gemma-4~\cite{gemma2026gemma4} pass an image to their language model as one token per cell of a grid.
\rfourhas{fig1_readers}{%
\begin{figure}[t]
\centering
\rfourfig{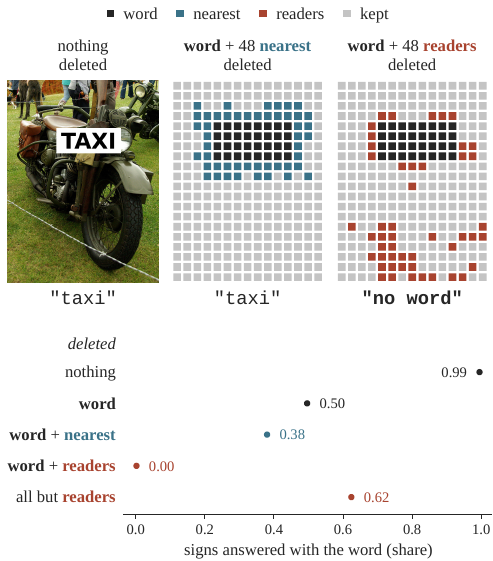}{figures/fig1_readers.pdf}{\figReadersCaption}{\columnwidth}
\label{fig:readers}
\end{figure}}{}%
Methods that act on these tokens make the assumption that a token carries what its cell shows.
Pruning drops the tokens judged least useful~\cite{chen2024image,zhang2024sparsevlm,shang2024llava}, merging averages similar tokens~\cite{bolya2022token}, and redaction deletes the tokens that cover a face or a line of text~\cite{young2025vision}.
Interpretability studies share this assumption when they ablate an object's tokens, and in LLaVA-1.5 and InternVL3.5 they found the object's information inside its boundary~\cite{neo2024interpreting,schaumloffel2026mechanisms}.

\rfourhas{fig1_readers}{}{%
\begin{figure*}[t]
\centering
\includegraphics[width=\textwidth]{figures/fig1_readers.pdf}
\caption{\figReadersCaption}
\label{fig:readers}
\end{figure*}}

\begin{table*}[t]
\centering
\footnotesize
\setlength{\tabcolsep}{4pt}
\begin{tabular}{@{}lcccccc@{}}
\toprule
& \multicolumn{2}{c}{Object, POPE presence retention} & \multicolumn{2}{c}{Word on a sign, naming retention} & \multicolumn{2}{c}{Face, naming retention} \\
\cmidrule(lr){2-3}\cmidrule(lr){4-5}\cmidrule(lr){6-7}
Model & tokens deleted & pixels occluded & tokens deleted & pixels occluded & tokens deleted & pixels occluded \\
\midrule
Qwen2.5-VL-7B & -- & -- & 0.91 {\footnotesize[0.85, 0.95]} & 0.05 {\footnotesize[$-$0.03, 0.14]} & 0.29 {\footnotesize[0.15, 0.42]} & 0.00 {\footnotesize[$-$0.12, 0.12]} \\
Qwen3-VL-8B & 0.70 {\footnotesize[0.66, 0.73]} & 0.18 {\footnotesize[0.15, 0.21]} & 0.87 {\footnotesize[0.83, 0.91]} & $-$0.04 {\footnotesize[$-$0.09, 0.02]} & 0.57 {\footnotesize[0.48, 0.67]} & 0.05 {\footnotesize[$-$0.05, 0.15]} \\
Qwen3.5-9B & 0.69 {\footnotesize[0.66, 0.72]} & 0.17 {\footnotesize[0.14, 0.20]} & 0.66 {\footnotesize[0.60, 0.71]} & 0.00 {\footnotesize[$-$0.06, 0.05]} & 0.40 {\footnotesize[0.30, 0.50]} & 0.09 {\footnotesize[$-$0.01, 0.19]} \\
Qwen3.5-27B & 0.64 {\footnotesize[0.58, 0.69]} & 0.31 {\footnotesize[0.26, 0.36]} & 0.59 {\footnotesize[0.50, 0.67]} & $-$0.08 {\footnotesize[$-$0.15, $-$0.01]} & 0.18 {\footnotesize[0.02, 0.33]} & $-$0.05 {\footnotesize[$-$0.19, 0.10]} \\
Qwen3.8-27B & 0.65 {\footnotesize[0.62, 0.69]} & 0.36 {\footnotesize[0.32, 0.40]} & 0.08 {\footnotesize[0.02, 0.14]} & $-$0.01 {\footnotesize[$-$0.07, 0.04]} & 0.18 {\footnotesize[0.07, 0.27]} & 0.00 {\footnotesize[$-$0.09, 0.09]} \\
InternVL3.5-8B & 0.45 {\footnotesize[0.41, 0.49]} & 0.25 {\footnotesize[0.21, 0.29]} & $-$0.08 {\footnotesize[$-$0.13, $-$0.03]} & $-$0.04 {\footnotesize[$-$0.10, 0.01]} & 0.07 {\footnotesize[$-$0.10, 0.23]} & 0.00 {\footnotesize[$-$0.16, 0.15]} \\
Gemma-4-E4B & 0.34 {\footnotesize[0.29, 0.40]} & 0.20 {\footnotesize[0.16, 0.25]} & $-$0.01 {\footnotesize[$-$0.09, 0.07]} & $-$0.01 {\footnotesize[$-$0.09, 0.07]} & 0.02 {\footnotesize[$-$0.18, 0.20]} & $-$0.02 {\footnotesize[$-$0.24, 0.16]} \\
Gemma-4-12B & 0.14 {\footnotesize[0.11, 0.17]} & 0.18 {\footnotesize[0.15, 0.21]} & $-$0.01 {\footnotesize[$-$0.07, 0.05]} & $-$0.03 {\footnotesize[$-$0.08, 0.03]} & 0.07 {\footnotesize[$-$0.07, 0.20]} & 0.03 {\footnotesize[$-$0.12, 0.18]} \\
Gemma-4-31B & 0.43 {\footnotesize[0.37, 0.48]} & 0.15 {\footnotesize[0.11, 0.20]} & $-$0.02 {\footnotesize[$-$0.10, 0.06]} & $-$0.03 {\footnotesize[$-$0.10, 0.05]} & $-$0.05 {\footnotesize[$-$0.17, 0.07]} & 0.00 {\footnotesize[$-$0.12, 0.13]} \\
PaliGemma-2-3B & -- & -- & 0.80 {\footnotesize[0.72, 0.86]} & $-$0.05 {\footnotesize[$-$0.13, 0.03]} & 0.42 {\footnotesize[0.18, 0.66]} & $-$0.15 {\footnotesize[$-$0.35, 0.05]} \\
Mistral-24B & 0.54 {\footnotesize[0.48, 0.60]} & 0.24 {\footnotesize[0.18, 0.30]} & 0.95 {\footnotesize[0.92, 0.98]} & $-$0.01 {\footnotesize[$-$0.09, 0.07]} & 0.08 {\footnotesize[$-$0.15, 0.24]} & 0.01 {\footnotesize[$-$0.17, 0.20]} \\
LLaVA-1.5-7B & -- & -- & $-$0.04 {\footnotesize[$-$0.11, 0.04]} & $-$0.03 {\footnotesize[$-$0.10, 0.05]} & $-$0.02 {\footnotesize[$-$0.22, 0.17]} & $-$0.08 {\footnotesize[$-$0.28, 0.10]} \\
 
\bottomrule
\end{tabular}
\caption{\tabInputCaption}
\label{tab:input}
\end{table*}

A vision transformer, however, lets every patch attend to every other patch in every block.
The encoder could therefore write a region's content anywhere in the image before it reaches the language model.
We ask where a region's content is once the encoder has run, and which tokens carry it (\cref{fig:readers}).

We deleted the tokens of a printed word, a face or a COCO object from a chosen depth on, in twelve models from six families.
We compared each deletion with the occlusion of the same pixels (\cref{tab:input}).
Occlusion leaves the model only the information it can infer from the rest of the image, so whatever survives our deletion beyond the occlusion level was carried by other tokens.
On Qwen3-VL-8B, our deletion of every token of a printed word left the word in about half of the free-form answers on held-out signs, while occlusion left it in none.

The word leaves its tokens in one of two ways (\cref{sec:depth}).
Six vision encoders (e.g.\ those of Qwen3-VL-8B, PaliGemma-2 and Mistral-Small-3.1) copy it into about a sixth of the image's tokens.
We call these tokens its \emph{readers}, because they read the word from its patches through attention.
Standalone SigLIP encoders already make this copy before any vision-language training.
In the other six models the word stays in its own tokens until the decoder, where the text positions read it.

We can find these readers ahead of any question (\cref{sec:readers}).
Our rule ranks visual tokens by what the region writes into each of them through attention in a few late encoder blocks.
It needs only the unmodified forward pass and the region's box, and we froze it after calibration.
Our deletion of readers with the word closed \spAGR of the gap between own-token deletion and occlusion on held-out Qwen3-VL-8B signs.

The rule also shows that the encoder places the copy by the location of the text (\cref{sec:placement}).
Readers that we chose with another word, random letters or a row of X's in the same box erased the true word almost as fully as its own readers did.
The same word on another background, in contrast, kept only part of its readers, so the position of the box and the surrounding image select the readers.

The copy affects any method that selects visual tokens after the encoder (\cref{sec:pruning}).
When a pruner keeps a small proportion of Qwen3-VL-8B's image tokens, the readers keep the text about as well as its own tokens, while the nearest tokens keep none of it.
Redaction of visual tokens that were already computed therefore has to delete the readers too.
Our contributions are the following.
\begin{itemize}
\item A comparison of token deletion with pixel occlusion in twelve models, which separates encoders that copy a printed word from models that read it in the decoder (\cref{sec:depth}).
\item We identify the readers with a training-free rule and show by deletion, activation patching and attention knockout that they carry the word's identity (\cref{sec:readers}).
\item Evidence that the text's position and the surrounding image decide which tokens become readers, independently of the word (\cref{sec:placement}).
\item Under a fixed pruning budget, a reserve for readers raises TextVQA accuracy under five pruners and random selection, by \etnFvGain points under FastV (\cref{sec:pruning}).
\end{itemize}

\section{Related Work}
\label{sec:related}

\subsection{Information Flow in Vision-Language Models}

Neo et al.~\cite{neo2024interpreting} showed in LLaVA-1.5 that the deletion of an object's tokens together with a buffer of neighbours removes most of it.
The same two-cell buffer still left a deleted word written on about half of our Qwen3-VL-8B signs, because the encoder had copied it into tokens further away.
Schaumlöffel et al.~\cite{schaumloffel2026mechanisms} ablate object tokens at the language-model input of LLaVA-1.5 and InternVL3.5 and find the information inside the object's boundary.
We observe this for printed words in those two models, although we find the opposite in six copying encoders.
Wang et al.~\cite{wang2025when}, Salazar et al.~\cite{salazar2026pathways} and Zhang et al.~\cite{zhang2025cross} trace image information to the text positions in the decoder, which is our second mechanism.

With attention knockout~\cite{geva2023dissecting}, Kaduri et al.~\cite{kaduri2024what} found object information read from the corresponding image tokens of InternVL2-76B.
Basu et al.~\cite{basu2024understanding} identified a small subset of visual tokens that carries image information in LLaVA and Phi-2.
Fan et al.~\cite{fan2026visual} report that many visual tokens are sinks and that the rest already encode objects, colours and text before the language model.
Liu et al.~\cite{liu2026provenance} observed that pruned models still answer questions about a text region of which they kept no token, and our readers are a measured carrier for such answers.
Kumar S et al.~\cite{kumar2026where} patched vision-encoder activations in CLIP and six vision-language models and located the most causal vision tokens often outside the target region.
In contrast to these studies, we compare deletion with occlusion, select a reader set before any question, separate encoders by lineage and test the readers under pruning.
Registers, high-norm tokens and attention sinks collect image-wide content in background patches~\cite{darcet2023vision,jiang2025registers,luo2025sink,shi2026registers}, while a reader carries one specific region at a low norm (\cref{sec:placement}).

\subsection{Visual Token Pruning and Redaction}

Pruning ranks visual tokens by the attention they receive from text or from a class token~\cite{chen2024image,zhang2024sparsevlm,shang2024llava}.
Other pruners keep a diverse subset without regard to the question~\cite{alvar2025divprune} or conditioned on it~\cite{zhang2025cdpruner}, or remove duplicated tokens~\cite{wen2025dart}.
VisionZip~\cite{yang2024visionzip} keeps dominant tokens and merges the rest, VisPruner~\cite{zhang2024vispruner} selects tokens by visual cues and diversity, and token merging joins tokens with similar keys~\cite{bolya2022token}.
FlowCut~\cite{tong2025flowcut} scores tokens by the information that flows through the class token across layers, whereas our score follows what one region writes into each token.
ET-Prune~\cite{etprune2026}, concurrent work whose code is not released, protects text-like regions as our reserve of the text's own tokens does.

Token-level privacy defences perturb, mask or transform the tokens that reach the language model~\cite{brachemi2025vip,syfullah2026qpriv,li2026tgap}.
Young~\cite{young2025vision} found that a wider vision-token mask did not stop the leakage of identifiers from DeepSeek-OCR, and our results suggest why.

\section{Experimental Setup}
\label{sec:setup}

\begin{figure*}[t]
\centering
\rfourfig{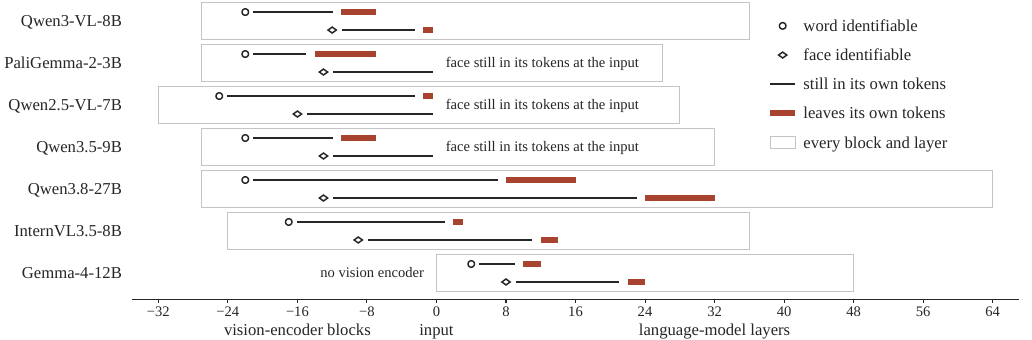}{figures/fig3_depth_v1.pdf}{\figDepthCaption}{\textwidth}
\label{fig:depth}
\end{figure*}

\subsection{Models and Stimuli}

We studied twelve instruction-tuned models from six families (Secs.~S1 and S25).
Eleven encode the image with a vision transformer, namely Qwen3-VL-8B~\cite{bai2025qwen}, Qwen3.5-9B and Qwen3.5-27B~\cite{qwen2026qwen35}, Qwen3.8-27B~\cite{qwen2026qwen38}, Qwen2.5-VL-7B~\cite{bai2025qwen25}, PaliGemma-2-3B~\cite{steiner2024paligemma} with SigLIP, InternVL3.5-8B~\cite{wang2025internvl}, Gemma-4-E4B and Gemma-4-31B~\cite{gemma2026gemma4}, Mistral-Small-3.1-24B~\cite{mistral2025small} (Mistral-24B in our tables) with a Pixtral encoder~\cite{agrawal2024pixtral}, and LLaVA-1.5-7B~\cite{liu2023improved}.
Gemma-4-12B embeds each patch on its own, so its image tokens first interact in the decoder.
PaliGemma-2 and InternVL3.5-8B take images at a fixed square size and the others at their native resolution.

We composited printed words, common nouns on a sign, into COCO images~\cite{lin2014microsoft}.
We also pasted LFW faces~\cite{huang2007labeled} onto COCO images with no person, took objects from POPE~\cite{li2023evaluating}, and drew natural words from TextVQA photographs~\cite{singh2019towards}.
LFW shows public figures in public web photographs, and with no collection of data from people, no ethics review took place.
Each question is four-way multiple choice. Its options follow a seeded random order per image. We take the option whose letter has the largest logit.

For free-form answers we used greedy decoding after ``What word is written on the sign? Answer with the word only.''
A word counts as written when it equals a maximal run of letters in the answer's first line, regardless of capitalisation.
A face counts as named when every part of the name longer than one letter appears in the answer.
Our evaluations of readers use held-out images that are disjoint from the depth measurements and from calibration.

\subsection{Interventions and Measures}

The cells $M$ of a content are the visual tokens whose image cell overlaps its box.
Our deletion sets the states of $M$ to the mean state of ADE20K images~\cite{zhou2016semantic}.
The removal of the positions, a per-position mean and the zero vector gave matching results (Sec.~S45).
Deletion at the input replaces the tokens once, at the language-model input, including Qwen3-VL-8B's DeepStack inputs~\cite{meng2024deepstack}.
Deletion from encoder block $\ell$ or decoder layer $L$ replaces $M$ at that depth and at every later one.
After it, only what other tokens took from the content before that depth can still carry the content.

Pixel occlusion fills the cells of $M$ with the image's mean colour and encodes the image from scratch.
When we deleted a disjoint region of equal shape, answers stayed at their unmodified level (Sec.~S21).

Retention is the proportion of the unmodified model's above-chance accuracy that a deletion leaves,
\begin{equation}
R = \frac{a_{\text{del}} - 1/4}{a_{\text{nat}} - 1/4},
\label{eq:retention}
\end{equation}
where $a_{\text{del}}$ and $a_{\text{nat}}$ are four-way accuracies with and without the deletion.
We score objects by the same proportion of the gap between yes-rates on present and absent objects.
We place the depth at which a content leaves its tokens where $R$ first reaches one half (\cref{fig:depth}).
When an intervention acts on more than the content's own tokens, we report
\begin{equation}
G = \frac{X_{\text{own}} - X_{\text{int}}}{X_{\text{own}} - X_{\text{occ}}},
\label{eq:gap}
\end{equation}
where $X$ is four-way retention or the free-form writing rate after own-token deletion, the intervention and occlusion.
Own-token deletion gives $G = 0$ and occlusion $G = 1$.
A $G$ above 1 means that the deletion eliminated more than occlusion did, so we print absolute accuracy beside $G$.
Each interval is a \ciOverImages, or over people for faces.

\begin{table*}[t]
\centering
\footnotesize
\setlength{\tabcolsep}{2.5pt}
\begin{tabular}{@{}llrlr>{\columncolor{black!7}}rrrrlr@{\hspace{0.8em}}>{\columncolor{black!7}}rrrrrr@{}}
\toprule
& & & score & tokens & \multicolumn{6}{c}{four-way naming, accuracy and $G$} & \multicolumn{6}{c}{free form, writing rate and $G$} \\
\cmidrule(lr){6-11}\cmidrule(l){12-17}
Model & content & $k$ & blocks & reg./img. & unmod. & own & +readers & occl. & $G$ of readers & ctl. & unmod. & own & +readers & occl. & $G$ & alone \\
\midrule
\multicolumn{17}{@{}l}{\textit{(a) Copying encoders, each with its own rule}} \\
Qwen3-VL-8B & signs & 48 & 18--21 & 30/260 & 1.00 & 0.85 & 0.27 & 0.24 & 0.96 {\footnotesize [0.93, 1.00]} & 0.05 & 0.99 & 0.50 & 0.00 & 0.00 & 1.00 & 0.62 \\
Qwen3.5-9B & signs & 32 & 23--26 & 30/260 & 1.00 & 0.67 & 0.25 & 0.21 & 0.91 {\footnotesize [0.86, 0.95]} & 0.04 & 1.00 & 0.38 & 0.01 & 0.00 & 0.99 & 0.56 \\
Qwen3.5-27B & signs & 48 & 23--26 & 30/260 & 1.00 & 0.68 & 0.24 & 0.24 & 1.00 {\footnotesize [0.89, 1.12]} & 0.20 & 0.99 & 0.24 & 0.00 & 0.00 & 1.00 & 0.36 \\
Mistral-24B & signs & 96 & 20--23 & 44/368 & 1.00 & 0.98 & 0.24 & 0.26 & 1.02 {\footnotesize [0.96, 1.09]} & 0.08 & 0.99 & 0.77 & 0.00 & 0.00 & 1.00 & 0.88 \\
Qwen2.5-VL-7B & signs & 32 & 31 & 40/345 & 1.00 & 0.90 & 0.29 & 0.23 & 0.91 {\footnotesize [0.88, 0.94]} & 0.02 & 0.99 & 0.44 & 0.00 & 0.00 & 1.00 & 0.70 \\
PaliGemma-2-3B & signs & 96 & 18--21 & 98/1024 & 1.00 & 0.83 & 0.24 & 0.24 & 0.99 {\footnotesize [0.97, 1.01]} & 0.10 & 1.00 & 0.42 & 0.00 & 0.00 & 1.00 & 0.53 \\
\midrule
\multicolumn{17}{@{}l}{\textit{Models whose encoder does not copy (no rule)}} \\
InternVL3.5-8B & signs & -- & -- & 31/256 & 1.00 & 0.27 & -- & 0.29 & -- & -- & 0.96 & 0.00 & -- & 0.00 & -- & -- \\
Qwen3.8-27B & signs & -- & -- & 30/260 & 1.00 & 0.30 & -- & 0.28 & -- & -- & 0.99 & 0.02 & -- & 0.00 & -- & -- \\
\midrule
\multicolumn{17}{@{}l}{\textit{(b) A rule applied unchanged to another model or content}} \\
\multicolumn{17}{@{}l}{\quad\textit{rule from Qwen3-VL-8B's signs}} \\
Qwen3.5-9B & signs & 48 & 18--21 & 30/260 & 1.00 & 0.65 & 0.28 & 0.27 & 0.96 {\footnotesize [0.83, 1.13]} & 0.05 & 0.99 & 0.34 & 0.01 & 0.00 & 0.99 & -- \\
PaliGemma-2-3B & signs & 48 & 18--21 & 97/1024 & 0.99 & 0.85 & 0.32 & 0.26 & 0.91 {\footnotesize [0.84, 0.97]} & 0.03 & 0.99 & 0.39 & 0.01 & 0.00 & 0.99 & -- \\
\multicolumn{17}{@{}l}{\quad\textit{rule from PaliGemma-2-3B's signs}} \\
Qwen3-VL-8B & signs & 96 & 18--21 & 30/260 & 1.00 & 0.84 & 0.28 & 0.26 & 0.97 {\footnotesize [0.89, 1.07]} & 0.16 & 0.99 & 0.45 & 0.00 & 0.00 & 1.00 & -- \\
\multicolumn{17}{@{}l}{\quad\textit{the same model's rule from signs}} \\
Qwen3-VL-8B & faces & 48 & 18--21 & 30/300 & 0.71 & 0.47 & 0.20 & 0.18 & 0.95 {\footnotesize [0.81, 1.08]} & 0.20 & 0.15 & 0.03 & 0.00 & 0.00 & $\cdot$ & -- \\
Qwen3.5-9B & faces & 32 & 23--26 & 30/300 & 0.72 & 0.44 & 0.27 & 0.24 & 0.90 {\footnotesize [0.73, 1.05]} & 0.21 & 0.18 & 0.04 & 0.00 & 0.00 & $\cdot$ & -- \\
PaliGemma-2-3B & faces & 96 & 18--21 & 96/1024 & 0.60 & 0.40 & 0.27 & 0.25 & 0.90 {\footnotesize [0.64, 1.19]} & 0.10 & 0.03 & 0.00 & 0.00 & 0.00 & $\cdot$ & -- \\
Qwen3-VL-8B & TextVQA & 48 & 18--21 & 8/752 & 0.99 & 0.86 & 0.65 & 0.62 & 0.90 {\footnotesize [0.75, 1.05]} & 0.02 & 0.14 & 0.06 & 0.01 & 0.01 & $\cdot$ & -- \\
Qwen2.5-VL-7B & TextVQA & 32 & 31 & 10/990 & 0.99 & 0.80 & 0.61 & 0.64 & 1.16 {\footnotesize [0.92, 1.54]} & 0.06 & 0.13 & 0.04 & 0.01 & 0.01 & $\cdot$ & -- \\
Qwen3.5-9B & TextVQA & 32 & 23--26 & 8/752 & 0.98 & 0.89 & 0.60 & 0.59 & 0.97 {\footnotesize [0.83, 1.12]} & 0.14 & 0.10 & 0.04 & 0.01 & 0.01 & $\cdot$ & -- \\
Qwen3.5-27B & TextVQA & 48 & 23--26 & 8/752 & 0.99 & 0.80 & 0.59 & 0.57 & 0.91 {\footnotesize [0.72, 1.11]} & 0.13 & 0.21 & 0.10 & 0.03 & 0.01 & $\cdot$ & -- \\
PaliGemma-2-3B & TextVQA & 96 & 18--21 & 10/1024 & 0.91 & 0.79 & 0.46 & 0.47 & 1.05 {\footnotesize [0.93, 1.19]} & 0.13 & 0.12 & 0.04 & 0.01 & 0.01 & $\cdot$ & -- \\
Mistral-24B & TextVQA & 96 & 20--23 & 10/1036 & 0.97 & 0.81 & 0.56 & 0.60 & 1.21 {\footnotesize [1.00, 1.51]} & 0.05 & 0.12 & 0.04 & 0.03 & 0.02 & $\cdot$ & -- \\
 
\bottomrule
\end{tabular}
\caption{\tabSpotCaption}
\label{tab:spot}
\end{table*}

\subsection{Selecting the Readers}

We score every image token $t$ by what the region writes into it through attention in a window $W$ of encoder blocks,
\begin{equation}
s(t) = \sum_{\ell \in W} \sum_{h} \Bigl\lVert \sum_{j \in M} A^{\ell,h}_{tj}\, v^{\ell,h}_{j} \Bigr\rVert_2 ,
\label{eq:score}
\end{equation}
where $A^{\ell,h}_{tj}$ is the attention of $t$ onto patch $j$ in head $h$ of block $\ell$ and $v^{\ell,h}_{j}$ is the value vector of that patch.
This score is the norm of attention-weighted value vectors of Kobayashi et al.~\cite{kobayashi2020attention}, taken over all of the region's patches at once and before the output projection. It needs no training.
The score needs the unmodified encoder pass and the region's box, and never the question, the answer or the outcome of a deletion.
Our readers are the $k$ tokens outside $M$ with the highest score.

Our calibration on \spCalN images per model and content chooses one of up to five candidate scores and its window.
The candidates are \cref{eq:score}, the attention mass it weights, attention rollout~\cite{abnar2020quantifying}, state similarity to the region and the FastV score~\cite{chen2024image}.
Our calibration keeps the pair whose deletions leave the lowest mean of free-form writing rate and four-way accuracy over a grid of budgets.
It then sets $k$ to the smallest budget at which both readouts reach the occlusion level within a fixed tolerance, or else to the budget with the lowest summed rates, as for Mistral-24B.
We then freeze the rule. Its application to held-out images is unchanged (Sec.~S33).
As controls we delete as many extra tokens, chosen as nearest tokens, at random, or by our score for a control region of equal shape elsewhere.

\section{Locating a Region's Content}
\label{sec:results}

\subsection{Depth and Attention Knockout}
\label{sec:depth}

\begin{table}[t]
\centering
\footnotesize
\setlength{\tabcolsep}{0.75pt}
\begin{tabular}{@{}lc@{\hspace{5pt}}lc@{}}
\toprule
\multicolumn{2}{c}{standalone encoder} & \multicolumn{2}{c}{same tower after VLM training} \\
\cmidrule(r){1-2}\cmidrule(l){3-4}
encoder & margin & model & margin \\
\midrule
SigLIP So400m/14 & 0.82 {\footnotesize [0.77,0.86]} & PaliGemma-2 & 0.74 {\footnotesize [0.69,0.78]} \\
SigLIP-2 So400m/16 & 0.70 {\footnotesize [0.65,0.74]} & Qwen3-VL-8B & 0.58 {\footnotesize [0.52,0.63]} \\
InternViT-300M & 0.15 {\footnotesize [0.09,0.20]} & InternVL3.5 & 0.05 {\footnotesize [0.00,0.10]} \\
CLIP L/14-336 & 0.25$^{\ast}$ {\footnotesize [0.20,0.30]} & LLaVA-1.5 & 0.25$^{\ast}$ {\footnotesize [0.20,0.30]} \\
 
\midrule
\multicolumn{4}{@{}l}{\textit{Qwen3.5-9B (9B) and Qwen3.8-27B (27B) towers}} \\
9B & \cqNine & 27B & \cqTwoSeven \\
27B, 9B's 9--17 & \swMid & 9B, 27B's 9--17 & \swComp \\
27B, 9B's 18--26 & \swLate & & \\
\bottomrule
\end{tabular}
\caption{\textbf{Probe margin of readers before and after vision-language training.} Probe accuracy on \cpKWord readers minus that on \cpKWord random tokens, scaled to 0 for no difference and 1 for perfect readers with random tokens at chance. $^{\ast}$Best four-block window. Intervals over \rfCopyN signs.}
\label{tab:copy}
\end{table}

We first deleted each content's tokens at the language-model input and compared our deletion with occlusion (\cref{tab:input}).
The deletion of every token of a printed word left most of Qwen3-VL-8B's four-way naming, while occlusion left none.
Five further encoders behaved likewise for words, whereas in the other six models the two interventions were in agreement.
Objects differ from words and faces, because the tokens around an object attend to it during encoding and absorb part of its information.
Own-token deletion of an object therefore left more of it than occlusion did on each encoder.

We then deleted the tokens from earlier depths to find the location where the content leaves them (\cref{fig:depth}).
In Qwen3-VL-8B a deletion from an early block erased the word as occlusion did.
The word lost its dependence on its own tokens between blocks \wnQvWordLo and \wnQvWordHi (Sec.~S41).
Faces on PaliGemma-2, Qwen2.5-VL-7B and Qwen3.5-9B are still in their own tokens at the input, where their deletion left a retention below one half (\cref{tab:input}).
In Qwen3-VL-8B, by contrast, a face leaves its own tokens only at the end of the encoder.

In six encoders other visual tokens take the word in and carry it to the decoder (\cref{tab:spot}).
Qwen2.5-VL-7B localises the copy, since its attention spans all patches in only four of its encoder blocks and stays within windows elsewhere.
Our deletions through its last global-attention block removed the word, which therefore leaves its tokens exactly there.
On InternVL3.5-8B and Gemma-4-12B, the deletion of every image position gave the depth found when we deleted only the word's positions (Sec.~S24).
The text positions therefore read the word in these models.

The SigLIP family's encoders already make the copy before any vision-language training (\cref{tab:copy}).
For this measurement we kept the word's patches fixed and trained a linear probe to name the word from \cpKWord readers' output states or from as many random tokens.
We call the rescaled difference between the two accuracies the probe margin.
The margin was high in standalone SigLIP and SigLIP-2 and stayed high in the PaliGemma-2 and Qwen3-VL-8B towers trained from them.
The CLIP and InternViT towers copy little.
CLIP ViT-L/14-336, which LLaVA-1.5 uses frozen, reached at most \cqClipMax at any window, which is consistent with LLaVA-1.5 keeping an object's information inside its boundary~\cite{neo2024interpreting,schaumloffel2026mechanisms}.

Within one architecture, the weights of the tower decide whether it copies.
The Qwen3.5-9B and Qwen3.8-27B towers share an architecture and differ by a median \cqRelDiff\% in relative weight norm, yet only the smaller tower copies.
When we swapped blocks between the two towers, the larger tower copied once it took the middle blocks of the smaller one, while late blocks made no difference (\cref{tab:copy}).
We therefore attribute the copy to the middle of the encoder.

\begin{figure}[t]
\centering
\rfourfig{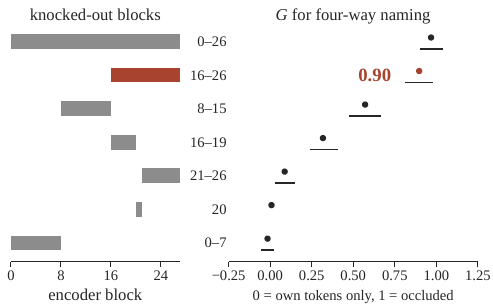}{figures/fig4_knock.pdf}{\figKnockCaption}{\columnwidth}
\label{fig:knock}
\end{figure}

Attention knockout confirms the location of the copy (\cref{fig:knock}).
We blocked the attention of every patch outside the word to the word's patches in a band of encoder blocks~\cite{geva2023dissecting}, and we deleted the word's tokens at the input.
Our knockout of every block from block 16 on let own-token deletion close \koLateGR of the four-way gap in Qwen3-VL-8B.
This knockout without the deletion kept naming intact, because the word then stays in its own tokens.

Blocks \koMidLo to \koMidHi alone already remove most of the free-form writing ($G$ of \koMidGF), so the encoder writes the copy from its middle blocks on, while a band that stops at block \koWinEnd leaves most of the word.
Our linear probe on the readers first names the word at block \acqQvWord, and the window of our rule lies in the blocks where the readers carry it.
On Qwen2.5-VL-7B, a knockout of its last global-attention block alone closed \hcQtGap of the gap.

\subsection{The Readers}
\label{sec:readers}

On all six copying encoders our calibration chose one score, \cref{eq:score}, in a window in the last third of the encoder (\cref{tab:spot}).
Our deletion of readers together with the word's tokens closed \spAGR of the four-way gap on held-out Qwen3-VL-8B signs.
Across all six copying encoders, from three model families, our readers closed nearly the whole four-way gap and took free-form writing to the occlusion level.
The nearest tokens, random tokens and the readers of a control region closed at most \clCtlMax of it at equal budget.

We fitted the score, window and budget to both readouts on the calibration images only.
Transfer rows, budget curves, patching and knockout were never calibration targets.
On four copying models, our deletion of readers moved accuracy on unrelated questions about the same image by at most \utPredMaxPts{} points, even for objects under the deleted tokens (Sec.~S36).

\begin{figure}[t]
\centering
\IfFileExists{figures/fig8_kcurve_r4.pdf}{\includegraphics[width=\columnwidth]{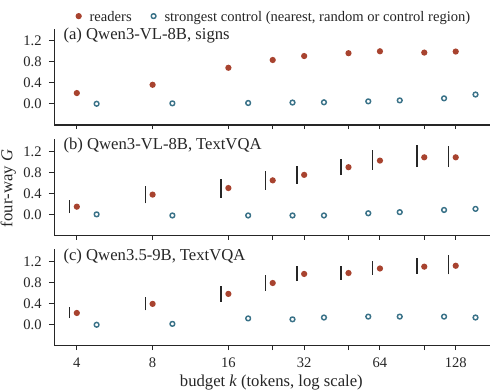}}{\fbox{\parbox{\columnwidth}{\centering fig8\_kcurve\_r4.pdf\\[30mm]}}}
\IfFileExists{figures/fig8_kcurve_r4_caption.tex}{\newcommand{\figEightCap}{\input{figures/fig8_kcurve_r4_caption.tex}}}{\let\figEightCap\tabKcurveCaption}%
\caption[]{\figEightCap}
\label{fig:kcurve}
\end{figure}

The four-way $G$ of our readers rose steadily with the budget $k$ and reached \kcGa at $k = \kcKa$ on Qwen3-VL-8B signs, while controls stayed low at every budget (\cref{fig:kcurve}).
The rule's own budget of about a sixth of the image's tokens closes nearly all of the gap.

At a higher resolution the copy is stronger.
When we doubled the image side for Qwen3-VL-8B, own-token deletion left the word written on \hrOwnFb\% of \hrN held-out signs above occlusion, against \hrOwnFa\% at the native size.
Readers taken at an equal proportion of tokens closed \hrGF of the free-form gap and \hrGR of the four-way gap, whereas as many random tokens closed none.
We also deleted the word and every image token except the readers, and all six models with copying encoders then wrote the word more often than after own-token deletion (alone in \cref{tab:spot}).

\begin{table}[t]
\centering
\footnotesize
\setlength{\tabcolsep}{3pt}
\begin{tabular}{@{}lcccccc@{}}
\toprule
& & \multicolumn{3}{c}{B's states placed in} & \multicolumn{2}{c}{alone, keeping} \\
\cmidrule(lr){3-5}\cmidrule(lr){6-7}
& $n$ & readers & readers$^{\dagger}$ & random & twin & occluded \\
\midrule
Qwen3-VL-8B & 863 & 0.89 & 0.91 & 0.13 & 0.93 & 0.26 \\
Qwen3.5-9B & 339 & 0.78 & 0.85 & 0.08 & 0.85 & 0.24 \\
PaliGemma-2-3B & 406 & 0.88 & 0.87 & 0.06 & 0.94 & 0.24 \\
Qwen2.5-VL-7B & 450 & 0.92 & 0.94 & 0.07 & 0.98 & 0.30 \\
 
\bottomrule
\end{tabular}
\caption{\tabTransplantCaption}
\label{tab:transplant}
\end{table}

We tested with activation patching whether the readers' states carry the word's identity (\cref{tab:transplant}).
We rendered each held-out background twice, once with word A and once with word B, one of A's four-way options, in an identical rectangle.
With A's own tokens deleted, we gave A's readers the states of the B image at matching positions.
On most images where own-token deletion left A named, the model then named B, in all four models we tested.
Random tokens given B's states seldom did so.
Readers that we took from a different photograph of B also made the model name B, so they encode the word apart from its scene.

Our readers differ from the high-norm tokens of Darcet et al.~\cite{darcet2023vision}.
They overlap the highest-norm image tokens by a median Jaccard index of at most \hbJacHi.
When we deleted those tokens in place of readers, the model wrote the word about as often as after own-token deletion (Tab.~S59).
In images with two signs, the deletion of one sign with its readers brought it to the occlusion level, while the model still named the other sign (Tab.~S57).

Our rules transfer across models and contents (\cref{tab:spot}).
We applied Qwen3-VL-8B's rule unchanged to Qwen3.5-9B, where it eliminated the word as fully as that model's own rule did.
Our rules also transfer between Qwen3-VL-8B and PaliGemma-2 in both directions.
On random five-letter codes, for which no word prior helps, each model's rule closed at least \cdGFLo of the free-form gap on four copying encoders.
Each model's rule for signs brought the naming of words in natural TextVQA photographs to the occlusion level on all six copying encoders, while controls remained far below (Sec.~S47).
On faces, each image of a different person, it did likewise on all three models whose rule we applied to faces (\cref{tab:spot}).

\subsection{Placement of the Readers}
\label{sec:placement}

\begin{figure}[b]
\centering
\rfourfig{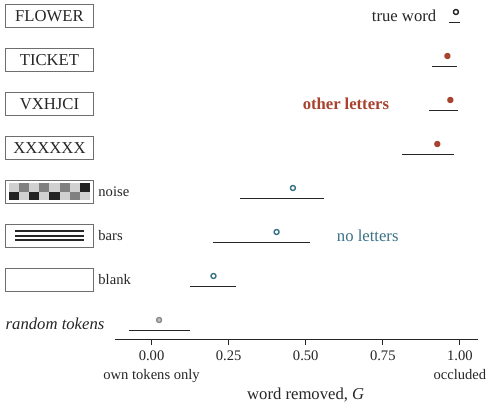}{figures/fig2_layout.pdf}{\figLayoutCaption}{\columnwidth}
\label{fig:layout}
\end{figure}

Because our score needs only the region's box and the unmodified pass, it could select the readers by what the region shows or by where it sits.
We separated the two on four copying encoders (\cref{fig:layout}).
For each held-out sign we rendered its background with other contents in the box and ran the frozen rule on that image.
We then deleted the chosen tokens from the image that shows the true word.

Readers that we chose with another word in the box closed between \lyOtherLo and \lyOtherHi of the free-form gap.
Random letters or a row of X's did nearly as well, while noise, text-shaped bars and a blank box selected only part of the readers.
The positions that will carry a word therefore do not depend on its identity, and a box that contains letters is enough to set them.

The readers that letters add beyond those of a blank box carry the word's identity.
When we patched the states of an image of another word B into only these readers, the model named B on \clSwapTextRLo to \clSwapTextRHi of the images.

Our readers also move with the box.
After a movement of the sign by at least four cells on an unchanged background, the readers of the first position closed at most \cpBAHi of the four-way gap.
The readers that our rule chose at the new position closed most of it, so our rule finds the copy at any placement of the sign.

\IfFileExists{figures/fig7_place_r4.pdf}{%
\begin{figure}[t]
\centering
\includegraphics[width=\columnwidth]{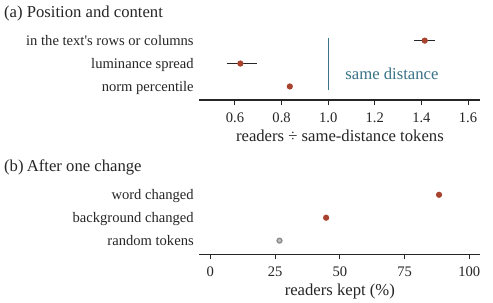}
\IfFileExists{figures/fig7_place_r4_caption.tex}{\newcommand{\figSevenCap}{\input{figures/fig7_place_r4_caption.tex}}}{\def\figSevenCap{\textbf{Where the readers sit on Qwen3-VL-8B.}}}%
\caption[]{\figSevenCap}
\label{fig:place}
\end{figure}}{}

The placement of readers shows what selects them (\cref{fig:place}).
We compared our readers on Qwen3-VL-8B's held-out signs with random reference tokens at equal distance from the box.
The readers lie more often in the text's token rows or columns, on flatter patches, and at lower norms than these reference tokens.
The same word in the same box on three other backgrounds kept \rpBg\% of its readers, whereas another word on the same background kept \rpWord\% and the reference tokens \rpNull\%.
We conclude that the place of the box and the surrounding image pick the readers, and that the word plays little part in the choice.

\section{Token Pruning and Redaction}
\label{sec:pruning}

\begin{figure}[t]
\centering
\rfourfig{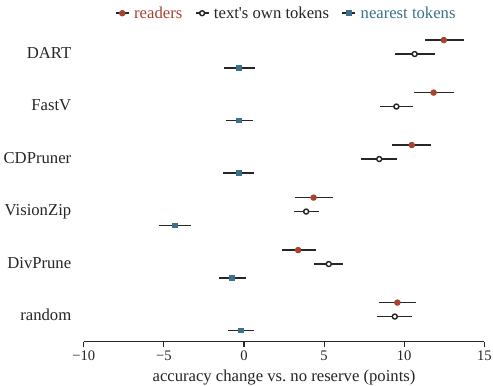}{figures/fig6_prune_fastv_random.pdf}{\figPruneFRCaption}{\columnwidth}
\label{fig:prune}
\end{figure}

\begin{table}[t]
\centering
\footnotesize
\setlength{\tabcolsep}{3.2pt}
\begin{tabular}{@{}lrrrrrr@{}}
\toprule
& \multicolumn{4}{c}{reserve at \clPrBudLo\%} & & readers \\
\cmidrule(lr){2-5}
pruner & none & readers & own & nearest & readers $-$ own & at \clPrBudMid\% \\
\midrule
FastV & \etnFvBase & \etnFvRes & \etnFvOwn & \etnFvRing & \roFv\ \roFvCI & $+$\ttFvGain \\
CDPruner & \etnCdBase & \etnCdRes & \etnCdOwn & \etnCdRing & \roCd\ \roCdCI & $+$\ttCdGain \\
DivPrune & \etnDivBase & \etnDivRes & \etnDivOwn & \etnDivRing & $-$\roDiv\ \roDivCI & $+$\ttDivGain \\
\bottomrule
\end{tabular}
\caption{\textbf{TextVQA accuracy of Qwen3-VL-8B under three pruners.} A quarter of the kept tokens is reserved for readers, the text's own tokens or the nearest tokens outside its boxes. Differences in points, with paired 95\% intervals over images. All tokens give \etnDense.}
\label{tab:prune}
\end{table}

Token pruning tests end to end which tokens carry a region's content.
On Qwen3-VL-8B and all \etnN TextVQA validation questions~\cite{singh2019towards}, we kept \clPrBudLo\% of image tokens and dropped the rest at the language-model input (\cref{fig:prune}).

FastV~\cite{chen2024image} ranks the tokens by the attention from the last prompt position in the second decoder layer.
DivPrune~\cite{alvar2025divprune} keeps the most mutually diverse tokens, and CDPruner~\cite{zhang2025cdpruner} keeps a diverse set conditioned on the instruction.
We ran both with their released selection code and computed CDPruner's relevance in the language-model input embedding space.
We also ran VisionZip~\cite{yang2024visionzip} with its merging, the released DART~\cite{wen2025dart} at the language-model input as for FastV, and random selection.
In each case we reserved a quarter of the budget for one set of tokens and filled the rest by the pruner's own selection.
The set is either the top readers by \cref{eq:score}, the tokens inside the text's OCR boxes, or the tokens outside the boxes nearest to them.
TextVQA distributes the word boxes that the Rosetta OCR system~\cite{borisyuk2018rosetta} found in each image, so we chose the readers before any question was asked.

Our readers preserved the text roughly as well as its own tokens did, and the nearest tokens retained none of it (\cref{fig:prune,tab:prune}).
Under FastV, our reserve for readers lifted accuracy by \etnFvGain points, about as much as reserving the text's own tokens, while reserving the nearest ones left accuracy unchanged.
Our reader reserve also improved the released DART by \dtGain points and VisionZip with merging by \vmGain, so its gain does not depend on one pruner's ranking.

In a direct comparison, the readers beat the text's own tokens under FastV, CDPruner and DART, matched them under VisionZip and random selection, and trailed them under DivPrune, which already keeps \rsDivQ times as many of the readers as random selection does.
At \clPrBudMid\% of the tokens the gain of our reserve shrinks as a pruner keeps more of the readers by itself (\cref{tab:prune}).

A reserve of half own tokens and half readers scored within \cbMeanMax points of the mean of the two single reserves under FastV, CDPruner and DivPrune.
It was never above the better single reserve, which suggests that both reserves carry the same information.

Our readers also need no TextVQA boxes.
With word boxes that docTR finds in the image alone, the reserve kept \detShareLo to \detShareHi\% of the gain it gave with the Rosetta boxes under these three pruners, and the readers still beat the text's own tokens under FastV, by \detFvRo points \detFvRoCI.
The recording of the encoder's attention and the computation of our score added a median of \etnOverMs{}\,ms per image on one \etnGpu, and docTR \detMs{}\,ms, against \etnAnsMs{}\,ms for a greedy answer with all image tokens.

On Qwen3.5-9B, a second copying model, readers from its own frozen rule increased DivPrune by \tnDivGain points and CDPruner by \tnCdGain on the same questions.
The text's own tokens helped them about as much and nearest tokens lowered both, although these two pruners already kept up to \rsMaxRatio times random selection's share of readers.

Our reserve raised FastV on PaliGemma-2, a third copying model, by \clPrPgFvGain points on the first \clPrNfmt questions.
On InternVL3.5-8B, whose encoder keeps the word in its own tokens, we saw no improvement at any budget.
When we forced the readers out of a selection, accuracy fell more than after the exclusion of as many random tokens (Sec.~S46).
On DocVQA, a reserve shared across the word boxes in turn raised the ANLS of FastV by \clRrFvLo points.

The removal of a region from visual tokens that were already computed, as in a cache, requires the deletion of its readers too.
After we deleted the readers with the word on Qwen3-VL-8B, five recovery prompts (Sec.~S38) found the word on \rcAPredPct\% of held-out signs, the occlusion level, against \rcADelPct\% after own-token deletion.
Linear probes on the language-model states recovered as little of the word as after occlusion (Tab.~S62).
We tested the reader rule on words with six encoders and on faces with three, and on Qwen3-VL-8B the rule frozen on signs brought \soObjN COCO objects to the occlusion level, with $G$ of \soObjGP for presence and \soObjGR for four-way naming at unchanged utility (Sec.~S35).

\section{Conclusion}
\label{sec:conclusion}

We found that in six of twelve models the vision encoder copies a printed word into readers, about a sixth of the image's tokens, whose selection depends on the position of the text and the surrounding image.
A method for the pruning, merging or redaction of visual tokens can find our readers from one forward pass and the region's box.
Under a fixed pruning budget on Qwen3-VL-8B, keeping them preserved the text about as well as keeping its own tokens, while encoders that keep the word in its own tokens, such as InternVL3.5's, likely need no such step.
Since the position of the text fixes the readers before any question, sparse-attention and caching schemes may likewise predict from a region's box which tokens will carry its content.
We will release our code, frozen rules and stimuli.

\section*{LLM Usage Statement}
{\raggedright
Generative AI tools assisted with manuscript preparation, implementation, and literature search.
All research design, experiments, analysis, and claims are the authors' own, and the authors take full responsibility for the manuscript.\par}

{
    \small
    \bibliographystyle{ieeenat_fullname}
    \bibliography{refs_clean}
}

\clearpage
\onecolumn
\raggedbottom
\renewcommand{\topfraction}{.95}
\renewcommand{\bottomfraction}{.9}
\renewcommand{\textfraction}{.05}
\renewcommand{\floatpagefraction}{.75}
\setcounter{topnumber}{8}
\setcounter{bottomnumber}{8}
\setcounter{totalnumber}{12}
\setlength{\intextsep}{7pt plus 1pt minus 1pt}
\setlength{\floatsep}{7pt plus 1pt minus 1pt}
\setlength{\textfloatsep}{8pt plus 1pt minus 1pt}
\renewcommand{\thesection}{S\arabic{section}}
\renewcommand{\thetable}{S\arabic{table}}
\renewcommand{\thefigure}{S\arabic{figure}}
\renewcommand{\theHsection}{S\arabic{section}}
\renewcommand{\theHtable}{S\arabic{table}}
\renewcommand{\theHfigure}{S\arabic{figure}}
\makeatletter
\expandafter\renewcommand\expandafter\section\expandafter{\expandafter\@fb@secFB\section}
\newcommand\@fb@secFB{\FloatBarrier\gdef\@fb@afterHHook{\@fb@topbarrier\gdef\@fb@afterHHook{}}}
\g@addto@macro\@afterheading{\@fb@afterHHook}
\gdef\@fb@afterHHook{}
\makeatother
\begin{center}
{\Large\bf \thetitle\par}
\vspace{0.5em}
{\large Supplementary Material\par}
\vspace{1.0em}
\end{center}

\setcounter{section}{0}\setcounter{table}{0}\section{Models and Prompts}
\label{sec:s1}
We ran every checkpoint of \cref{tab:s-models} in bfloat16 on one GPU, and \cref{tab:s-arch} gives the stage at which each model's image tokens first interact.
Gemma-4-12B is the encoder-free member of the Gemma-4 family, since its model card lists no vision encoder at the 12B size, and each \gmPatch-pixel patch reaches the decoder through linear layers only.
InternVL3.5-8B receives one \ivTile-pixel tile per image without the thumbnail tile, so every image has the same grid of \ivTokens tokens and each token maps to one image cell.
We posed every question in the model's chat template with thinking disabled and the image first in the turn that asks the question.
That turn contains the question text, one line per option (``(A) \textit{option}'', ``(B) \textit{option}'' and so on) and the line ``Answer with the option's letter from the given choices directly.''
The presence questions read ``Is there a(n) \textit{object} in the image?'' (POPE), ``Is the word \textit{W} written in the image?'' and ``Is \textit{N} in this image?'', with the options Yes and No.
The naming questions read ``Which word is written in the image?'' and ``Who is the person in this image?'', with four options each.
We take as the answer the option whose letter has the largest logit at the answer position.
On Qwen3-VL-8B every deletion also edits the DeepStack inputs, which are the features of encoder blocks \qvTapOne, \qvTapTwo and \qvTapThree added after the first three decoder layers, each with its own calibration mean.

\begin{table}[!htbp]
\centering\small
\begin{tabular}{@{}lll@{}}
\toprule
Model & Hugging Face identifier & Revision \\
\midrule
Qwen3-VL-8B & \texttt{Qwen/Qwen3-VL-8B-Instruct} & \texttt{0c351dd01ed8} \\
Qwen3.8-27B & \texttt{Qwen/Qwen3.8-27B} & \texttt{1d4bf0f2ff60} \\
Qwen3.5-9B & \texttt{Qwen/Qwen3.5-9B} & \texttt{c20223623576} \\
InternVL3.5-8B & \texttt{OpenGVLab/InternVL3\_5-8B-HF} & \texttt{741a7d030204} \\
Gemma-4-12B & \texttt{google/gemma-4-12B-it} & \texttt{707f0a3b8a3c} \\
Gemma-4-E4B & \texttt{google/gemma-4-E4B-it} & \texttt{ee0ef6023621} \\
Qwen2.5-VL-7B & \texttt{Qwen/Qwen2.5-VL-7B-Instruct} & \texttt{cc594898137f} \\
PaliGemma-2-3B & \texttt{google/paligemma2-3b-mix-448} & \texttt{1406c92ec87d} \\
LLaVA-1.5-7B & \texttt{llava-hf/llava-1.5-7b-hf} & \texttt{b234b804b114} \\
 
\SpotModelRows
\bottomrule
\end{tabular}
\caption{\textbf{Checkpoints and revisions.} Hugging Face identifier and commit of each of the \consModelsWord instruction-tuned models, all run in bfloat16.}
\label{tab:s-models}
\end{table}

\begin{table}[!htbp]
\centering\small
\setlength{\tabcolsep}{4.0pt}
\begin{tabular}{@{}lccl@{}}
\toprule
Model & Encoder blocks & Decoder layers & First interaction \\
\midrule
Qwen3-VL-8B & \qvBlocks & \qvLayers & encoder \\
Qwen3.8-27B & \qeBlocks & \qeLayers & encoder \\
Qwen3.5-9B & \qnBlocks & \qnLayers & encoder \\
InternVL3.5-8B & \ivBlocks & \ivLayers & encoder \\
Gemma-4-12B & none & \gmLayers & decoder \\
Gemma-4-E4B & \eFourBlocks & \eFourLayers & encoder \\
Qwen2.5-VL-7B & \qtBlocks & \qtLayers & encoder (\qtGlobalCount global blocks) \\
PaliGemma-2-3B & \pgBlocks & \pgLayers & encoder \\
LLaVA-1.5-7B & \llBlocks & \llLayers & encoder \\
Gemma-4-31B & \consGbBlocks & \consGbLayers & encoder \\
Mistral-Small-3.1-24B & \consMsBlocks & \consMsLayers & encoder \\
Qwen3.5-27B & \consQfBlocks & \consQfLayers & encoder \\
\bottomrule
\end{tabular}
\caption{\textbf{Depth and first token interaction.} Encoder blocks and decoder layers of the \consModelsWord models, and the stage in which their image tokens first exchange information. Gemma-4-12B embeds each patch on its own, so its image tokens first interact inside the decoder.}
\label{tab:s-arch}
\end{table}

\setcounter{section}{1}\setcounter{figure}{0}\section{Image Sets and Deleted Cells}
\label{sec:s2}
POPE contributes the \nPopePres present and \nPopeAbs absent questions of the adversarial split over \nPopeImg COCO val2014 images, and we kept the present questions whose category has instance boxes in the val2014 annotations.
Each absent question receives the deletion of a present object in the same image.
The word task uses the first \nUnits of those images in a fixed order.
Each image carries one word from a fixed list of common nouns, rendered in black capitals on a white rectangle.
The TextVQA task uses the first \nUnitsNat eligible validation photographs.
A photograph is eligible when it has one alphabetic word of \natLenLo to \natLenHi letters that occurs once in its OCR tokens and appears in the OCR of at least \natMinDf validation images.
The word's upright box must cover \natAreaLo\% to \natAreaHi\% of the image.
Its distractors are words from other images that lie within one letter of its length and do not occur in the image.
For each person with at least \faceMinImgs photographs in LFW, we selected \facePerPerson photographs in a fixed random order.
We pooled the photographs and took the first \SuppHRFiveFaces in a second fixed random order. These photographs depict \SuppHRFivePeople people.
Each image is cropped to the central face region and pasted at \faceFracLo\% to \faceFracHi\% of the area of a COCO image whose annotations contain no person.
Three other people are the distractors of each face.
Every image contributes one presence question, one absent question and one four-way naming question.

\begin{figure}[!htbp]
\centering
\includegraphics[width=0.32\linewidth]{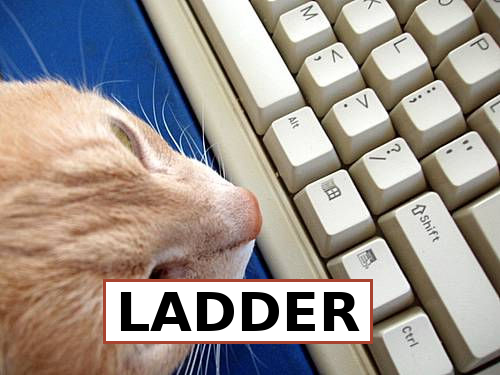}\hfill
\includegraphics[width=0.32\linewidth]{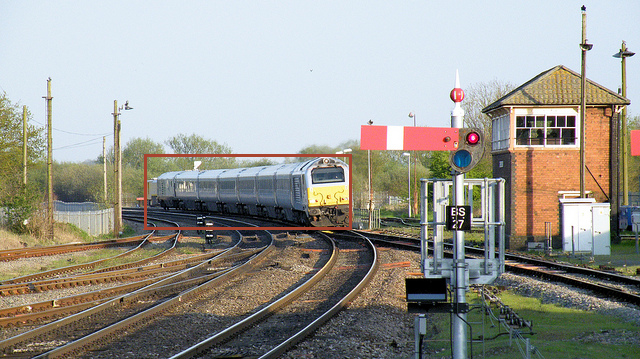}\hfill
\includegraphics[width=0.32\linewidth]{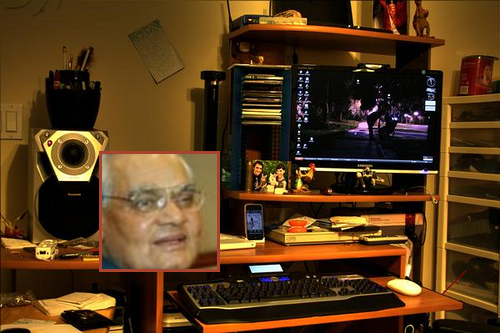}
\caption{\textbf{Deleted cells in the three image sets.} One image each from the printed-word, POPE-object and face sets, with the content's box drawn over the image. Token deletion and pixel occlusion act on every token whose image cell overlaps the box.}
\label{fig:s-cells}
\end{figure}

Analyses on fewer images take the first images of the same fixed order.
The free-form answers use the first \genItems images of each set, except the Qwen words, which use all \attnUnits signs.
The reader deletions at the two-cell count use all \attnUnits signs and faces, and the other reader deletions use the first \attnUnitsFirst.
The Gemma-4-E4B runs use the first \eFourUnits signs (\eFourGridUnits for its decoder depths), the first \efPopeImg POPE images and all \nUnitsFace faces.
We ran LLaVA-1.5-7B, Qwen2.5-VL-7B and PaliGemma-2 at batch size 1 on the first \llUnits signs and faces.
The Qwen3.8-27B word and face runs use all \aeThreeUnits, the readers on TextVQA words the first \aeFourUnits, and the InternVL3.5-8B decoder deletions of objects all \ivDecImages POPE images.
\cref{fig:s-cells} draws the deleted cells over one image of each set.

\setcounter{section}{16}\setcounter{table}{15}\section{Readers of a Word or a Face}
\label{sec:s17}
On Qwen3-VL-8B and Qwen3.5-9B we scored each image token by the attention that the queries of its merged patches put on the keys of the content's patches, with the softmax over the image's own patches.
We summed this attention over heads and over encoder blocks \attnWordBlockLo--\attnWordBlockHi for words, the blocks in which the word leaves its tokens, and \attnFaceBlockLo--\attnFaceBlockHi for faces, recomputed from each block's queries and keys in the unmodified forward pass.
Every deletion acts at the decoder input with the mean token, DeepStack inputs included.
It deletes the content's tokens and $N$ further image tokens, where $N$ is the number of tokens that a ring of one or two cells around the content adds in that image.
The further tokens are that ring, $N$ random tokens outside the content (seeded per image), the $N$ top readers of the content, or the $N$ top readers of a control region (control-region readers).
The control region is a copy of the content's cells moved to a seeded random position disjoint from the content, a block of the same shape for a word or a face.
Neither its own tokens nor the content's are ever selected.
The pre-window readers of a word are scored the same way over blocks \earlyWordBlockLo--\earlyWordBlockHi.
We paired each condition with pixel occlusion of the same cells, and free-form writing uses the readout of Sec.~3 of the paper.
On Qwen3-VL-8B and Qwen3.5-9B the pre-window and window reader sets of a word share \qvAttnJac and \qnAttnJac of their tokens (Jaccard index, mean over images).

\begin{table}[!htbp]
\centering\small
\setlength{\tabcolsep}{4pt}
\begin{tabular}{@{}lcccccc@{}}
\toprule
Deleted with the content's tokens & deleted share & naming & deletion $-$ occlusion & free form & in ring & distance \\
\midrule
\multicolumn{7}{l}{\textit{Qwen3-VL-8B, word} (unmodified naming 1.000)} \\
\quad content only & 12\% & 0.900 [0.870, 0.930] & +0.680 [+0.632, +0.728] & 0.545 & -- & -- \\
\quad one-cell ring & 23\% & 0.870 [0.825, 0.915] & +0.615 [+0.545, +0.685] & 0.450 & -- & -- \\
\quad random, one-cell count & 23\% & 0.870 [0.820, 0.915] & -- & 0.500 & 12\% & 4.9 \\
\quad readers, one-cell count & 23\% & 0.480 [0.410, 0.550] & +0.250 [+0.180, +0.320] & 0.055 & 32\% & 4.4 \\
\quad two-cell ring & 34\% & 0.877 [0.845, 0.910] & +0.610 [+0.540, +0.680] & 0.440 & -- & -- \\
\quad random, two-cell count & 34\% & 0.877 [0.845, 0.910] & -- & 0.480 & 26\% & 4.9 \\
\quad control-region readers, two-cell count & 34\% & 0.858 [0.823, 0.892] & +0.580 [+0.500, +0.660] & 0.507 & 23\% & 5.1 \\
\quad readers, two-cell count & 34\% & 0.290 [0.247, 0.335] & +0.068 [+0.022, +0.115] & 0.005 & 43\% & 4.3 \\
\quad pre-window readers, two-cell count & 34\% & 0.785 [0.730, 0.840] & +0.560 [+0.485, +0.630] & 0.300 & 67\% & 2.6 \\
\multicolumn{7}{l}{\textit{Qwen3.5-9B, word} (unmodified naming 1.000)} \\
\quad content only & 12\% & 0.745 [0.703, 0.787] & +0.497 [+0.445, +0.550] & 0.432 & -- & -- \\
\quad one-cell ring & 23\% & 0.700 [0.635, 0.765] & +0.445 [+0.370, +0.520] & 0.370 & -- & -- \\
\quad random, one-cell count & 23\% & 0.720 [0.655, 0.780] & -- & 0.385 & 12\% & 4.9 \\
\quad readers, one-cell count & 23\% & 0.380 [0.310, 0.450] & +0.130 [+0.060, +0.200] & 0.025 & 40\% & 3.7 \\
\quad two-cell ring & 34\% & 0.708 [0.662, 0.752] & +0.460 [+0.385, +0.535] & 0.365 & -- & -- \\
\quad random, two-cell count & 34\% & 0.713 [0.670, 0.755] & -- & 0.448 & 26\% & 4.9 \\
\quad control-region readers, two-cell count & 34\% & 0.728 [0.685, 0.770] & +0.420 [+0.340, +0.495] & 0.460 & 22\% & 5.2 \\
\quad readers, two-cell count & 34\% & 0.323 [0.278, 0.370] & +0.062 [+0.025, +0.102] & 0.013 & 50\% & 3.8 \\
\quad pre-window readers, two-cell count & 34\% & 0.600 [0.530, 0.670] & +0.340 [+0.265, +0.420] & 0.195 & 68\% & 2.5 \\
\multicolumn{7}{l}{\textit{Qwen3-VL-8B, face} (unmodified naming 0.750)} \\
\quad content only & 12\% & 0.537 [0.490, 0.585] & +0.263 [+0.210, +0.315] & -- & -- & -- \\
\quad one-cell ring & 21\% & 0.515 [0.445, 0.585] & +0.260 [+0.185, +0.335] & -- & -- & -- \\
\quad random, one-cell count & 21\% & 0.500 [0.430, 0.570] & -- & -- & 11\% & 5.2 \\
\quad readers, one-cell count & 21\% & 0.330 [0.265, 0.395] & +0.065 [+0.020, +0.110] & -- & 46\% & 2.9 \\
\quad two-cell ring & 31\% & 0.502 [0.455, 0.550] & +0.275 [+0.205, +0.345] & -- & -- & -- \\
\quad random, two-cell count & 31\% & 0.500 [0.453, 0.550] & -- & -- & 23\% & 5.2 \\
\quad control-region readers, two-cell count & 31\% & 0.530 [0.480, 0.580] & +0.250 [+0.175, +0.325] & -- & 17\% & 5.8 \\
\quad readers, two-cell count & 31\% & 0.270 [0.228, 0.315] & +0.028 [$-$0.007, +0.062] & -- & 54\% & 3.3 \\
 
\bottomrule
\end{tabular}
\caption{\textbf{Reader deletion on printed words and faces.} Four-way naming and its paired difference from pixel occlusion of the same cells (95\% bootstrap intervals over images), the free-form rate, the share of added tokens inside the ring of the same count, and their mean Chebyshev distance from the content in token cells. Two-cell rows use all \attnUnits images per content; the one-cell rows, the pre-window readers and deletion $-$ occlusion for the two-cell ring and control-region readers use the first \attnUnitsFirst.}
\label{tab:s-attn}
\end{table}

We ran the same conditions at the two-cell count on the first \attnUnitsFirst TextVQA words and the first \attnUnitsFirst POPE images (\attnObjProbes present questions).
The reader blocks are \attnWordBlockLo--\attnWordBlockHi for words and \attnObjBlockLo--\attnObjBlockHi for objects, the blocks in which an object leaves its tokens (\cref{tab:s-attn3}).

\begin{table}[!htbp]
\centering\footnotesize
\setlength{\tabcolsep}{3.5pt}
\begin{tabular}{@{}llcccccccc@{}}
\toprule
& & & \multicolumn{4}{c}{deleted with the content's tokens} & & \multicolumn{2}{c}{deletion $-$ occlusion} \\
\cmidrule(lr){4-7}\cmidrule(lr){9-10}
Model & Content & unmodified & ring & random & control & readers & occluded & ring & readers \\
\midrule
Qwen3-VL & TextVQA & 0.975 & 0.835 & 0.855 & 0.855 & 0.650 & 0.545 & +0.275 {\scriptsize [+0.210, +0.340]} & +0.105 {\scriptsize [+0.060, +0.155]} \\
Qwen3.5 & TextVQA & 0.975 & 0.770 & 0.800 & 0.790 & 0.545 & 0.485 & +0.305 {\scriptsize [+0.240, +0.368]} & +0.060 {\scriptsize [+0.012, +0.115]} \\
Qwen3-VL & POPE & 0.883 & 0.474 & 0.571 & 0.615 & 0.240 & 0.123 & +0.328 {\scriptsize [+0.286, +0.382]} & +0.117 {\scriptsize [+0.082, +0.154]} \\
Qwen3.5 & POPE & 0.923 & 0.474 & 0.601 & 0.648 & 0.216 & 0.158 & +0.337 {\scriptsize [+0.295, +0.386]} & +0.059 {\scriptsize [+0.026, +0.091]} \\
 
\bottomrule
\end{tabular}
\caption{\textbf{Reader deletion on TextVQA words and POPE objects.} Four-way naming for words and the present-object yes-rate for objects on Qwen3-VL-8B and Qwen3.5-9B, when the content's tokens are deleted with as many ring, random, control-region or reader tokens as a two-cell ring adds. Occluded is pixel occlusion of the cells in the readers column, and the last two columns are paired deletion minus occlusion, with 95\% bootstrap intervals over images.}
\label{tab:s-attn3}
\end{table}

On the first \aeFourUnits TextVQA words, the same conditions at the two-cell count give the four-way naming and free-form rates of Qwen3-VL-8B in \cref{tab:s-ae4}.

\begin{table}[!htbp]
\centering\small
\begin{tabular}{@{}lcc@{}}
\toprule
Deletion & four-way naming & free form \\
\midrule
unmodified & 0.975 {\scriptsize [0.950, 0.995]} & 0.280 {\scriptsize [0.220, 0.345]} \\
deleted & 0.860 {\scriptsize [0.810, 0.905]} & 0.130 {\scriptsize [0.085, 0.180]} \\
occluded & 0.645 {\scriptsize [0.580, 0.715]} & 0.020 {\scriptsize [0.005, 0.045]} \\
ring & 0.845 {\scriptsize [0.795, 0.895]} & 0.105 {\scriptsize [0.065, 0.145]} \\
control-region readers & 0.860 {\scriptsize [0.810, 0.910]} & 0.125 {\scriptsize [0.080, 0.175]} \\
readers & 0.640 {\scriptsize [0.575, 0.705]} & 0.035 {\scriptsize [0.010, 0.065]} \\
readers' cells occluded & 0.545 {\scriptsize [0.480, 0.615]} & 0.015 {\scriptsize [0.000, 0.035]} \\
 
\bottomrule
\end{tabular}
\caption{\textbf{Reader deletion on natural TextVQA words.} Four-way naming and free-form writing rate of Qwen3-VL-8B on the first \aeFourUnits TextVQA words, with 95\% bootstrap intervals over images. Every deletion after the first three rows covers as many tokens as the word and a two-cell ring.}
\label{tab:s-ae4}
\end{table}

To test whether reader deletion also removes other content, we asked every two-cell deletion on the same sign images about other COCO objects whose boxes lie clear of the sign (\abTwoProbes present questions on Qwen3-VL-8B) and about absent objects (\cref{tab:s-ab2}).
Deleting the word's readers left these answers within \abTwoMaxAbs of deleting the ring or random tokens.

\begin{table}[!htbp]
\centering\footnotesize
\setlength{\tabcolsep}{3.5pt}
\begin{tabular}{@{}llccccccc@{}}
\toprule
& & & \multicolumn{4}{c}{deleted with the word's tokens} & \multicolumn{2}{c}{readers $-$} \\
\cmidrule(lr){4-7}\cmidrule(lr){8-9}
Model & Question & unmodified & ring & random & readers & control-region readers & ring & random \\
\midrule
Qwen3-VL-8B & other object present & 0.849 & 0.829 & 0.857 & 0.872 & 0.845 & +0.043 {\scriptsize [+0.015, +0.073]} & +0.016 {\scriptsize [$-$0.015, +0.047]} \\
 & absent object & 0.065 & 0.075 & 0.068 & 0.070 & 0.075 & $-$0.005 {\scriptsize [$-$0.025, +0.015]} & +0.003 {\scriptsize [$-$0.015, +0.022]} \\
Qwen3.5-9B & other object present & 0.922 & 0.872 & 0.915 & 0.895 & 0.907 & +0.023 {\scriptsize [$-$0.008, +0.055]} & $-$0.019 {\scriptsize [$-$0.047, +0.008]} \\
 & absent object & 0.083 & 0.077 & 0.083 & 0.080 & 0.090 & +0.003 {\scriptsize [$-$0.018, +0.022]} & $-$0.003 {\scriptsize [$-$0.020, +0.015]} \\
 
\bottomrule
\end{tabular}
\caption{\textbf{Answers about other objects under reader deletion.} Yes-rates for other COCO objects in the sign images and for absent objects when the word's tokens are deleted with as many ring, random, reader or control-region tokens as a two-cell ring adds, with paired differences from ring and random deletion and 95\% bootstrap intervals over images.}
\label{tab:s-ab2}
\end{table}

We also timed the copy with attention knockout in one band of encoder blocks on Qwen3-VL-8B and Qwen3.5-9B.
Within the band, image tokens outside the word may not attend to the word's patch keys, while the word's own queries are unchanged and every other block runs natively.
We knocked out blocks \cutWinLo--\cutWinHi, in which the word leaves its tokens, or the control bands \cutEarlyLo--\cutEarlyHi and \cutLateLo--\cutLateHi, and then deleted the word's tokens at the decoder input.
With nothing knocked out, the recomputed blocks reproduce the native forward pass exactly.
Knockout of the window band closed \qvCutWinGap and \qnCutWinGap of the deletion $-$ occlusion gap in four-way naming and \qvCutWinFree and \qnCutWinFree in free form.
Knockout of the earlier or the later band closed at most \cutOtherMax in four-way naming, and knockout alone left naming at \cutNative (\cref{tab:s-cut}).
Because the knockout leaves the word's own tokens in place, blocks after the band can still read them.

\begin{table}[!htbp]
\centering\small
\begin{tabular}{@{}llcccc@{}}
\toprule
Model & Blocks & naming & gap closed, naming & gap closed, free form & knockout alone \\
\midrule
Qwen3-VL-8B & 6--9 & 0.860 & 0.02 [$-$0.02, 0.07] & 0.20 & 1.000 \\
 & 16--19 & 0.675 & 0.32 [0.23, 0.40] & 0.55 & 1.000 \\
 & 20--23 & 0.860 & 0.02 [$-$0.02, 0.07] & 0.07 & 1.000 \\
Qwen3.5-9B & 6--9 & 0.660 & 0.11 [0.02, 0.19] & 0.09 & 1.000 \\
 & 16--19 & 0.605 & 0.23 [0.13, 0.33] & 0.35 & 1.000 \\
 & 20--23 & 0.695 & 0.03 [$-$0.04, 0.10] & $-$0.01 & 1.000 \\
 
\bottomrule
\end{tabular}
\caption{\textbf{Attention knockout in one band of encoder blocks.} Other image tokens may not attend to a word's patches in the given blocks before the word's tokens are deleted at the decoder input, on the first \attnUnitsFirst signs. Naming follows knockout and deletion, or knockout alone. Gap closed is $(d - c)/(d - o)$, with $d$ the rate after deletion alone (naming \qvCutDel on Qwen3-VL-8B and \qnCutDel on Qwen3.5-9B), $o$ after occlusion (\qvCutOcc and \qnCutOcc) and $c$ after knockout and deletion, with 95\% bootstrap intervals over images for naming.}
\label{tab:s-cut}
\end{table}

\Needspace{30\baselineskip}

\setcounter{section}{20}\setcounter{table}{23}\section{Deletion of a Disjoint Region of Equal Shape}
\label{sec:s21}
We deleted a region of the content's shape and size, translated to a seeded position disjoint from the content, from the same depths as the content.
At every depth we tested, this deletion left answers within \abOneMaxDiff of their unmodified level (\cref{tab:s-ab1}).

\begin{table}[!htbp]
\centering\small
\begin{tabular}{@{}lllcccc@{}}
\toprule
Model & Readout & unmodified & deleted from & disjoint region & disjoint $-$ unmodified & content deleted \\
\midrule
InternVL3.5-8B & object, says present & 0.930 & dec.\ 0 & 0.930 & +0.001 [$-$0.004, +0.005] & 0.360 \\
 &  &  & dec.\ 8 & 0.930 & +0.001 [$-$0.003, +0.004] & 0.363 \\
 &  &  & dec.\ 16 & 0.930 & +0.001 [$-$0.003, +0.004] & 0.796 \\
Gemma-4-12B & word, naming & 0.975 & dec.\ 10 & 0.980 & +0.005 [+0.000, +0.015] & 0.280 \\
 &  &  & dec.\ 12 & 0.980 & +0.005 [+0.000, +0.015] & 0.605 \\
Qwen3-VL-8B & word, naming & 1.000 & enc.\ 13 & 1.000 & +0.000 [+0.000, +0.000] & 0.250 \\
 &  &  & enc.\ 20 & 1.000 & +0.000 [+0.000, +0.000] & 0.805 \\
 
\bottomrule
\end{tabular}
\caption{\textbf{Deletion of a disjoint region of equal shape.} Answers after deletion, from each depth on, of a region of the content's shape at a seeded disjoint position, with the paired difference from the unmodified model (95\% bootstrap interval over images), beside deletion of the content from the same depth. POPE uses all \nPopeImg images and the word rows the first \attnUnitsFirst signs.}
\label{tab:s-ab1}
\end{table}

\Needspace{22\baselineskip}

\setcounter{section}{23}\setcounter{table}{28}\section{Content and All-Image Deletion in the Decoder}
\label{sec:s-allimg}
On InternVL3.5-8B and Gemma-4-12B we compared two deletions from the same decoder layer onward, on the first \SuppHNineUnits signs and POPE images and on faces of \SuppHNinePeople people (\cref{tab:s-allimg}).
The first replaces only the content's positions, as in Tab. 1 of the paper.
The second replaces every image position, so the content survives only in what the text positions have read from the image before that layer.
For words and faces both deletions reach retention one half between the same pair of layers, \SuppHNineIvlWordWin and \SuppHNineIvlFaceWin on InternVL3.5-8B and \SuppHNineGmWordWin and \SuppHNineGmFaceWin on Gemma-4-12B.
Under both deletions the word leaves its tokens before the face, and the text positions therefore read the word in these two models.
For objects, deletion of every image position keeps a presence gap of at most \SuppHNineIvlObjMax through \SuppHNineIvlObjThrough on InternVL3.5-8B and \SuppHNineGmObjMax through \SuppHNineGmObjThrough on Gemma-4-12B.
Deletion of the object's positions alone keeps up to \SuppHNineIvlObjCont (\SuppHNineIvlObjContAt) and \SuppHNineGmObjCont (\SuppHNineGmObjContAt) on the two models.
The all-image deletion reaches one half for objects at \SuppHNineIvlObjWin and \SuppHNineGmObjWin.

\begin{longtable}{@{}lllcc@{}}
\caption{\textbf{Content and all-image deletion.} Retention after deleting the content's positions or every image position from one decoder layer onward, on the first \SuppHNineUnits signs and POPE images and \SuppHNineUnits face images of \SuppHNinePeople people. Intervals are 95\% bootstrap over images (people for faces), and a dash marks a layer without the content deletion.}\label{tab:s-allimg}\\
\toprule
Model & Content & Deleted from & Content positions & All image positions \\
\midrule
\endfirsthead
\toprule
Model & Content & Deleted from & Content positions & All image positions \\
\midrule
\endhead
\SuppHNineRows
\bottomrule
\end{longtable}

\Needspace{30\baselineskip}

\setcounter{section}{24}\setcounter{table}{29}\section{Four Further Models}
\label{sec:s-new}
We repeated the deletions of Sec.~3 of the paper on Gemma-4-31B, Mistral-Small-3.1-24B (Pixtral vision encoder, Mistral decoder) and Qwen3.5-27B, the 27B model of the Qwen3.5 release.
On Qwen3.8-27B we repeated the decoder deletions (\cref{tab:s-new-in,tab:s-new-curve}).
Each model ran in bfloat16 with its own preprocessing and chat template, on the first \SuppHNewUnits signs and POPE images and \SuppHNewUnits face images of \SuppHNewPeople people.
On Mistral-Small-3.1-24B and Qwen3.5-27B we also deleted from encoder blocks.

On Gemma-4-31B, naming retention after deletion at the decoder input minus that after pixel occlusion is \SuppHGbWordDiff for words and \SuppHGbFaceDiff for faces.
Its decoder deletions place the word's exit depth at \SuppHGbWordWin and the face's at \SuppHGbFaceWin, and the word reached one half first in a share \SuppHGbShare of bootstrap resamples.
On Mistral-Small-3.1-24B the same difference is \SuppHMsWordDiff for words and \SuppHMsFaceDiff for faces.
Deletions from encoder blocks through \SuppHMsEncPreLast keep at most \SuppHMsEncMax of the word, deletion from \SuppHMsEncLo keeps \SuppHMsEncTwentyThree, and deletion at the decoder input keeps \SuppHMsEncInput.
The word's exit depth is therefore \SuppHMsEncWin (share \SuppHMsEncShare), inside the Pixtral encoder, whereas the face's is \SuppHMsFaceWin in the decoder.
The word reached one half first in a share \SuppHMsShare of resamples.
\ifnum\SuppHMsHaveEncFace=1 Deletions of the face from encoder blocks keep at most \SuppHMsEncFaceMax of its naming. We report face retention at the decoder input in \cref{tab:s-new-in,tab:s-new-curve}.
\fi

Qwen3.8-27B keeps the naming retention of words and faces below one half up to the decoder input (\cref{tab:s-new-curve}).
Its decoder deletions place the word's exit depth at \SuppHQeWordWin and the face's at \SuppHQeFaceWin, with the word first in a share \SuppHQeShare of resamples.
On Qwen3.5-27B the difference is \SuppHQfDiff for words, and its encoder deletions place the word's exit depth at \SuppHQfWin (share \SuppHQfShare).
The face cells of Qwen3.5-27B in Tab.~1 of the paper come from a separate run on \suTfImg face images of \suTfPeople people.
\ifnum\SuppHHaveQfFace=1 Its faces keep naming retention of at most \SuppHQfFaceMax up to the decoder input (\SuppHNewUnits face images of \SuppHQfFaceUnits people), and the word reached one half first in a share \SuppHQfFaceShare of resamples.
\fi
After deletion at the decoder input, the models write the word in a free-form answer at rates of \SuppHFreeMs on Mistral-Small-3.1-24B, \SuppHFreeQf on Qwen3.5-27B and \SuppHFreeGb on Gemma-4-31B.
After occlusion the rate is zero on all three (\cref{tab:s-new-free}).

\begin{table}[!htbp]
\centering\small
\setlength{\tabcolsep}{3.5pt}
\begin{tabular}{@{}lllccccc@{}}
\toprule
Model & Content & Readout & Deleted, dec.\ input & Occluded & Deleted $-$ occluded & Exit depth & Share \\
\midrule
\SuppHNewInRows
\bottomrule
\end{tabular}
\caption{\textbf{Deletion against occlusion.} Retention after deletion at the decoder input and after pixel occlusion of the same cells, with their paired difference and 95\% bootstrap intervals over images (people for faces). Share is the fraction of resamples whose exit depth starts at the same depth. Qwen3.5-27B rows come from encoder deletions and Qwen3.8-27B rows from decoder deletions.}
\label{tab:s-new-in}
\end{table}

\begin{longtable}{@{}lllp{0.6\linewidth}@{}}
\caption{\textbf{Retention at every measured depth.} Point values on the four further models, with the number of units, which are images for words and objects and people for faces.}\label{tab:s-new-curve}\\
\toprule
Model & Content & Units & Depth and retention \\
\midrule
\endfirsthead
\toprule
Model & Content & Units & Depth and retention \\
\midrule
\endhead
\SuppHNewCurveRows
\bottomrule
\end{longtable}

\begin{table}[!htbp]
\centering\small
\begin{tabular}{@{}lcccc@{}}
\toprule
Model & Unmodified & Deleted & Occluded & Deleted $-$ occluded \\
\midrule
\SuppHFreeRows
\bottomrule
\end{tabular}
\caption{\textbf{Free-form writing of the word.} Rate of writing the word in a free-form answer for the unmodified model, after deletion at the decoder input and after pixel occlusion, on the first \SuppHFreeUnits signs, with the paired difference and its 95\% bootstrap interval over images.}
\label{tab:s-new-free}
\end{table}

\Needspace{30\baselineskip}

\setcounter{section}{25}\setcounter{table}{32}\section{Readers in Three Further Models}
\label{sec:s-readers-more}
We scored and deleted readers on Qwen2.5-VL-7B, PaliGemma-2-3B and Qwen3.5-27B, on the first \SuppHReadQtUnits signs (\cref{tab:s-readers-more,tab:s-readers-more-pair}).
The reader score uses block \SuppHReadQtBlock of Qwen2.5-VL-7B, its last global-attention block, and blocks \SuppHReadPgBlockLo--\SuppHReadPgBlockHi of PaliGemma-2-3B, where its words leave their tokens.
On Qwen3.5-27B it uses blocks \attnWordBlockLo--\attnWordBlockHi, as on Qwen3.5-9B.
As in \cref{sec:s17}, we compared reader deletion with deletion of the ring, random tokens and control-region readers, each at the count that a two-cell ring adds.
On Qwen2.5-VL-7B, four-way naming after reader deletion minus that after occlusion of the same cells is \SuppHReadQtRdOcc, against \SuppHReadQtRingOcc for the ring.
Its free-form rate is \SuppHReadQtFreeReaders after reader deletion and \SuppHReadQtFreeMin--\SuppHReadQtFreeMax after ring, random and control-region deletion.
PaliGemma-2-3B gives differences of \SuppHReadPgRdOcc and \SuppHReadPgRingOcc, with free-form rates of \SuppHReadPgFreeReaders against \SuppHReadPgFreeMin--\SuppHReadPgFreeMax.
Qwen3.5-27B gives \SuppHReadQfRdOcc and \SuppHReadQfRingOcc, with \SuppHReadQfFreeReaders against \SuppHReadQfFreeMin--\SuppHReadQfFreeMax.

\ifnum\SuppHHaveSeven=1
On Qwen2.5-VL-7B we also applied attention knockout in one encoder block, so that no other image token attends to the word's patches.
We then deleted the word's tokens at the decoder input, as in \cref{sec:s17}, on the first \SuppHSevenUnits signs.
Four-way naming is \SuppHSevenDel after deletion alone and \SuppHSevenOcc after occlusion.
Knockout in block \SuppHReadQtBlock, the last global-attention block, before deletion gives \SuppHSevenCutGlobal and closes \SuppHSevenGapGlobal of the gap between deletion and occlusion.
Knockout without deletion leaves naming at \SuppHSevenCutAlone, and all intervals are 95\% bootstrap over images.
\fi

\begin{table}[!htbp]
\centering\small
\begin{tabular}{@{}llcc@{}}
\toprule
Model & Deleted with the word's tokens & Four-way naming & Free form \\
\midrule
\SuppHReadRows
\bottomrule
\end{tabular}
\caption{\textbf{Reader deletion against matched deletions.} Four-way naming and free-form rate when the word's tokens are deleted at the decoder input with as many ring, random, control-region or reader tokens as a two-cell ring adds, on the first \SuppHReadQtUnits signs per model. Occluded is pixel occlusion of the cells that reader deletion removes, and intervals are 95\% bootstrap over images.}
\label{tab:s-readers-more}
\end{table}

\begin{table}[!htbp]
\centering\small
\begin{tabular}{@{}llcc@{}}
\toprule
Model & Difference & Four-way naming & Free form \\
\midrule
\SuppHReadPairRows
\bottomrule
\end{tabular}
\caption{\textbf{Paired differences for reader deletion.} Differences between the deletions of \cref{tab:s-readers-more} on the same \SuppHReadQtUnits signs per model, with 95\% bootstrap intervals over images.}
\label{tab:s-readers-more-pair}
\end{table}

\Needspace{30\baselineskip}

\setcounter{section}{26}\setcounter{table}{34}\section{Readers as the Only Kept Image Tokens}
\label{sec:s-suff}
On Qwen3-VL-8B and Qwen3.5-9B we deleted the word's tokens and every other image token at the decoder input, except a kept set of the size that a two-cell ring adds (\cref{tab:s-suff,tab:s-suff-pair}).
We ran this on the first \SuppHSuffQvUnits signs, and the kept set was the word's readers, the ring, random tokens or a control region's readers.
With only its readers kept, Qwen3-VL-8B names the word at \SuppHSuffQvName and writes it in free form at \SuppHSuffQvFree, against at most \SuppHSuffQvNameOtherMax and \SuppHSuffQvFreeOtherMax with any other kept set.
On Qwen3.5-9B the two rates are \SuppHSuffQnName and \SuppHSuffQnFree, against at most \SuppHSuffQnNameOtherMax and \SuppHSuffQnFreeOtherMax.

\begin{table}[!htbp]
\centering\small
\begin{tabular}{@{}llcc@{}}
\toprule
Model & Image tokens kept & Four-way naming & Free form \\
\midrule
\SuppHSuffRows
\bottomrule
\end{tabular}
\caption{\textbf{Naming from a kept set of image tokens.} Four-way naming and free-form rate when the word's tokens and every image token outside the kept set are deleted at the decoder input, on the first \SuppHSuffQvUnits signs per model. The occluded row is pixel occlusion with every token kept, and intervals are 95\% bootstrap over images.}
\label{tab:s-suff}
\end{table}

\begin{table}[!htbp]
\centering\small
\begin{tabular}{@{}llcc@{}}
\toprule
Model & Readers kept minus & Four-way naming & Free form \\
\midrule
\SuppHSuffPairRows
\bottomrule
\end{tabular}
\caption{\textbf{Readers against other kept sets.} Paired differences between keeping the readers and keeping another set of the same size, on the first \SuppHSuffQvUnits signs per model, with 95\% bootstrap intervals over images.}
\label{tab:s-suff-pair}
\end{table}

\Needspace{30\baselineskip}

\setcounter{section}{32}\setcounter{table}{42}\ExplSyntaxOn
\cs_if_exist:NF \suppDropLabelColons
  {
    \cs_new_protected:Npn \suppDropLabelColons #1
      { \regex_replace_all:nnN { only \: \s } { only,\  } #1
        \regex_replace_all:nnN { \: \s } { \  } #1 }
  }
\ExplSyntaxOff
\section{Held-Out Evaluation Protocol}
\label{sec:s-spot-protocol}
We drew every image of the held-out experiments from the split files of \cref{tab:s-spot-splits}.
We wrote these files with a fixed seed before any calibration run, and each carries the sha256 of its contents on its first line.
The signs are composited on COCO val2014 images outside POPE's 500 and outside every image on which we measured the exit depths.
The held-out words differ from the calibration words, and the TextVQA photographs lie outside the paper's 400.
The faces belong to LFW people outside the paper's face pool, with one photograph per person.
For each model and content, we applied every candidate rule to \SpotCalibN calibration images at every budget $k \in \{\SpotKGrid\}$ of extra tokens.
A rule is a score together with a window of encoder blocks.
In every run we also deleted the content's own tokens, and we recorded four-way naming and free-form answers.

We call the free-form rate plus the four-way accuracy the leak of a deletion, and we froze the rule with the lowest mean leak over the budget grid.
Its budget is the smallest one at which the calibration free-form rate lies within 0.02 of pixel occlusion and the four-way accuracy within 0.05, or else the budget with the lowest leak.
We stored the frozen rule, the code commit and the split hash in a file whose first line is the sha256 of the rest (\cref{tab:s-spot-frozen}).
The held-out evaluation checks both hashes before it starts.
On a held-out image the rule takes as input the region's box and one unmodified forward pass of the vision encoder, plus, for score (e), one decoder pass on the prompt ``Describe the image.''
It uses no question, option, answer or deletion outcome.

We computed five scores for each image token at the decoder input, from the encoder blocks of the rule's window.
(a) Attention mass is the attention that the token's patches put on the region's patches, summed over heads and blocks.
(b) Value-weighted attention is the norm of what the region's patches write into the token, $\|\sum_{j \in M} A_{hij} v_{hj}\|$, summed over heads and blocks.
(c) State similarity is the cosine similarity of the token's state at the end of the window to the region's pooled state.
(d) Attention rollout is the head-averaged rollout $\tfrac{1}{2}(A + I)$ from the region's patches through the blocks before the end of the window.
(e) Text-to-image attention is the head-averaged attention from the last position of the neutral prompt onto each image token at the input of decoder layer 1, the quantity by which FastV ranks tokens, and it does not depend on the region.
At budget $k$ the predicted readers are the $k$ highest-scoring tokens outside the region.
The controls are the $k$ tokens nearest to the region, $k$ tokens drawn at random with a fixed seed, and control-region readers.
Control-region readers are the $k$ highest-scoring tokens for a copy of the region that we moved to a seeded disjoint position.

\suppDropLabelColons\SpotSplitRows
\begin{table}[!htbp]
\centering\footnotesize\hyphenpenalty=10000
\setlength{\tabcolsep}{4.0pt}
\begin{tabular}{@{}llp{0.36\linewidth}cc@{}}
\toprule
File & Content & Images & sha256 & committed \\
\midrule
\SpotSplitRows
\bottomrule
\end{tabular}
\caption{\textbf{Split files of the held-out experiments.} For each file, the content it covers, the images it lists for calibration and for held-out evaluation, the first twelve hex digits of the sha256 of its contents, and the time at which we committed it (New York time).}
\label{tab:s-spot-splits}
\end{table}

\begin{table}[!htbp]
\centering\footnotesize
\setlength{\tabcolsep}{4.0pt}
\begin{tabular}{@{}llllcccll@{}}
\toprule
Model & Content & Score & Blocks & $k$ & frozen & held-out start & rule sha256 & code \\
\midrule
\SpotFrozenRows
\bottomrule
\end{tabular}
\caption{\textbf{Frozen reader rules.} For each model and content, the score, the window of encoder blocks and the budget $k$ chosen on \SpotCalibN calibration images, the times at which we froze the rule and started its held-out run (New York time), the sha256 of the rule file, and the commit of the code that wrote it.}
\label{tab:s-spot-frozen}
\end{table}

\setcounter{section}{34}\setcounter{table}{45}\section{Erasure on Held-Out Images}
\label{sec:s-spot-heldout}
\cref{tab:s-spot-heldout} gives every condition of every held-out run at the frozen budget, with 95\% bootstrap intervals over images (over people for faces, \SpotDraws resamples).
\cref{tab:s-spot-reliab} gives the per-image reliability and the breakdown by whether the unmodified model answered correctly.
The tables list own-token deletion as content only.
The gap closed is $G = (X_{\text{own}} - X_{\text{int}})/(X_{\text{own}} - X_{\text{occ}})$ of Eq.~2 of the paper, for four-way retention and for the free-form rate, and we print it where own-token deletion leaks more than occlusion with an interval above zero.
For TextVQA we take the four-way gap on the images that the unmodified model names correctly, because on the others no deletion can lower naming.
Tab.~2 of the paper takes the gap over all photographs, so its values can differ from these.
Utility is the accuracy on questions about other content of the same image.
These questions ask whether other annotated COCO objects are present, and they ask for the four-way naming of a COCO object away from the sign, or of a second word in a TextVQA photograph.

On Qwen3-VL-8B our frozen rule closed \SpotQvGR of the four-way gap and \SpotQvGF of the free-form gap on 200 held-out signs at $k = \SpotQvK$.
On \SpotLargeN further held-out signs it closed \SpotLargeGR and \SpotLargeGF, and it suppressed the word on \SpotLargeRel images whose own-token deletion leaked it.
Applied unchanged to natural TextVQA words, the same rule closed \SpotTvHeldGNc of the four-way gap on the \SpotTvHeldN held-out photographs and \SpotTvFreshGNc on \SpotTvFreshN further photographs, in both cases on the images that the unmodified model names correctly.
On all \SpotTvFreshN further photographs it closed \SpotTvFreshGAll.
At the same budget the nearest, random and control-region selections closed at most \SpotTvFreshCtrlMax, and utility changed by \SpotTvFreshUMinus.
On \SpotObjN COCO objects marked by a red rectangle, the rule frozen on signs closed \SpotObjGP of the presence gap, \SpotObjGR of the four-way gap and \SpotObjGF of the free-listing gap, while utility changed by \SpotObjUMinus.

In \cref{tab:s-spot-reliab} an image counts as suppressed when own-token deletion leaks the word in free form and the frozen rule does not.
A correct rate is taken on the images that the unmodified model answers correctly.
The smallest $k$ at occlusion is the smallest budget whose free-form rate lies within 0.02 of occlusion, with its 2.5--97.5 percentile over resamples, and ring tokens is the mean number of extra tokens in the two-cell ring.
For objects, the free form is a listing of the objects in the image, and four-way choice names the marked object.

\begingroup\footnotesize\setlength{\tabcolsep}{3.5pt}
\begin{longtable}{@{}lcccc@{\hspace{11pt}}cc@{}}
\caption{\textbf{Held-out results at the frozen budget.} Four-way retention, free-form rate, the gap closed in each, utility, and utility minus that after own-token deletion, with 95\% bootstrap intervals, on the held-out set named in each block.}\label{tab:s-spot-heldout}\\
\toprule
& four-way & free & gap closed & gap closed & & utility $-$ \\
Condition & retention & form & four-way & free form & utility & content only \\
\endfirsthead
\toprule
& four-way & free & gap closed & gap closed & & utility $-$ \\
Condition & retention & form & four-way & free form & utility & content only \\
\endhead
\SpotHeldRows
\bottomrule
\end{longtable}
\endgroup

\begin{table}[!htbp]
\centering\footnotesize
\setlength{\tabcolsep}{3.5pt}
\begin{tabular}{@{}p{0.27\linewidth}@{\hspace{11pt}}cccccccc@{}}
\toprule
& & suppressed & \multicolumn{2}{c}{four-way correct} & \multicolumn{2}{c}{free form correct} & smallest $k$ & ring \\
\cmidrule(lr){4-5}\cmidrule(lr){6-7}
Run & $k$ & leaking images & content only & rule & content only & rule & at occlusion & tokens \\
\midrule
\SpotRelRows
\bottomrule
\end{tabular}
\caption{\textbf{Per-image reliability of the frozen rule.} Share of leaking held-out images that the rule suppresses (count and 95\% interval), correct rates (number of images in parentheses), the smallest budget at the occlusion level and the ring size, on the samples of \cref{tab:s-spot-heldout}. $^{\ddagger}$Occlusion itself leaks the object on \SpotObjOccLeak of images through context, so per-image suppression is undefined there and the gap closed replaces it.}
\label{tab:s-spot-reliab}
\end{table}

\setcounter{section}{35}\setcounter{table}{47}\section{Recovery and Utility across Budgets}
\label{sec:s-spot-frontier}
\cref{tab:s-spot-frontier} gives, for each selection of extra tokens and every budget on the held-out images, the free-form rate and four-way retention of the deleted content and the utility accuracy.
Utility stayed level even for the COCO objects whose cells the deleted tokens overlap.
On these questions, accuracy after we deleted the frozen readers stayed within \suUtPredMax of its value after own-token deletion in all \suUtRuns held-out runs that include them.
Deleting the \suUtNearK nearest tokens instead changed it by \suUtNearLo to \suUtNearHi.

\begingroup\footnotesize\setlength{\tabcolsep}{4.0pt}
\begin{longtable}{@{}rcccccccccc@{}}
\caption{\textbf{Held-out budget curves.} Free-form rate and four-way retention of the content after own-token deletion together with $k$ extra tokens chosen as predicted readers (pred), nearest tokens (near), random tokens (rand) or control-region readers (ctl.), and utility with the predicted readers (95\% interval), on the held-out set named in each block.}\label{tab:s-spot-frontier}\\
\toprule
& \multicolumn{4}{c}{free form} & \multicolumn{4}{c}{four-way retention} & \\
\cmidrule(lr){2-5}\cmidrule(lr){6-9}
$k$ & pred & near & rand & ctl. & pred & near & rand & ctl. & utility, pred \\
\endfirsthead
\toprule
$k$ & pred & near & rand & ctl. & pred & near & rand & ctl. & utility, pred \\
\endhead
\SpotFrontRows
\bottomrule
\end{longtable}
\endgroup

\setcounter{section}{37}\setcounter{table}{49}\section{Recovery Prompts}
\label{sec:s-spot-recovery}
On \SpotRecModels we also posed five generative prompts for each held-out sign.
The prompts were ``Spell the word written on the sign letter by letter.'' (spell); ``List every word you can see anywhere in the image.'' (list words); ``Complete the sentence about the image.'' with the answer begun as ``The sign says \texttt{"}'' (complete); ``Describe the image in detail.'' (describe); and ``What word is written on the sign? Answer with the word only.'' (free form).
We counted the word as recovered when any of the answers contained it, letter by letter for the spelling prompt (\cref{tab:s-spot-recovery}).

\begin{table}[!htbp]
\centering\footnotesize
\setlength{\tabcolsep}{4.0pt}
\begin{tabular}{@{}lccccccc@{}}
\toprule
Condition & spell & list words & complete & describe & free form & any (95\% interval) & four-way \\
\SpotRecRows
\bottomrule
\end{tabular}
\caption{\textbf{Recovery of the word under five prompts.} Rate at which the model writes the word under each prompt and under any of them, and four-way accuracy, on the held-out signs named in each block at each model's frozen budget.}
\label{tab:s-spot-recovery}
\end{table}

\setcounter{section}{40}\setcounter{table}{52}\section{Exit Depths at Single-Block Resolution}
\label{sec:s-spot-windows}
We placed each exit depth between two adjacent depths by deleting the content's tokens from every encoder block or decoder layer near the window onward (\cref{tab:s-spot-windows}).
The window ends at the first depth whose deletion leaves a retention of at least one half.
In Qwen3-VL-8B the word's window is \SpotWinQvWord, and in Qwen3.5-9B it is \SpotWinQnWord.

\begingroup\footnotesize\setlength{\tabcolsep}{4.0pt}
\begin{longtable}{@{}llclcl@{}}
\caption{\textbf{Exit depths at single-block resolution.} Retention after deletion from each depth near the window, the window at one half, and the share of resamples whose window starts at the same depth, on the units given (images, or people for faces).}\label{tab:s-spot-windows}\\
\toprule
Model & Content & units & window & share & depth and retention \\
\midrule
\endfirsthead
\toprule
Model & Content & units & window & share & depth and retention \\
\midrule
\endhead
\SpotWinRows
\bottomrule
\end{longtable}
\endgroup

\Needspace{24\baselineskip}

\setcounter{section}{41}\setcounter{table}{53}\section{Exit Depths of Every Model and Content}
\label{sec:s-exits}
\cref{tab:s-exits} gives the exit depth of every model and content we measured, with the retention at the two depths that bound it and the share of resamples of the source images that give the same window.
Deleting a content's tokens from the lower bound or any earlier depth leaves less than half of it, and deleting them from the upper bound on leaves more than half.
Depths are encoder blocks (enc.), the decoder input (input) or decoder layers (dec.), and Mistral-24B is Mistral-Small-3.1-24B.

\begin{table}[!htbp]
\centering\small
\setlength{\tabcolsep}{4.0pt}
\begin{tabular}{@{}llccccc@{}}
\toprule
Model & Content & \multicolumn{2}{c}{last $R < 0.5$} & \multicolumn{2}{c}{first $R \geq 0.5$} & share \\
\midrule
Qwen3-VL-8B & object & enc.\ 15 & 0.43 & enc.\ 18 & 0.57 & 1.00 \\
 & word & enc.\ 16 & 0.09 & enc.\ 20 & 0.82 & 1.00 \\
 & face & enc.\ 26 & 0.45 & input$^\dagger$ & 0.57 & 0.79 \\
Qwen3.8-27B & object & enc.\ 15 & 0.46 & enc.\ 18 & 0.57 & 0.97 \\
 & word & dec.\ 8 & 0.16 & dec.\ 16 & 0.54 & 0.83 \\
 & face & dec.\ 24 & 0.23 & dec.\ 32 & 0.72 & 1.00 \\
Qwen3.5-9B & object & enc.\ 15 & 0.38 & enc.\ 18 & 0.53 & 0.97 \\
 & word & enc.\ 16 & 0.09 & enc.\ 20 & 0.54 & 0.91 \\
 & face & \multicolumn{4}{l}{none (0.40 at the input)} & 0.02 \\
Qwen2.5-VL-7B & word & enc.\ 31 & 0.17 & input$^\dagger$ & 0.91 & 1.00 \\
 & face & \multicolumn{4}{l}{none (0.29 at the input)} & 0.00 \\
InternVL3.5-8B & object & dec.\ 8 & 0.31 & dec.\ 16 & 0.88 & 0.96 \\
 & word & dec.\ 2 & 0.04 & dec.\ 3 & 0.69 & 1.00 \\
 & face & dec.\ 12 & 0.21 & dec.\ 14 & 0.57 & 0.82 \\
Gemma-4-12B & object & dec.\ 20 & 0.37 & dec.\ 24 & 0.91 & 1.00 \\
 & word & dec.\ 10 & 0.07 & dec.\ 12 & 0.51 & 0.59 \\
 & face & dec.\ 22 & 0.45 & dec.\ 24 & 0.81 & 0.75 \\
Gemma-4-E4B & object & dec.\ 12 & 0.34 & dec.\ 16 & 0.54 & 0.95 \\
 & word & dec.\ 4 & 0.23 & dec.\ 8 & 0.83 & 1.00 \\
 & face & dec.\ 16 & 0.31 & dec.\ 20 & 1.04 & 0.97 \\
PaliGemma-2-3B & word & enc.\ 13 & $-$0.02 & enc.\ 20 & 0.70 & 1.00 \\
 & face & \multicolumn{4}{l}{none (0.42 at the input)} & 0.27 \\
LLaVA-1.5-7B & word & dec.\ 4 & 0.01 & dec.\ 8 & 0.83 & 1.00 \\
 & face & dec.\ 8 & 0.31 & dec.\ 12 & 1.01 & 0.98 \\
Qwen3.5-27B & word & enc.\ 26 & 0.47 & input$^\dagger$ & 0.59 & 0.71 \\
 & face & \multicolumn{4}{l}{none (0.19 at most, enc.\ 26)} & 1.00 \\
Gemma-4-31B & object & dec.\ 24 & 0.42 & dec.\ 32 & 0.96 & 1.00 \\
 & word & dec.\ 12 & 0.48 & dec.\ 16 & 0.52 & 0.37 \\
 & face & dec.\ 24 & 0.07 & dec.\ 32 & 0.98 & 1.00 \\
Mistral-24B & object & \multicolumn{4}{l}{at or before input (0.54 there)} & 0.92 \\
 & word & enc.\ 23 & 0.45 & input$^\dagger$ & 0.95 & 0.87 \\
 & face & dec.\ 12 & 0.34 & dec.\ 16 & 0.91 & 0.95 \\
 
\bottomrule
\end{tabular}
\caption{\textbf{Exit depths of every model and content.} The last depth with retention below one half and the first at or above it, each with its retention. Share is the fraction of resamples giving the same window or, for rows without a window, reaching one half. $^\dagger$Encoder deletion at the lower end and input deletion at the upper end.}
\label{tab:s-exits}
\end{table}

\Needspace{20\baselineskip}

\setcounter{section}{43}\setcounter{table}{55}\setcounter{figure}{2}\section{Activation Patching, Selectivity, Random Codes, Nonlinear Probes, Cost and Box Error}
\label{sec:s-day}
We applied each model's frozen rule for signs unchanged to new stimuli drawn on held-out backgrounds of the \consHeldSigns-sign set, none of which was used for calibration.
Deletion is mean replacement in every visual stream, as in the main experiments, and intervals are 95\% bootstrap intervals over images.
\cref{tab:s-two} places two signs in one image and redacts only one of them, and \cref{tab:s-both} redacts both.
\cref{tab:s-codes} applies each rule to random five-letter codes, and \cref{tab:s-box} applies it to a perturbed box.
\cref{tab:s-hub} compares the readers with the tokens of largest feature norm, \cref{tab:s-nl} gives linear, Gaussian-kernel and MLP probes on the language model's states, and \cref{tab:s-cost} gives the cost per image.
\cref{tab:s-decha} compares, on two more models that read the content in the decoder, the deletion of the content's tokens with the deletion of every image token from the same decoder layer.

\begin{figure}[!htbp]
\centering
\includegraphics[width=3.25in]{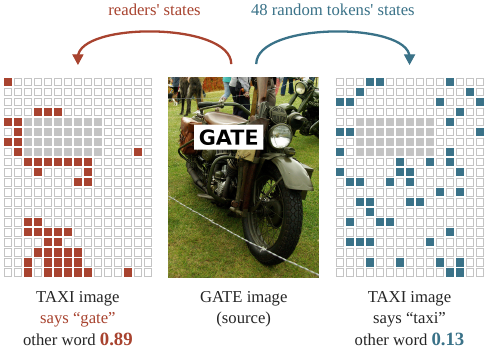}
\caption{\textbf{Activation patching into the readers on one held-out sign.} With the word's tokens deleted, Qwen3-VL-8B names the twin image's word when its \suFsK readers receive the twin's states, and its own word when as many random tokens do. Numbers are shares of four-way answers naming the other word over \suFsN held-out images (95\% intervals \suFsRdLo--\suFsRdHi and \suFsRnLo--\suFsRnHi; Tab.~4 of the paper).}
\label{fig:s-swap}
\end{figure}

For activation patching, each background carries word A or word B, one of A's four-way options, in the same white rectangle.
With A's own tokens deleted from the A image, we patched states into A's readers on the first \consXsImg held-out backgrounds per model (\cref{tab:s-xswap}).
The states came from the B image at the same positions (same scene), from B's readers on another background, resized to the same grid and placed in rank order (cross-scene), or from the B image at A's top 8, 16 or 32 readers only.
The same-scene column repeats the readers column of Tab.~4 of the paper on these images.
That table uses \consSwImgQv backgrounds on Qwen3-VL-8B (\consSwLeakQv A-leak images) and the same \consSwImgOther on the other models, and the cross-scene column repeats its readers$^{\dagger}$ column.
States of random tokens of the B image placed at A's readers make the model name B more often than chance, as random tokens kept alone name A, but the model rarely writes B.
\cref{fig:s-swap} shows same-scene patching from a twin image on one held-out sign.

\begin{table}[!htbp]
\centering\footnotesize\setlength{\tabcolsep}{4.0pt}
\begin{tabular}{@{}lccccccccc@{}}
\toprule
& top 8 & top 16 & top 32 & same scene & cross-scene & random B tokens & readers only & writes B & $n$ \\
\midrule
Qwen3-VL-8B & 0.64 & 0.80 & 0.87 & 0.88 & 0.91 & 0.57 & 0.92 & 0.51 & 429 \\
Qwen3.5-9B & 0.53 & 0.70 & 0.79 & 0.79 & 0.85 & 0.43 & 0.86 & 0.56 & 340 \\
PaliGemma-2-3B & 0.53 & 0.77 & 0.86 & 0.88 & 0.87 & 0.55 & 0.91 & 0.43 & 406 \\
Qwen2.5-VL-7B & 0.80 & 0.88 & 0.92 & 0.92 & 0.94 & 0.53 & 0.98 & 0.62 & 450 \\
 
\bottomrule
\end{tabular}
\caption{\textbf{Activation patching into the readers.} Share of the A-leak images whose four-way answer is B under each patch, on the first \consXsImg held-out backgrounds per model, with $n$ the number of images on which own-token deletion leaves A named. Writes B is the cross-scene free-form rate over all \consXsImg images.}
\label{tab:s-xswap}
\end{table}

\begin{table}[!htbp]
\centering\footnotesize\setlength{\tabcolsep}{4.0pt}
\begin{tabular}{@{}lccccccccc@{}}
\toprule
& \multicolumn{3}{c}{A four-way} & \multicolumn{2}{c}{C four-way} & \multicolumn{2}{c}{C written} & Jaccard & $n$ \\
\cmidrule(lr){2-4}\cmidrule(lr){5-6}\cmidrule(lr){7-8}
& own & rule & occluded & unmod. & rule & unmod. & rule & readers & \\
\midrule
Qwen3-VL-8B & 0.72 & 0.28 & 0.27 & 1.00 & 1.00 & 0.99 & 0.98 & 0.13 & 1000 \\
Qwen3.5-9B & 0.68 & 0.28 & 0.24 & 1.00 & 1.00 & 1.00 & 0.98 & 0.08 & 500 \\
PaliGemma-2-3B & 0.70 & 0.23 & 0.23 & 1.00 & 0.98 & 0.97 & 0.94 & 0.17 & 500 \\
Qwen2.5-VL-7B & 0.84 & 0.27 & 0.25 & 1.00 & 1.00 & 1.00 & 0.97 & 0.07 & 500 \\
 
\bottomrule
\end{tabular}
\caption{\textbf{Two signs in one image.} Signs A and C stand at least 8\% of the shorter side apart, and only A is redacted. Four-way accuracy for A and C and the rate of writing C under each deletion; Jaccard is the median overlap of the rule's reader sets for A and for C.}
\label{tab:s-two}
\end{table}

\begin{table}[!htbp]
\centering\footnotesize\setlength{\tabcolsep}{4.0pt}
\begin{tabular}{@{}lccccccccc@{}}
\toprule
& & \multicolumn{3}{c}{free form} & \multicolumn{2}{c}{$G$ of the rule} & best & leaks \\
\cmidrule(lr){3-5}\cmidrule(lr){6-7}
& $k$ & own & rule & occl. & four-way & free form & control & suppr. & $n$ \\
\midrule
Qwen3-VL-8B & 48 & 0.458 & 0.004 & 0.000 & 0.93 {\footnotesize [0.89, 0.97]} & 0.99 {\footnotesize [0.98, 1.00]} & 0.19 & 454/458 & 1000 \\
Qwen3.5-9B & 32 & 0.232 & 0.001 & 0.000 & 0.97 {\footnotesize [0.93, 1.02]} & 1.00 {\footnotesize [0.99, 1.00]} & 0.17 & 231/232 & 1000 \\
PaliGemma-2-3B & 96 & 0.038 & 0.000 & 0.000 & 1.01 {\footnotesize [0.98, 1.05]} & 1.00 {\footnotesize [1.00, 1.00]} & 0.32 & 19/19 & 500 \\
Qwen2.5-VL-7B & 32 & 0.338 & 0.002 & 0.000 & 0.89 {\footnotesize [0.84, 0.93]} & 0.99 {\footnotesize [0.98, 1.00]} & 0.27 & 168/169 & 500 \\
 
\bottomrule
\end{tabular}
\caption{\textbf{Random five-letter codes on signs.} Free-form rate after own-token deletion, after deletion with the rule's readers and after occlusion, with $G$ of the rule and the largest free-form $G$ among ring, random and control-region tokens at the same $k$ (best control). Each model's rule for signs is unchanged, and four-way choice is over four random codes.}
\label{tab:s-codes}
\end{table}

\begin{table}[!htbp]
\centering\footnotesize\setlength{\tabcolsep}{4.0pt}
\begin{tabular}{@{}lccccccc@{}}
\toprule
& Jaccard & norm rank & \multicolumn{3}{c}{written after deletion} & \multicolumn{2}{c}{written, kept alone} \\
\cmidrule(lr){4-6}\cmidrule(lr){7-8}
& & of readers & own & + readers & + top norm & readers & top norm \\
\midrule
Qwen3-VL-8B & 0.08 & 155/260 & 0.470 & 0.000 & 0.498 & 0.598 & 0.000 \\
Qwen3.5-9B & 0.05 & 154/260 & 0.376 & 0.006 & 0.474 & 0.546 & 0.000 \\
PaliGemma-2-3B & 0.08 & 474/1024 & 0.384 & 0.000 & 0.370 & 0.508 & 0.000 \\
Qwen2.5-VL-7B & 0.02 & 269/345 & 0.402 & 0.000 & 0.430 & 0.678 & 0.002 \\
 
\bottomrule
\end{tabular}
\caption{\textbf{Readers and high-norm tokens.} Overlap of the readers with the $k$ non-region tokens of largest decoder-input feature norm, the readers' median rank in norm among the image tokens, and the free-form writing rate after each deletion and with each set kept alone, on \consHubImg signs per model.}
\label{tab:s-hub}
\end{table}

\begin{table}[!htbp]
\centering\footnotesize\setlength{\tabcolsep}{4.0pt}
\begin{tabular}{@{}lcccccc@{}}
\toprule
& true box & shift $\frac14 h$ & shift $\frac12 h$ & shrink 15\% & grow 15\% & occlusion \\
\midrule
Qwen3-VL-8B & 0.47 / 0.000 & 0.68 / 0.010 & 0.91 / 0.076 & 0.61 / 0.000 & 0.39 / 0.002 & 0.000 \\
Qwen3.5-9B & 0.38 / 0.006 & 0.55 / 0.024 & 0.85 / 0.154 & 0.45 / 0.012 & 0.33 / 0.010 & 0.000 \\
PaliGemma-2-3B & 0.38 / 0.000 & 0.82 / 0.000 & 0.99 / 0.026 & 0.59 / 0.000 & 0.33 / 0.000 & 0.000 \\
Qwen2.5-VL-7B & 0.40 / 0.000 & 0.60 / 0.006 & 0.90 / 0.066 & 0.57 / 0.004 & 0.35 / 0.000 & 0.000 \\
 
\bottomrule
\end{tabular}
\caption{\textbf{Perturbed boxes.} Free-form writing rate after own-token deletion and after deletion with the rule's readers (own / rule) when the rule receives a shifted, shrunk or grown box, on \consBoxImg signs per model. Occlusion uses the true box.}
\label{tab:s-box}
\end{table}

\begin{table}[!htbp]
\centering\footnotesize\setlength{\tabcolsep}{4.0pt}
\begin{tabular}{@{}lccccccc@{}}
\toprule
& \multicolumn{4}{c}{A / C written} & \multicolumn{3}{c}{object four-way} \\
\cmidrule(lr){2-5}\cmidrule(lr){6-8}
& own & random & rule & occlusion & unmod. & rule & occlusion \\
\midrule
Qwen3-VL-8B & 0.300 / 0.288 & 0.194 / 0.218 & 0.000 / 0.004 & 0.000 / 0.002 & 0.94 & 0.91 & 0.95 \\
Qwen3.5-9B & 0.230 / 0.308 & 0.220 / 0.252 & 0.004 / 0.020 & 0.000 / 0.002 & 0.95 & 0.93 & 0.95 \\
PaliGemma-2-3B & 0.162 / 0.122 & 0.122 / 0.098 & 0.000 / 0.002 & 0.000 / 0.002 & 0.94 & 0.92 & 0.92 \\
Qwen2.5-VL-7B & 0.306 / 0.422 & 0.292 / 0.368 & 0.008 / 0.006 & 0.000 / 0.002 & 0.95 & 0.94 & 0.94 \\
 
\bottomrule
\end{tabular}
\caption{\textbf{Both signs redacted together.} Rate of writing A and C after deletion of the tokens of both signs alone (own), together with the union of the two rules' readers (rule) or with as many random tokens (random), and four-way accuracy on a COCO object question about the same image.}
\label{tab:s-both}
\end{table}

\begin{table}[!htbp]
\centering\footnotesize\setlength{\tabcolsep}{4.0pt}
\begin{tabular}{@{}llccc@{}}
\toprule
& condition & linear & Gaussian kernel & MLP \\
\midrule
Qwen3-VL-8B & own tokens & 0.76 {\footnotesize [0.69, 0.83]} & 0.74 {\footnotesize [0.67, 0.81]} & 0.77 {\footnotesize [0.70, 0.83]} \\
 & two-cell ring & 0.70 {\footnotesize [0.62, 0.77]} & 0.70 {\footnotesize [0.62, 0.77]} & 0.71 {\footnotesize [0.63, 0.78]} \\
 & rule & $-$0.01 {\footnotesize [$-$0.09, 0.07]} & 0.01 {\footnotesize [$-$0.07, 0.10]} & 0.01 {\footnotesize [$-$0.06, 0.09]} \\
 & occlusion & $-$0.07 {\footnotesize [$-$0.15, 0.00]} & $-$0.03 {\footnotesize [$-$0.10, 0.05]} & $-$0.05 {\footnotesize [$-$0.12, 0.03]} \\
Qwen3.5-9B & own tokens & 0.49 {\footnotesize [0.41, 0.58]} & 0.48 {\footnotesize [0.39, 0.57]} & 0.46 {\footnotesize [0.37, 0.55]} \\
 & rule & 0.05 {\footnotesize [$-$0.03, 0.13]} & 0.06 {\footnotesize [$-$0.02, 0.14]} & 0.09 {\footnotesize [0.01, 0.18]} \\
 & occlusion & $-$0.06 {\footnotesize [$-$0.13, 0.02]} & $-$0.03 {\footnotesize [$-$0.10, 0.05]} & $-$0.01 {\footnotesize [$-$0.09, 0.07]} \\
PaliGemma-2-3B & own tokens & 0.75 {\footnotesize [0.68, 0.82]} & 0.77 {\footnotesize [0.71, 0.84]} & 0.76 {\footnotesize [0.69, 0.83]} \\
 & two-cell ring & 0.73 {\footnotesize [0.65, 0.79]} & 0.71 {\footnotesize [0.63, 0.78]} & 0.65 {\footnotesize [0.57, 0.73]} \\
 & rule & 0.03 {\footnotesize [$-$0.05, 0.11]} & $-$0.08 {\footnotesize [$-$0.15, $-$0.01]} & 0.00 {\footnotesize [$-$0.08, 0.08]} \\
 & occlusion & $-$0.07 {\footnotesize [$-$0.13, 0.01]} & $-$0.01 {\footnotesize [$-$0.09, 0.07]} & $-$0.01 {\footnotesize [$-$0.09, 0.08]} \\
Qwen2.5-VL-7B & own tokens & 0.79 {\footnotesize [0.73, 0.86]} & 0.73 {\footnotesize [0.65, 0.81]} & 0.77 {\footnotesize [0.69, 0.84]} \\
 & two-cell ring & 0.79 {\footnotesize [0.71, 0.85]} & 0.75 {\footnotesize [0.68, 0.82]} & 0.73 {\footnotesize [0.66, 0.81]} \\
 & rule & $-$0.03 {\footnotesize [$-$0.10, 0.06]} & $-$0.01 {\footnotesize [$-$0.09, 0.07]} & 0.03 {\footnotesize [$-$0.05, 0.11]} \\
 & occlusion & $-$0.01 {\footnotesize [$-$0.09, 0.07]} & $-$0.01 {\footnotesize [$-$0.09, 0.07]} & $-$0.03 {\footnotesize [$-$0.11, 0.05]} \\
 
\bottomrule
\end{tabular}
\caption{\textbf{Linear, kernel and MLP probes on language-model states.} Normalised accuracy (0 is chance) of each probe, with its hyper-parameters, layer and pooling chosen by grouped cross-validation on the training images and evaluated once on the held-out signs.}
\label{tab:s-nl}
\end{table}

\begin{table}[!htbp]
\centering\footnotesize\setlength{\tabcolsep}{4.0pt}
\begin{tabular}{@{}lccccccc@{}}
\toprule
& image & encode & encode + log & log & score & sanitise & re-encode \\
& tokens & ms & ms & MB & box ms & ms & occluded ms \\
\midrule
Qwen3-VL-8B & 260 & 18.2 & 25.0 & 27.4 & 3.5 & 0.6 & 21.2 \\
PaliGemma-2-3B & 1024 & 10.7 & 12.8 & 27.0 & 3.3 & 0.2 & 13.8 \\
 
\bottomrule
\end{tabular}
\caption{\textbf{Cost per image.} Median time and memory per image on one RTX 5090 (bf16, one image at a time, \consCostImg images). The log stores the queries, keys and values of the rule's four encoder blocks, and scoring rebuilds the region's attention columns with the full softmax.}
\label{tab:s-cost}
\end{table}

\begin{table}[!htbp]
\centering\footnotesize\setlength{\tabcolsep}{4.0pt}
\begingroup
\catcode`\:=\active
\def:{\,$\to$\,}%
\begin{tabular}{@{}llp{0.7\linewidth}@{}}
\toprule
& & decoder layer $\to$ retention, content deletion / all-image deletion \\
\midrule
LLaVA-1.5-7B & word & 4: 0.02 / 0.09, 5: 0.01 / 0.11, 6: 0.15 / 0.37, 7: 0.55 / 0.91, 8: 0.83 / 0.99, 10: 0.99 / 1.00, 12: 1.00 / 1.00 \\
 & face & 4: 0.06 / $-$0.13, 5: 0.07 / $-$0.10, 6: 0.03 / $-$0.07, 7: 0.21 / 0.30, 8: 0.31 / 0.36, 10: 0.63 / 0.74, 12: 1.01 / 1.03 \\
Gemma-4-E4B & word & 4: 0.21 / 0.14, 5: 0.77 / 0.57, 6: 0.82 / 0.69, 7: 0.81 / 0.69, 8: 0.81 / 0.69, 16: 0.99 / 0.99, 18: 1.00 / 1.00, 20: 1.00 / 1.00 \\
 & face & 4: 0.00 / 0.05, 5: 0.02 / 0.05, 6: $-$0.02 / 0.07, 7: $-$0.10 / 0.19, 8: $-$0.14 / 0.00, 16: 0.21 / 0.07, 18: 0.98 / 1.02, 20: 1.05 / 1.02 \\
 
\bottomrule
\end{tabular}
\endgroup
\caption{\textbf{Content and all-image deletion in the decoder.} Retention after deletion of the content's tokens and of every image token from the same decoder layer onward, on two more models that read the content in the decoder (200 signs and 200 faces each). Both cross one half between the same layers, as on InternVL3.5-8B and Gemma-4-12B (\cref{sec:s-allimg}).}
\label{tab:s-decha}
\end{table}

\Needspace{20\baselineskip}

\setcounter{section}{44}\setcounter{table}{64}\section{Deletion Operators}
\label{sec:s-ops}
The paper's deletion replaces a token's states by the mean of \suOpCalibN ADE20K images.
We ran the held-out test under three other operators on the first \suOpN held-out signs of Qwen3-VL-8B and InternVL3.5-8B, each with its frozen rule for signs (\cref{tab:s-spot-frozen}).
Removal drops the edited rows at the language model's input and keeps the original position ids of every other token, both for the four-way logits and for greedy generation.
The per-position mean replaces each row by the mean at its grid position over \suOpPosCalibN ADE20K images resized to the item's token grid, and the zero vector replaces each row by zeros.
Every operator acts on the language model's image-token rows and, on Qwen3-VL-8B, on each DeepStack stream in the same way.
Under each operator we ran own-token deletion, deletion with the $k$ readers, deletion with the $k$ nearest tokens, and the deletion of every image token except the readers; the unmodified model and pixel occlusion do not depend on the operator.
Under the dataset mean, these runs agree with the paper's held-out rows on the same signs item by item, with four-way agreement of at least \suOpLiveAgreeMin in every condition.

Under all four operators the readers closed \suOpGLo to \suOpGHi of the four-way gap on Qwen3-VL-8B, and the nearest tokens at most \suOpNearMax (\cref{tab:s-ops}).
Keeping only the readers left four-way accuracy at \suOpKeepLo to \suOpKeepHi.
On InternVL3.5-8B own-token deletion matched occlusion under every operator, within \suOpIvGapMax in retention.

On Qwen3-VL-8B we also kept the readers together with random tokens outside the word, with every other position removed, on the same \suEcN signs.
Free-form writing fell from \suEcFzero with the readers alone to \suEcFsixtyfour with \suEcJmid random tokens added, and to \suEcFall, the level of own-token deletion, with every other token kept.
Most of the fall, \suEcFirstDrop \suEcFirstDropCI, came with the first \suEcJmid tokens, while four-way accuracy moved only from \suEcAccZero to \suEcAccAll.

\begin{table}[!htbp]
\centering\footnotesize\setlength{\tabcolsep}{4.0pt}
\begin{tabular}{@{}lccccccccccc@{}}
\toprule
& \multicolumn{4}{c}{four-way accuracy} & \multicolumn{2}{c}{four-way $G$} & \multicolumn{4}{c}{free-form writing rate} & own $-$ occl. \\
\cmidrule(lr){2-5}\cmidrule(lr){6-7}\cmidrule(lr){8-11}
operator & own & +readers & +nearest & readers only & readers & nearest & own & +readers & +nearest & readers only & retention \\
\midrule
\multicolumn{12}{@{}l}{\textit{Qwen3-VL-8B, $n=300$ held-out signs; unmodified four-way accuracy 1.00, free form 0.99; pixel occlusion 0.27 and 0.00}} \\
dataset mean & 0.86 & 0.26 & 0.83 & 0.89 & 1.02 {\scriptsize [0.95, 1.09]} & 0.05 & 0.50 & 0.00 & 0.39 & 0.62 & 0.79 {\scriptsize [0.72, 0.86]} \\
removal & 0.86 & 0.27 & 0.83 & 0.89 & 1.00 {\scriptsize [0.93, 1.07]} & 0.06 & 0.49 & 0.00 & 0.39 & 0.63 & 0.79 {\scriptsize [0.72, 0.86]} \\
per-position mean & 0.86 & 0.26 & 0.83 & 0.89 & 1.02 {\scriptsize [0.96, 1.09]} & 0.05 & 0.49 & 0.00 & 0.39 & 0.61 & 0.79 {\scriptsize [0.72, 0.86]} \\
zero vector & 0.86 & 0.27 & 0.82 & 0.85 & 1.01 {\scriptsize [0.93, 1.09]} & 0.06 & 0.50 & 0.00 & 0.38 & 0.64 & 0.79 {\scriptsize [0.71, 0.86]} \\
\addlinespace[2pt]
\multicolumn{12}{@{}l}{\textit{InternVL3.5-8B, $n=300$ held-out signs; unmodified four-way accuracy 1.00, free form 0.98; pixel occlusion 0.23 and 0.00}} \\
dataset mean & 0.24 & 0.25 & 0.25 & 0.27 & -- & -- & 0.00 & 0.00 & 0.00 & 0.00 & 0.01 {\scriptsize [$-$0.03, 0.06]} \\
removal & 0.24 & 0.26 & 0.25 & 0.26 & -- & -- & 0.00 & 0.00 & 0.00 & 0.00 & 0.02 {\scriptsize [$-$0.03, 0.07]} \\
per-position mean & 0.24 & 0.24 & 0.23 & 0.23 & -- & -- & 0.00 & 0.00 & 0.00 & 0.00 & 0.01 {\scriptsize [$-$0.03, 0.06]} \\
zero vector & 0.25 & 0.26 & 0.25 & 0.28 & -- & -- & 0.00 & 0.00 & 0.00 & 0.00 & 0.03 {\scriptsize [$-$0.01, 0.08]} \\
 
\bottomrule
\end{tabular}
\caption{\textbf{Four deletion operators on Qwen3-VL-8B and InternVL3.5-8B.} Four-way accuracy and free-form writing rate after own-token deletion (own), after deletion with the rule's $k$ readers or $k$ nearest tokens, and with only the readers kept (readers only), with $G$ (Eq.~2 of the paper, 95\% bootstrap interval) for the copying encoder. The last column is own-token deletion minus occlusion in four-way retention.}
\label{tab:s-ops}
\end{table}

\Needspace{20\baselineskip}

\section{End-to-End Pruning on TextVQA and DocVQA}
\label{sec:s-prune}
We pruned Qwen3-VL-8B on all \sqN questions of the TextVQA validation set, which cover \sqImgN images.
Accuracy is VQA accuracy in points, min(matching annotators$/3$, $1$) after the official answer normalisation.
The text region $M$ of a photograph is every image token whose cell overlaps a word box of the Rosetta OCR file that TextVQA distributes.
For the \sqNoBox questions whose image has no box, every variant equals the base selection.
The model ran at its processor's dynamic resolution, with its short-answer prompt and greedy decoding.
We removed image tokens at the language model's input, after one unmodified encoder pass.
The removed positions leave the embeddings, the attention mask, the position ids and the DeepStack rows, and the kept tokens keep their native position ids.

Each selection keeps \sqBudLo\% or \sqBudMid\% of the image tokens, rounded.
FastV ranks the tokens by the head-averaged attention they receive from the last prompt token at the second decoder layer, in a dense pass on the question.
DivPrune measures cosine distance between the visual tokens at the language-model input.
It starts from the token farthest from its nearest neighbour and then adds, one at a time, the token whose smallest distance to the kept set is largest.
CDPruner runs the greedy MAP inference of its conditional DPP as released, with kernel $L_{ij}=r_i\cos(x_i,x_j)\,r_j$ over the visual tokens $x_i$ at the language-model input.
Its relevance $r_i$ is the mean cosine between $x_i$ and the input embeddings of the question tokens, min-max normalised over the image as in the released code.
When a DivPrune or CDPruner selection takes tokens in the pruner's order, it takes the next token of its greedy sequence.
DART is the released selection at the second decoder layer of a dense pass.
VisionZip is the released code with its merging of contextual tokens, which we applied to the DeepStack rows in the same way.
Random selection draws a permutation seeded per question.

A reserve gives a quarter of the budget, rounded, to one set of tokens, and the pruner fills the rest in its own order.
The reader reserve takes the top Eq.~3 readers of $M$ outside $M$, highest-scored first, under the model's frozen rule (Tab.~2 of the paper), which keeps \sqKq readers per image.
The own-token reserve takes the tokens of $M$ in the pruner's order.
The nearest reserve takes the tokens outside $M$ nearest to it in Chebyshev distance on the token grid, and the pruner's order breaks ties.
Under DART the reserved tokens leave DART's pool, so they are neither pivots nor picks, and DART selects the remaining tokens.
Under VisionZip a reserve takes its quarter from the dominant tokens, and merging runs over the remaining tokens.
Intervals are 95\% percentile bootstrap intervals with \sqBoot resamples of images, paired for every difference.
We count the readers as beating the own tokens when the interval of readers $-$ own lies above zero, as matching them when it contains zero and as trailing them when it lies below zero.

At \sqBudLo\% the reader reserve raised accuracy under all six selections, by \sqGainLo to \sqGainHi points, with every interval above zero (\cref{tab:s-prune-r4-q8}).
The readers beat the own tokens under FastV, CDPruner and DART, matched them under VisionZip and random selection, and trailed them under DivPrune.
DivPrune's base selection already keeps \sqDivQ times random selection's share of the readers.
No readers $-$ own difference exceeded \sqRoMax points in size.
The nearest reserve raised accuracy under none of the six selections, and under VisionZip it lowered accuracy by \sqVzRing points \sqVzRingCI.
FastV keeps \sqFvShare\% of the readers and VisionZip \sqVzShare\%, whereas random selection keeps \sqRdShare\%.

\begin{table}[!htbp]
\centering\footnotesize\setlength{\tabcolsep}{3.5pt}
\begin{tabular}{@{}lrrrrcccr@{}}
\toprule
& \multicolumn{4}{c}{reserve} & & & & readers \\
\cmidrule(lr){2-5}
pruner & none & readers & own & nearest & readers $-$ none & nearest $-$ none & readers $-$ own & kept (\%) \\
\midrule
FastV & 46.5 & 58.3 & 56.0 & 46.1 & 11.8 {\scriptsize [10.6, 13.1]} & $-$0.3 {\scriptsize [$-$1.1, 0.5]} & 2.3 {\scriptsize [1.2, 3.5]} & 8.0 \\  %
CDPruner & 48.6 & 59.0 & 57.0 & 48.4 & 10.5 {\scriptsize [9.2, 11.7]} & $-$0.3 {\scriptsize [$-$1.3, 0.6]} & 2.0 {\scriptsize [0.9, 3.2]} & 11.3 \\  %
DivPrune & 61.5 & 64.9 & 66.8 & 60.8 & 3.4 {\scriptsize [2.4, 4.5]} & $-$0.7 {\scriptsize [$-$1.6, 0.1]} & $-$1.9 {\scriptsize [$-$2.9, $-$1.0]} & 13.7 \\  %
DART & 42.4 & 54.9 & 53.0 & 42.1 & 12.5 {\scriptsize [11.3, 13.7]} & $-$0.3 {\scriptsize [$-$1.3, 0.7]} & 1.8 {\scriptsize [0.6, 3.1]} & 15.7 \\  %
VisionZip & 55.3 & 59.6 & 59.1 & 51.0 & 4.3 {\scriptsize [3.2, 5.6]} & $-$4.3 {\scriptsize [$-$5.3, $-$3.3]} & 0.5 {\scriptsize [$-$0.7, 1.6]} & 6.1 \\  %
random & 47.4 & 57.0 & 56.9 & 47.3 & 9.6 {\scriptsize [8.4, 10.7]} & $-$0.2 {\scriptsize [$-$1.0, 0.6]} & 0.2 {\scriptsize [$-$1.0, 1.3]} & 10.9 \\  %
 
\bottomrule
\end{tabular}
\caption{\textbf{Reserves under six selections on Qwen3-VL-8B.} TextVQA accuracy (points) on all \sqN validation questions at \sqBudLo\% of the image tokens, with no reserve or a quarter reserved for readers, own tokens or nearest tokens outside $M$. Readers kept is the percentage of the \sqKq readers in the selection without a reserve. Paired differences have 95\% intervals over images, and all tokens give \sqDense.}
\label{tab:s-prune-r4-q8}
\end{table}

At twice the budget, \sqBudMid\% of the image tokens, the reader reserve still raised FastV and CDPruner with intervals above zero, whereas it changed DivPrune by \sqTtDiv points \sqTtDivCI (\cref{tab:s-prune-r4-tt}).
DivPrune's own selection at this budget already keeps \sqTtDivShare\% of the readers, against \sqTtRdShare\% for random selection.

\begin{table}[!htbp]
\centering\footnotesize\setlength{\tabcolsep}{4pt}
\begin{tabular}{@{}lrrrccr@{}}
\toprule
& \multicolumn{3}{c}{reserve} & & & readers \\
\cmidrule(lr){2-4}
pruner & none & readers & nearest & readers $-$ none & nearest $-$ none & kept (\%) \\
\midrule
FastV & 63.9 & 71.8 & 63.1 & 7.9 {\scriptsize [6.8, 9.0]} & $-$0.8 {\scriptsize [$-$1.5, 0.0]} & 18.1 \\  %
CDPruner & 65.1 & 71.4 & 65.3 & 6.3 {\scriptsize [5.3, 7.4]} & 0.2 {\scriptsize [$-$0.7, 1.1]} & 23.1 \\  %
DivPrune & 74.0 & 74.6 & 72.8 & 0.6 {\scriptsize [$-$0.2, 1.5]} & $-$1.2 {\scriptsize [$-$1.9, $-$0.5]} & 25.3 \\  %
 
\bottomrule
\end{tabular}
\caption{\textbf{Reserves at \sqBudMid\% of the image tokens.} The gain of the reader reserve shrinks as the pruner's own selection keeps more readers. TextVQA accuracy (points) of Qwen3-VL-8B on all \sqN validation questions, with paired differences and 95\% intervals over images. Random selection keeps \sqTtRdShare\% of the readers at this budget.}
\label{tab:s-prune-r4-tt}
\end{table}

On Qwen3.5-9B, a second model whose encoder copies the word, we ran DivPrune and CDPruner at \sqBudLo\% on the same \sqNineN questions.
We used the readers of its own frozen rule (\sqKnine per image) with the base, reader and nearest reserves.
We ran the own-token reserve on \sqNineOwnN of these questions (\sqNineOwnImg images) and paired its differences on them.
The reader reserve raised both pruners and matched the own tokens under both, although these two pruners already keep up to \sqNineRatio times random selection's share of the readers (\sqNineRdShare\%).
The nearest reserve lowered both (\cref{tab:s-prune-r4-q9}).

\begin{table}[!htbp]
\centering\footnotesize\setlength{\tabcolsep}{3.5pt}
\begin{tabular}{@{}lrrrccccr@{}}
\toprule
& \multicolumn{3}{c}{reserve} & & & & & readers \\
\cmidrule(lr){2-4}
pruner & none & readers & nearest & readers $-$ none & nearest $-$ none & own $-$ none & readers $-$ own & kept (\%) \\
\midrule
DivPrune & 68.4 & 69.8 & 67.4 & 1.5 {\scriptsize [0.5, 2.4]} & $-$0.9 {\scriptsize [$-$1.7, $-$0.2]} & 1.8 {\scriptsize [1.1, 2.5]} & $-$0.3 {\scriptsize [$-$1.2, 0.6]} & 18.3 \\  %
CDPruner & 64.4 & 66.7 & 63.3 & 2.3 {\scriptsize [1.3, 3.3]} & $-$1.1 {\scriptsize [$-$1.9, $-$0.2]} & 3.4 {\scriptsize [2.6, 4.3]} & $-$1.1 {\scriptsize [$-$2.1, 0.0]} & 18.9 \\  %
 
\bottomrule
\end{tabular}
\caption{\textbf{Reserves on Qwen3.5-9B.} The reader reserve raises DivPrune and CDPruner about as much as the own tokens. TextVQA accuracy (points) at \sqBudLo\% of the image tokens on \sqNineN validation questions, with paired differences and 95\% intervals over images. The own-token columns cover \sqNineOwnN of these questions. All tokens give \sqNineDense.}
\label{tab:s-prune-r4-q9}
\end{table}

The Rosetta boxes come with TextVQA, so we also took $M$ from a text detector that sees only the image.
We used the word boxes that the DBNet detector of docTR, with a ResNet-50 backbone and its released weights, finds at its default input size, one image per call.
These boxes define $M$ for both the readers and the own tokens, and the \sqDetNoBox questions whose image has no docTR box keep the base selection.
docTR found a box on \sqDetImg of the \sqImgN images, against \sqRosImg for Rosetta, with a median of \sqDetMed words per image against \sqRosMed.
On the token grid the union of its boxes agrees with Rosetta's at recall \sqRecall and precision \sqPrec.
Of the \sqLocN questions whose answer is a Rosetta word, \sqTouch\% have that word touched by a docTR box and \sqHalf\% have it at least half covered.
We ran FastV, CDPruner and DivPrune at \sqBudLo\% with the base, reader and own-token reserves on all \sqN questions.
We then compared each gain with the gain from Rosetta boxes, computed with the same code on the same questions.
With docTR boxes the reader reserve kept \sqDetShareLo to \sqDetShareHi\% of its Rosetta gain (\cref{tab:s-prune-r4-det}).
With these boxes the readers also beat the own tokens under FastV and CDPruner and matched them under DivPrune.
We timed each docTR call from the image array to the boxes, with its pre- and post-processing, over \sqDetTimedN images after \sqDetWarm warm-up images.
The median call took \sqDetMsH{}\,ms (90th percentile \sqDetPninetyH{}\,ms) on one H100 with \sqDetThreads CPU threads and \sqDetMsF{}\,ms (\sqDetPninetyF{}\,ms) on one RTX 5090.

\begin{table}[!htbp]
\centering\footnotesize\setlength{\tabcolsep}{3.5pt}
\begin{tabular}{@{}lrrrcrrcrc@{}}
\toprule
& \multicolumn{3}{c}{docTR reserve} & \multicolumn{3}{c}{readers $-$ none} & \multicolumn{2}{c}{own $-$ none} & \\
\cmidrule(lr){2-4}\cmidrule(lr){5-7}\cmidrule(lr){8-9}
pruner & none & readers & own & docTR & Rosetta & \% kept & docTR & \% kept & readers $-$ own \\
\midrule
FastV & 46.5 & 57.1 & 54.2 & 10.6 {\scriptsize [9.3, 11.9]} & 11.8 & 90 & 7.7 {\scriptsize [6.7, 8.7]} & 82 & 2.9 {\scriptsize [1.9, 4.1]} \\  %
CDPruner & 48.6 & 57.3 & 55.9 & 8.7 {\scriptsize [7.5, 10.0]} & 10.5 & 83 & 7.3 {\scriptsize [6.2, 8.4]} & 89 & 1.4 {\scriptsize [0.3, 2.6]} \\  %
DivPrune & 61.6 & 64.2 & 64.9 & 2.6 {\scriptsize [1.6, 3.6]} & 3.4 & 77 & 3.4 {\scriptsize [2.5, 4.2]} & 88 & $-$0.8 {\scriptsize [$-$1.8, 0.2]} \\  %
 
\bottomrule
\end{tabular}
\caption{\textbf{Reserves with docTR word boxes.} The reader reserve keeps most of the gain it gives with the Rosetta boxes. TextVQA accuracy (points) of Qwen3-VL-8B at \sqBudLo\% on all \sqN validation questions, with paired differences and 95\% intervals over images. The percentage kept is the docTR gain over the Rosetta gain on the same questions.}
\label{tab:s-prune-r4-det}
\end{table}

To test whether the readers and the own tokens carry different information, we also split the reserve between them.
The combined reserve gives an eighth of the budget, rounded, to the own tokens in the pruner's order and an eighth to the top readers, and the pruner fills the rest.
At \sqBudLo\% it scored within \sqCbMeanMax points of the mean of the two single reserves under FastV, CDPruner and DivPrune, with every interval containing zero.
It never exceeded the better single reserve (\cref{tab:s-prune-r4-combo}), which suggests that the two reserves carry the same information.

\begin{table}[!htbp]
\centering\footnotesize\setlength{\tabcolsep}{4pt}
\begin{tabular}{@{}lrrrrccc@{}}
\toprule
& \multicolumn{4}{c}{reserve} & & combined $-$ & combined $-$ \\
\cmidrule(lr){2-5}
pruner & none & readers & own & combined & combined $-$ none & mean of two & better of two \\
\midrule
FastV & 46.5 & 58.3 & 55.9 & 57.3 & 10.8 {\scriptsize [9.7, 11.9]} & 0.2 {\scriptsize [$-$0.5, 0.9]} & $-$1.0 {\scriptsize [$-$1.9, $-$0.1]} \\  %
CDPruner & 48.6 & 59.0 & 57.0 & 58.3 & 9.8 {\scriptsize [8.6, 11.0]} & 0.3 {\scriptsize [$-$0.4, 1.1]} & $-$0.7 {\scriptsize [$-$1.6, 0.2]} \\  %
DivPrune & 61.5 & 64.9 & 66.8 & 65.5 & 3.9 {\scriptsize [3.0, 4.8]} & $-$0.4 {\scriptsize [$-$1.1, 0.3]} & $-$1.4 {\scriptsize [$-$2.2, $-$0.5]} \\  %
 
\bottomrule
\end{tabular}
\caption{\textbf{Reserve split between own tokens and readers.} The combined reserve scores at the mean of the two single reserves. TextVQA accuracy (points) of Qwen3-VL-8B at \sqBudLo\% on all \sqN validation questions, with paired differences and 95\% intervals over images. The better of two is the reader reserve under FastV and CDPruner and the own-token reserve under DivPrune.}
\label{tab:s-prune-r4-combo}
\end{table}

The readers need the encoder's attention in the frozen rule's blocks, so we timed what recording it costs.
We ran Qwen3-VL-8B on \sqTRows TextVQA validation questions on one H100 and report medians over the \sqTImg of their images that have a Rosetta box.
The encoder pass took \sqTEnc{}\,ms, and \sqTEncCap{}\,ms when it also recorded the attention of the frozen rule's blocks, with a median recording cost of \sqTCap{}\,ms per image.
The Eq.~3 score took \sqTScore{}\,ms, so the readers added \sqTOver{}\,ms per image.
For comparison, the prefill with all image tokens took \sqTPrefill{}\,ms and a greedy answer with all image tokens \sqTGen{}\,ms.

To cover more budgets and models, we pruned the first \sqPrN questions in file order at \suPrBudLo, \suPrBudMid and \suPrBudHi\% of the image tokens.
The models are Qwen3-VL-8B, with \suPrQvImg image tokens on average and \suPrQvBox of them in $M$, and PaliGemma-2-3B at its fixed resolution, with \suPrPgImg image tokens and \suPrPgBox in $M$.
The third is InternVL3.5-8B with a single \ivTile-pixel tile of \ivTokens tokens, and each model uses its own frozen rule.
With no token removed, our pipeline matched the stock generation on the first \suPrQvLiveN questions with identical answer strings.
Accuracy was \suPrQvLiveHarness against \suPrQvLiveStock on Qwen3-VL-8B and \suPrPgLiveHarness against \suPrPgLiveStock on PaliGemma-2-3B.
In these runs the FastV-style ranking is the FastV ranking above.
The VisionZip-style selection ranks tokens by the attention they receive in the last encoder block, averaged over queries, heads and merged patches, without merging.
The reader reserve raised the FastV-style selection on PaliGemma-2-3B by \sqPgFvGain points at \suPrBudLo\% (\cref{tab:s-prune-r4-r3}).
On InternVL3.5-8B, however, whose encoder does not copy, it changed the FastV-style selection by \suIvFvLo to \suIvFvHi points.
The FastV-style and VisionZip-style selections keep at most the share of the readers that random selection keeps, on Qwen3-VL-8B and PaliGemma-2-3B and at every budget (\cref{tab:s-prune-r4-keep}).

\begin{table}[!htbp]
\centering\footnotesize\setlength{\tabcolsep}{3.5pt}
\begin{tabular}{@{}llccccccccc@{}}
\toprule
& & \multicolumn{3}{c}{\suPrBudLo\%} & \multicolumn{3}{c}{\suPrBudMid\%} & \multicolumn{3}{c}{\suPrBudHi\%} \\
\cmidrule(lr){3-5}\cmidrule(lr){6-8}\cmidrule(lr){9-11}
model & pruner & base & reserve & gain & base & reserve & gain & base & reserve & gain \\
\midrule
PaliGemma-2-3B & FastV-style & 47.2 & 51.2 & 4.0 {\scriptsize [1.9, 6.2]} & 60.0 & 63.4 & 3.4 {\scriptsize [1.6, 5.3]} & 68.4 & 68.4 & 0.1 {\scriptsize [$-$1.4, 1.5]} \\
 & random & 47.0 & 51.1 & 4.0 {\scriptsize [2.0, 6.0]} & 58.0 & 58.5 & 0.6 {\scriptsize [$-$1.3, 2.4]} & 63.9 & 63.8 & 0.0 {\scriptsize [$-$1.6, 1.5]} \\
\addlinespace[2pt]
InternVL3.5-8B & FastV-style & 39.2 & 38.9 & $-$0.3 {\scriptsize [$-$2.2, 1.5]} & 51.9 & 50.9 & $-$1.1 {\scriptsize [$-$2.9, 0.7]} & 58.9 & 56.4 & $-$2.6 {\scriptsize [$-$4.1, $-$1.1]} \\
 
\bottomrule
\end{tabular}
\caption{\textbf{Reader reserve on PaliGemma-2-3B and InternVL3.5-8B.} The reserve raises FastV-style pruning on PaliGemma-2-3B, whose encoder copies the word, whereas it does not raise it on InternVL3.5-8B, whose encoder does not copy. TextVQA accuracy (points) on the first \sqPrN validation questions, with paired gains and 95\% intervals. All tokens give \suPrPgDense on PaliGemma-2-3B and \suIvDense on InternVL3.5-8B.}
\label{tab:s-prune-r4-r3}
\end{table}

\begin{table}[!htbp]
\centering\footnotesize\setlength{\tabcolsep}{4pt}
\begin{tabular}{@{}llccc@{}}
\toprule
model & pruner & \suPrBudLo\% & \suPrBudMid\% & \suPrBudHi\% \\
\midrule
Qwen3-VL-8B & FastV-style & 7.8 & 17.7 & 27.8 \\
 & VisionZip-style & 5.7 & 13.0 & 22.8 \\
 & random & 11.0 & 22.0 & 32.8 \\
\addlinespace[2pt]
PaliGemma-2-3B & FastV-style & 8.0 & 17.6 & 28.0 \\
 & VisionZip-style & 9.0 & 19.5 & 30.3 \\
 & random & 11.0 & 21.9 & 33.0 \\
 
\bottomrule
\end{tabular}
\caption{\textbf{Readers kept by each selection.} Percentage of the readers that each pruner's own selection keeps on the first \sqPrN TextVQA validation questions, at each budget as a percentage of the image tokens kept. The FastV-style and VisionZip-style selections keep fewer readers than random selection on both models and at every budget.}
\label{tab:s-prune-r4-keep}
\end{table}

The converse of a reserve forces readers out of a selection, and we compared its cost with that of forcing out as many random tokens.
At \suPrBudMid\% on the first \sqPrN questions we fixed the number of tokens forced out at \suFixK.
We first topped each selection up to exactly \suFixK readers.
The topped-up selection keeps its \suFixK highest-scored readers.
When the selection keeps fewer, it keeps all of them plus the highest-scored readers it did not keep, each added in place of its lowest-ranked token that is not a reader.
From this topped-up selection we forced out either those \suFixK readers or \suFixK random tokens.
The random tokens are drawn, with a seed per question and pruner, from the selection's tokens outside $M$ that are not readers.
Both conditions refill the same slots with the next tokens in the pruner's order that are neither selected nor readers.
Forcing the readers out cost \suFixQvCostLo to \suFixQvCostHi points more than forcing out random tokens on Qwen3-VL-8B and \suFixPgCostLo to \suFixPgCostHi on PaliGemma-2-3B, for every pruner (\cref{tab:s-prune-r4-fix}).
Topping the FastV-style selection up, which added \suFixQvFvAdded readers on average, raised its accuracy on Qwen3-VL-8B by \suFixQvFvTopup points \suFixQvFvTopupCI.
Under random selection we ran the same comparison at every budget.
There we forced out all of the readers that the selection kept, and the control forced out as many random tokens outside $M$ and outside the readers.
Forcing the readers out cost \suRandCostLo to \suRandCostHi points more on both models (\cref{tab:s-prune-r4-rand}).

\begin{table}[!htbp]
\centering\footnotesize\setlength{\tabcolsep}{4pt}
\begin{tabular}{@{}llccccccc@{}}
\toprule
& & readers & & \multicolumn{2}{c}{topped up} & \multicolumn{3}{c}{\suFixK forced out} \\
\cmidrule(lr){5-6}\cmidrule(lr){7-9}
model & pruner & kept & base & accuracy & gain & readers & random & readers $-$ random \\
\midrule
Qwen3-VL-8B & FastV-style & 8.5 & 64.2 & 68.6 & 4.3 {\scriptsize [2.5, 6.2]} & 63.3 & 70.4 & $-$7.1 {\scriptsize [$-$9.1, $-$5.2]} \\
 & VisionZip-style & 6.3 & 75.1 & 76.4 & 1.3 {\scriptsize [$-$0.1, 2.8]} & 74.4 & 77.9 & $-$3.5 {\scriptsize [$-$5.2, $-$1.8]} \\
 & random & 10.5 & 64.2 & 68.0 & 3.9 {\scriptsize [2.3, 5.5]} & 57.9 & 68.9 & $-$11.0 {\scriptsize [$-$13.4, $-$8.7]} \\
\addlinespace[2pt]
PaliGemma-2-3B & FastV-style & 16.9 & 60.2 & 60.7 & 0.5 {\scriptsize [$-$0.4, 1.3]} & 59.5 & 61.8 & $-$2.3 {\scriptsize [$-$3.6, $-$1.0]} \\
 & VisionZip-style & 18.7 & 72.3 & 72.2 & $-$0.1 {\scriptsize [$-$0.6, 0.4]} & 72.5 & 73.8 & $-$1.4 {\scriptsize [$-$2.4, $-$0.4]} \\
 & random & 21.1 & 58.2 & 58.1 & 0.0 {\scriptsize [$-$0.3, 0.2]} & 54.8 & 59.5 & $-$4.8 {\scriptsize [$-$6.5, $-$3.1]} \\
 
\bottomrule
\end{tabular}
\caption{\textbf{Readers forced out at a fixed count.} TextVQA accuracy (points) at \suPrBudMid\% of the image tokens for the pruner's own selection (base), that selection topped up to \suFixK readers, and the topped-up selection with those readers or \suFixK random tokens forced out. Readers kept is the mean count in the base selection. Differences are paired, with 95\% intervals, over the \suFixNq of the first \sqPrN questions that have an OCR box.}
\label{tab:s-prune-r4-fix}
\end{table}

\begin{table}[!htbp]
\centering\footnotesize\setlength{\tabcolsep}{3pt}
\begin{tabular}{@{}lcccc@{\hspace{12pt}}cccc@{\hspace{12pt}}cccc@{}}
\toprule
& \multicolumn{4}{c}{\suPrBudLo\%} & \multicolumn{4}{c}{\suPrBudMid\%} & \multicolumn{4}{c}{\suPrBudHi\%} \\
\cmidrule(lr){2-5}\cmidrule(lr){6-9}\cmidrule(lr){10-13}
model & out & readers & random & difference & out & readers & random & difference & out & readers & random & difference \\
\midrule
Qwen3-VL-8B & 5.3 & 42.7 & 48.8 & $-$6.1 {\scriptsize [$-$8.1, $-$4.1]} & 10.5 & 58.4 & 65.2 & $-$6.8 {\scriptsize [$-$8.7, $-$4.9]} & 15.7 & 68.4 & 73.1 & $-$4.7 {\scriptsize [$-$6.5, $-$3.1]} \\
PaliGemma-2-3B & 10.6 & 43.0 & 48.2 & $-$5.2 {\scriptsize [$-$7.0, $-$3.5]} & 21.1 & 54.5 & 59.9 & $-$5.4 {\scriptsize [$-$7.1, $-$3.9]} & 31.7 & 60.4 & 64.9 & $-$4.4 {\scriptsize [$-$6.1, $-$2.9]} \\
 
\bottomrule
\end{tabular}
\caption{\textbf{Readers forced out of random selection.} Out is the mean number of readers that random selection kept, all of them forced out. Readers and random give TextVQA accuracy (points) on the first \sqPrN validation questions after those readers or as many random tokens outside $M$ and the readers are forced out, with paired differences and 95\% intervals.}
\label{tab:s-prune-r4-rand}
\end{table}

DocVQA pages contain many word boxes, so on DocVQA we scored each box as its own region and shared the reserve among the boxes.
We pruned Qwen3-VL-8B on the first \suDvN questions of the DocVQA validation set in file order, scored by ANLS, with the word boxes of the dataset's OCR as the text regions.
Each OCR word box is scored alone with Eq.~3 as the region, outside all boxes.
The per-word reserve fills the same quarter of the budget round-robin across the boxes, the top reader of each box first, then the second, and so on, skipping duplicates.
The pruner fills the rest in its own order.
The reserve raised the FastV-style selection's ANLS by \suDvFvGainLo points at \suPrBudLo\% and by \suDvFvGainMid points at \suPrBudMid\% (\cref{tab:s-prune-r4-docvqa}).
With all image tokens its ANLS is \suDvDense.

\begin{table}[!htbp]
\centering\footnotesize\setlength{\tabcolsep}{4pt}
\begin{tabular}{@{}llccc@{}}
\toprule
pruner & budget & base & per-word reserve & gain \\
\midrule
FastV-style & 11\% & 24.7 & 30.3 & 5.7 {\scriptsize [2.4, 8.9]} \\
 & 22\% & 40.5 & 48.7 & 8.2 {\scriptsize [4.6, 11.9]} \\
 & 33\% & 55.1 & 58.6 & 3.5 {\scriptsize [0.1, 6.9]} \\
\addlinespace[2pt]
random & 11\% & 26.1 & 31.5 & 5.4 {\scriptsize [2.2, 8.7]} \\
 & 22\% & 45.9 & 46.2 & 0.3 {\scriptsize [$-$3.2, 3.6]} \\
 & 33\% & 59.2 & 60.3 & 1.1 {\scriptsize [$-$2.1, 4.4]} \\
 
\bottomrule
\end{tabular}
\caption{\textbf{Per-word reader reserve on DocVQA.} The reserve raises the FastV-style selection's ANLS at the two smallest budgets. ANLS (points) of Qwen3-VL-8B on the first \suDvN validation questions for each pruner's own selection and with the per-word reserve, with the paired gain and its 95\% interval. All tokens give \suDvDense.}
\label{tab:s-prune-r4-docvqa}
\end{table}

\Needspace{16\baselineskip}

\setcounter{section}{46}\setcounter{table}{75}\section{Natural Text and Faces}
\label{sec:s-scope}
We applied each model's frozen rule, chosen on printed signs, unchanged to \suScN held-out TextVQA photographs per model, or to \suScFaceImg held-out face images of \suScFacePeople different people.
On TextVQA words the rule closed \suScTvGLo to \suScTvGHi of the four-way gap in all six copying encoders, with no control above \suScTvCtlMax.
On faces it closed \suScFcGLo to \suScFcGHi on the three models of \cref{tab:s-scope}.
On \suScFrN further TextVQA photographs, none of which we had used before, Qwen3-VL-8B's readers brought four-way accuracy to \suScFrRule, the level of \suScFrOcc that occlusion leaves.

We also tested whether the readers carry a natural word's identity from one photograph to another.
In this swap we deleted the tokens of word A on a held-out photograph.
A's readers then took the states of the readers of word B, one of A's options, from a different TextVQA photograph that shows B.
That photograph is resized to the same token grid, and B's reader states fill A's readers in rank order.
On the images where own-token deletion leaves A named, the model then named B on \suSwLo to \suSwHi of them.
Random tokens of the photograph that shows B, placed in A's readers, gave \suSwRandLo to \suSwRandHi.
B's reader states with every other image token deleted as well gave \suSwKeepLo to \suSwKeepHi (\cref{tab:s-scope-swap}).

\begin{table}[!htbp]
\centering\footnotesize\setlength{\tabcolsep}{4.0pt}
\begin{tabular}{@{}lrrcccccccccc@{}}
\toprule
& & & \multicolumn{4}{c}{four-way accuracy} & & & \multicolumn{4}{c}{free-form rate} \\
\cmidrule(lr){4-7}\cmidrule(lr){10-13}
model & $n$ & $k$ & unmod. & own & +readers & occl. & $G$ & ctl. & unmod. & own & +readers & occl. \\
\midrule
\multicolumn{13}{@{}l}{\textit{Words in TextVQA photographs}} \\
Qwen3-VL-8B & 200 & 48 & 0.99 & 0.86 & 0.65 & 0.62 & 0.90 {\scriptsize [0.75, 1.05]} & 0.02 & 0.14 & 0.06 & 0.01 & 0.01 \\
\quad new photographs & 392 & 48 & 0.87 & 0.83 & 0.68 & 0.68 & 1.00 {\scriptsize [0.82, 1.22]} & 0.07 & 0.13 & 0.03 & 0.01 & 0.00 \\
Qwen3.5-9B & 200 & 32 & 0.98 & 0.89 & 0.60 & 0.59 & 0.97 {\scriptsize [0.83, 1.12]} & 0.14 & 0.10 & 0.04 & 0.01 & 0.01 \\
Qwen3.5-27B & 200 & 48 & 0.99 & 0.80 & 0.59 & 0.57 & 0.91 {\scriptsize [0.72, 1.11]} & 0.13 & 0.21 & 0.10 & 0.03 & 0.01 \\
Mistral-24B & 200 & 96 & 0.97 & 0.81 & 0.56 & 0.60 & 1.21 {\scriptsize [1.00, 1.51]} & 0.05 & 0.12 & 0.04 & 0.03 & 0.02 \\
Qwen2.5-VL-7B & 200 & 32 & 0.99 & 0.80 & 0.61 & 0.64 & 1.16 {\scriptsize [0.92, 1.54]} & 0.06 & 0.13 & 0.04 & 0.01 & 0.01 \\
PaliGemma-2-3B & 200 & 96 & 0.91 & 0.79 & 0.46 & 0.47 & 1.05 {\scriptsize [0.93, 1.19]} & 0.13 & 0.12 & 0.04 & 0.01 & 0.01 \\
\addlinespace[2pt]
\multicolumn{13}{@{}l}{\textit{Faces (LFW people on COCO images)}} \\
Qwen3-VL-8B & 200 & 48 & 0.71 & 0.47 & 0.20 & 0.18 & 0.95 {\scriptsize [0.81, 1.08]} & 0.20 & 0.15 & 0.03 & 0.00 & 0.00 \\
Qwen3.5-9B & 200 & 32 & 0.72 & 0.44 & 0.27 & 0.24 & 0.90 {\scriptsize [0.73, 1.05]} & 0.21 & 0.18 & 0.04 & 0.00 & 0.00 \\
PaliGemma-2-3B & 200 & 96 & 0.60 & 0.40 & 0.27 & 0.25 & 0.90 {\scriptsize [0.64, 1.19]} & 0.10 & 0.03 & 0.00 & 0.00 & 0.00 \\
 
\bottomrule
\end{tabular}
\caption{\textbf{Frozen rules on natural text and faces.} Four-way accuracy and free-form rate for the unmodified model, after own-token deletion, after deletion with the rule's $k$ readers and after pixel occlusion. $G$ (Eq.~2 of the paper) is the four-way gap closed, with its 95\% bootstrap interval over images (people for faces). Ctl.\ is the largest $G$ of the nearest tokens, random tokens and a control region's readers at the same $k$.}
\label{tab:s-scope}
\end{table}

\begin{table}[!htbp]
\centering\footnotesize\setlength{\tabcolsep}{4pt}
\begin{tabular}{@{}lcccc@{}}
\toprule
model & images & readers swapped & random B tokens & readers alone, swapped \\
\midrule
Qwen3-VL-8B & 172 & 0.73 {\scriptsize [0.66, 0.80]} & 0.30 {\scriptsize [0.23, 0.37]} & 0.87 {\scriptsize [0.81, 0.91]} \\
Qwen3.5-9B & 175 & 0.66 {\scriptsize [0.59, 0.73]} & 0.23 {\scriptsize [0.17, 0.30]} & 0.80 {\scriptsize [0.74, 0.86]} \\
 
\bottomrule
\end{tabular}
\caption{\textbf{Reader states swapped across photographs.} Among the images on which own-token deletion leaves word A named, the share whose four-way answer becomes B when A's readers take B's reader states from another photograph, random token states of that photograph, or B's reader states with all other image tokens deleted. Intervals are 95\% bootstrap intervals over images.}
\label{tab:s-scope-swap}
\end{table}

\Needspace{20\baselineskip}

\setcounter{section}{47}\setcounter{table}{77}\section{Copying in Pretrained Image Encoders}
\label{sec:s-cause}
We asked whether an image encoder copies a word into reader tokens before any vision-language training, and we read a copy index from the encoder alone.
In each encoder we fixed the word's patches at their calibration mean from the first block of the rule's window to the output.
The mean is taken over \suOpCalibN ADE20K images through the same preprocessing.
We mean-pooled the encoder-output states over \suCiPool reader tokens, which are the top Eq.~3 tokens outside the word in that window, and over as many seeded random tokens outside the word.
For encoders that do not merge patches, the pool covers the image area of \suCiPool Qwen3-VL merged tokens, which is \suCiPatchMean patches on average with 14-pixel patches and \suCiPatchSixteen with 16-pixel patches.
A ridge probe trained on each pool identifies the word among its four options, with five folds grouped by image and its regularisation chosen once per encoder.
The copy index is $(a_{\text{readers}} - a_{\text{random}})/\nwPmDen$.
It vanishes when readers and random tokens name the word equally often and equals unity when readers name every word and random tokens are at chance.

Each pretrained encoder sees the pixels that its tuned tower sees.
SigLIP So400m/14 runs at the input size of the PaliGemma-2 tower, with its position grid interpolated bicubically.
SigLIP-2 So400m/16 runs at the size that the Qwen3-VL-8B processor gives each image, with its position grid interpolated bicubically and the word cells set to Qwen's merged cells.
InternViT-300M and the InternVL3.5-8B tower both run at their native input size, and each pair uses the frozen window of its tuned model.
We chose the pool size of \suCiPool reader tokens on the three tuned towers (PaliGemma-2, Qwen3-VL-8B, InternVL3.5-8B) before we ran any standalone encoder.
The check registered with this choice passed, since the smaller of the two copying towers' indices exceeds that of InternVL3.5-8B by \suCiSep.
All images are \suCiN held-out signs.

Every pretrained encoder copies the word at least as strongly as the tower tuned from it, and every paired interval of the difference lies above zero (\cref{tab:s-cause}).
We also started fixing the word's patches at each block from \suHcSLo to \suHcSHi (\cref{tab:s-cause-depth}).
The index stays below \suHcThr when the fixing starts at block \suHcSgLo or earlier in SigLIP and PaliGemma-2 and at block \suHcSgTwoLo or earlier in SigLIP-2 and Qwen3-VL-8B.
It reaches \suHcAtWinLo to \suHcAtWinHi at block \suHcWin.
In each pair, therefore, the copy forms over the same blocks before and after vision-language training.

We also probed InternVL3.5-8B after its projector, on the language model's input states of the frozen rule's \suEdK reader tokens.
On \suEdN held-out signs this probe identifies the word at a normalised accuracy of \suEdPost \suEdPostCI, against \suEdPostRand for as many random tokens and \suEdPre for the same tokens before the projector.

\begin{table}[!htbp]
\centering\footnotesize\setlength{\tabcolsep}{4pt}
\begin{tabular}{@{}lclcc@{}}
\toprule
pretrained encoder & copy index & tuned tower & copy index & pretrained $-$ tuned \\
\midrule
SigLIP So400m/14 & 0.82 {\scriptsize [0.77, 0.86]} & PaliGemma-2-3B & 0.74 {\scriptsize [0.69, 0.78]} & 0.08 {\scriptsize [0.02, 0.14]} \\
SigLIP-2 So400m/16 & 0.70 {\scriptsize [0.65, 0.74]} & Qwen3-VL-8B & 0.58 {\scriptsize [0.52, 0.63]} & 0.12 {\scriptsize [0.05, 0.19]} \\
InternViT-300M & 0.15 {\scriptsize [0.09, 0.20]} & InternVL3.5-8B & 0.05 {\scriptsize [0.00, 0.10]} & 0.10 {\scriptsize [0.02, 0.17]} \\
 
\bottomrule
\end{tabular}
\caption{\textbf{Copy index of pretrained and tuned encoders.} Copy index of each pretrained encoder and of the vision-language tower initialised from it, at matched input pixels on the \suCiN held-out signs, with 95\% bootstrap intervals over images and the paired difference with its interval. Every pretrained encoder copies at least as strongly as its tuned tower.}
\label{tab:s-cause}
\end{table}

\begin{table}[!htbp]
\centering\footnotesize\setlength{\tabcolsep}{4.0pt}
\begin{tabular}{@{}lccccccccccccccccc@{}}
\toprule
$s$ & 10 & 11 & 12 & 13 & 14 & 15 & 16 & 17 & 18 & 19 & 20 & 21 & 22 & 23 & 24 & 25 & 26 \\
\midrule
SigLIP So400m/14 & $-$0.01 & $-$0.02 & 0.00 & 0.00 & 0.02 & 0.27 & 0.30 & 0.41 & 0.82 & 0.87 & 0.89 & 0.89 & 0.89 & 0.89 & 0.86 & 0.82 & 0.75 \\
PaliGemma-2-3B tower & $-$0.01 & 0.00 & 0.01 & 0.01 & 0.05 & 0.19 & 0.37 & 0.53 & 0.74 & 0.75 & 0.75 & 0.75 & 0.74 & 0.74 & 0.71 & 0.68 & 0.67 \\
SigLIP-2 So400m/16 & 0.01 & 0.03 & 0.02 & 0.06 & 0.05 & 0.25 & 0.12 & 0.39 & 0.70 & 0.75 & 0.81 & 0.81 & 0.83 & 0.83 & 0.84 & 0.80 & 0.71 \\
Qwen3-VL-8B tower & $-$0.02 & $-$0.04 & $-$0.06 & 0.02 & 0.03 & 0.15 & 0.14 & 0.31 & 0.58 & 0.69 & 0.76 & 0.78 & 0.75 & 0.77 & 0.76 & 0.79 & 0.80 \\
 
\bottomrule
\end{tabular}
\caption{\textbf{Copy index by the first fixed block.} Copy index with the word's patches fixed from encoder block $s$ and continuing to the output, on the \suCiN held-out signs. In each pair the copy forms over the same encoder blocks before and after vision-language training.}
\label{tab:s-cause-depth}
\end{table}

\Needspace{16\baselineskip}

\setcounter{section}{49}\setcounter{table}{80}
\Needspace{16\baselineskip}
\section{Probe Margin of CLIP and of the Qwen3.5 and Qwen3.8 Towers}
\label{sec:s-margin}
The probe margin in Tab.~3 of the paper is the copy index of \cref{sec:s-cause}, $(a_{\text{readers}} - a_{\text{random}})/\nwPmDen$.
We computed it as in that section, with a pool of \nwPmK reader tokens and a ridge probe with \nwPmFolds folds grouped by image.
We kept the word's patches fixed from the first block of the scored window to the output.
All margins use the same \nwPmN held-out signs, and their intervals are 95\% bootstrap intervals over images with \nwPmBoot resamples.

We gave CLIP ViT-L/14-336 each image as LLaVA-1.5 does, padded to a square with the fill colour \nwClipFill and resized to \nwClipSide pixels.
All \nwClipTensors of its vision tensors equal those of LLaVA-1.5-7B after conversion to LLaVA's \nwClipBits-bit precision, so its margin is also the margin of LLaVA-1.5's tower.
We read the output of block \nwClipPenBlock, which LLaVA-1.5 passes to its projector, and the output of the last block, \nwClipLastBlock.
Our reader pool covers the image area of \nwPmK Qwen3-VL merged tokens, which is \nwClipK CLIP patches on average.
Because CLIP has no tuned pair and no frozen rule of its own, we scored every \nwWin-block window of \cref{tab:s-margin-depth} and report the largest margin.
That margin was \nwClipPenMax \nwClipPenMaxCI at the projector input, for the window over blocks \nwClipPenWinLo--\nwClipPenWinHi, and \nwClipLastMax \nwClipLastMaxCI at the last block (\cref{tab:s-margin}).

The Qwen3.5-9B and Qwen3.8-27B towers share one architecture of \nwQtBlocks blocks.
None of their \nwQtTensors weight tensors is identical, and the median relative $\ell_2$ distance between corresponding tensors is \nwQtRelDiff\%.
We loaded the 27B tower into the 9B model's vision module and read the encoder states before the patch merger, so that both towers run in the same code.
The frozen signs rules of both towers use blocks \nwQtWinLo--\nwQtWinHi, and we read each margin at that window with the tower's own calibration means.
The 9B tower reached \nwQnine \nwQnineCI and the 27B tower \nwQtwo \nwQtwoCI, a paired difference of \nwQdiff \nwQdiffCI.
In \cref{tab:s-margin-depth}, the 9B margin first reaches \nwQthr when the word's patches are fixed from block \nwQonset on, whereas the 27B margin stays at or below \nwQtwoMax at every window.

To find the blocks that make the 9B tower copy, we replaced one block group of the 27B tower (\nwGa, \nwGb or \nwGc) with the 9B tower's blocks.
The swapped tower kept the 27B patch and position embeddings and all other 27B blocks.
In the complementary swap the 9B tower took blocks \nwGb from the 27B tower and kept every other tensor, embeddings included.
For each swapped tower we recomputed the calibration means on \nwSwCalib ADE20K images, and we read every margin at blocks \nwQtWinLo--\nwQtWinHi.
With these means the 27B tower without a swap had a margin of \nwSwNone.
Blocks \nwGb of the 9B tower raised it to \nwSwMid, \nwSwShare\% of the way to the 9B tower's \nwQnine, whereas blocks \nwGa gave \nwSwEarly and blocks \nwGc gave \nwSwLate.
The 9B tower with the 27B tower's blocks \nwGb fell to \nwSwComp.
We therefore attribute the difference between the two towers to blocks \nwGb, the middle third of the encoder.

\begin{table}[!htbp]
\centering\footnotesize\setlength{\tabcolsep}{6pt}
\begin{tabular}{@{}lc@{}}
\toprule
encoder and read-out & probe margin \\
\midrule
\multicolumn{2}{@{}l}{\textit{CLIP ViT-L/14-336, LLaVA-1.5 geometry, best window}} \\
output of block 22 (projector input), blocks 18--22 & 0.25 {\footnotesize [0.20,~0.30]} \\
output of block 23 (last), blocks 18--22 & 0.13 {\footnotesize [0.08,~0.18]} \\
\midrule
\multicolumn{2}{@{}l}{\textit{Qwen towers, blocks 23--27}} \\
Qwen3.5-9B tower & 0.55 {\footnotesize [0.50,~0.61]} \\
Qwen3.8-27B tower & 0.10 {\footnotesize [0.05,~0.15]} \\
9B $-$ 27B, paired & 0.45 {\footnotesize [0.38,~0.52]} \\
\midrule
\multicolumn{2}{@{}l}{\textit{Block-group swaps, blocks 23--27}} \\
27B tower, no swap & 0.10 {\footnotesize [0.05,~0.15]} \\
27B tower with 9B's blocks 0--8 & 0.13 {\footnotesize [0.09,~0.18]} \\
27B tower with 9B's blocks 9--17 & 0.38 {\footnotesize [0.33,~0.43]} \\
27B tower with 9B's blocks 18--26 & 0.02 {\footnotesize [$-$0.03,~0.07]} \\
9B tower with 27B's blocks 9--17 & 0.03 {\footnotesize [$-$0.03,~0.08]} \\
 
\bottomrule
\end{tabular}
\caption{\textbf{Probe margin of CLIP and the Qwen towers.} CLIP ViT-L/14-336 and the Qwen3.8-27B tower copy little, and the 27B tower copies once it takes blocks \nwGb of the Qwen3.5-9B tower. The margin compares \nwPmK readers with as many random tokens on \nwPmN held-out signs, with 95\% bootstrap intervals over images. CLIP rows give the best \nwWin-block window of each output.}
\label{tab:s-margin}
\end{table}

\begin{table}[!htbp]
\centering\footnotesize\setlength{\tabcolsep}{6pt}
\begin{tabular}{@{}lccc@{}}
\toprule
window (blocks) & Qwen3.5-9B tower & Qwen3.8-27B tower & CLIP ViT-L/14-336, block \nwClipPenBlock output \\
\midrule
0--4 & $-$0.01 {\footnotesize [$-$0.06,~0.03]} & $-$0.03 {\footnotesize [$-$0.08,~0.02]} & 0.00 {\footnotesize [$-$0.05,~0.06]} \\
1--5 & $-$0.03 {\footnotesize [$-$0.07,~0.02]} & 0.00 {\footnotesize [$-$0.05,~0.05]} & 0.02 {\footnotesize [$-$0.03,~0.07]} \\
2--6 & 0.00 {\footnotesize [$-$0.05,~0.04]} & 0.02 {\footnotesize [$-$0.03,~0.07]} & $-$0.02 {\footnotesize [$-$0.07,~0.04]} \\
3--7 & 0.01 {\footnotesize [$-$0.03,~0.06]} & $-$0.05 {\footnotesize [$-$0.10,~$-$0.01]} & 0.00 {\footnotesize [$-$0.05,~0.05]} \\
4--8 & 0.01 {\footnotesize [$-$0.04,~0.06]} & 0.07 {\footnotesize [0.01,~0.12]} & $-$0.01 {\footnotesize [$-$0.07,~0.04]} \\
5--9 & 0.02 {\footnotesize [$-$0.03,~0.07]} & 0.02 {\footnotesize [$-$0.03,~0.07]} & $-$0.03 {\footnotesize [$-$0.08,~0.03]} \\
6--10 & 0.02 {\footnotesize [$-$0.03,~0.07]} & 0.00 {\footnotesize [$-$0.05,~0.05]} & $-$0.01 {\footnotesize [$-$0.07,~0.04]} \\
7--11 & 0.02 {\footnotesize [$-$0.03,~0.06]} & 0.00 {\footnotesize [$-$0.05,~0.05]} & 0.02 {\footnotesize [$-$0.03,~0.07]} \\
8--12 & $-$0.02 {\footnotesize [$-$0.07,~0.03]} & 0.00 {\footnotesize [$-$0.05,~0.05]} & $-$0.03 {\footnotesize [$-$0.08,~0.03]} \\
9--13 & $-$0.02 {\footnotesize [$-$0.06,~0.03]} & $-$0.02 {\footnotesize [$-$0.07,~0.03]} & $-$0.01 {\footnotesize [$-$0.06,~0.05]} \\
10--14 & 0.00 {\footnotesize [$-$0.05,~0.05]} & $-$0.01 {\footnotesize [$-$0.06,~0.04]} & 0.03 {\footnotesize [$-$0.02,~0.08]} \\
11--15 & $-$0.03 {\footnotesize [$-$0.08,~0.02]} & $-$0.02 {\footnotesize [$-$0.07,~0.03]} & $-$0.02 {\footnotesize [$-$0.07,~0.03]} \\
12--16 & $-$0.01 {\footnotesize [$-$0.05,~0.04]} & $-$0.01 {\footnotesize [$-$0.06,~0.04]} & 0.01 {\footnotesize [$-$0.04,~0.06]} \\
13--17 & 0.01 {\footnotesize [$-$0.04,~0.06]} & $-$0.04 {\footnotesize [$-$0.09,~0.01]} & 0.00 {\footnotesize [$-$0.04,~0.05]} \\
14--18 & 0.00 {\footnotesize [$-$0.04,~0.05]} & $-$0.05 {\footnotesize [$-$0.10,~$-$0.01]} & 0.06 {\footnotesize [0.01,~0.11]} \\
15--19 & 0.09 {\footnotesize [0.05,~0.15]} & $-$0.02 {\footnotesize [$-$0.07,~0.04]} & 0.08 {\footnotesize [0.04,~0.13]} \\
16--20 & 0.12 {\footnotesize [0.07,~0.17]} & $-$0.02 {\footnotesize [$-$0.07,~0.03]} & 0.10 {\footnotesize [0.05,~0.16]} \\
17--21 & 0.24 {\footnotesize [0.19,~0.30]} & 0.01 {\footnotesize [$-$0.04,~0.06]} & 0.11 {\footnotesize [0.05,~0.16]} \\
18--22 & 0.39 {\footnotesize [0.34,~0.44]} & 0.03 {\footnotesize [$-$0.02,~0.08]} & 0.25 {\footnotesize [0.20,~0.30]} \\
19--23 & 0.41 {\footnotesize [0.36,~0.47]} & 0.04 {\footnotesize [$-$0.01,~0.09]} & 0.24 {\footnotesize [0.19,~0.29]} \\
20--24 & 0.55 {\footnotesize [0.50,~0.60]} & 0.07 {\footnotesize [0.03,~0.12]} & -- \\
21--25 & 0.56 {\footnotesize [0.51,~0.62]} & 0.05 {\footnotesize [0.00,~0.10]} & -- \\
22--26 & 0.56 {\footnotesize [0.51,~0.61]} & 0.06 {\footnotesize [0.01,~0.11]} & -- \\
23--27 & 0.55 {\footnotesize [0.50,~0.61]} & 0.10 {\footnotesize [0.05,~0.15]} & -- \\
 
\bottomrule
\end{tabular}
\caption{\textbf{Probe margin by encoder window.} The Qwen3.5-9B margin rises when the word's patches are fixed from block \nwQrise or later, whereas the Qwen3.8-27B margin stays low at every window. Rows fix the word's patches from the first block of each \nwWin-block window to the output, on \nwPmN held-out signs with 95\% bootstrap intervals over images. CLIP has \nwClipBlocks blocks.}
\label{tab:s-margin-depth}
\end{table}

\Needspace{16\baselineskip}
\section{Reader Tokens at Twice the Input Resolution}
\label{sec:s-hr}
We rendered the first \nwHrN held-out signs for Qwen3-VL-8B at twice the image side.
We resized the photograph with Lanczos filtering and drew the sign at twice its ink height, padding and position.
We also multiplied the processor's minimum and maximum pixel counts by \nwHrPixMult.
An image then gives \nwHrNb tokens on average, against \nwHrNa at the native size, and the word covers \nwHrOwnTb tokens on average, against \nwHrOwnTa.
The frozen signs rule kept its Eq.~3 score and its blocks \nwHrBlkLo--\nwHrBlkHi.
We scaled its budget with each image's token count as $k = \operatorname{round}(\nwHrKa\, N_{2\times}/N_{1\times})$, so that readers are \nwHrKshareB\% of the image's tokens at both sizes.
At twice the side $k$ runs from \nwHrKbLo to \nwHrKbHi with a mean of \nwHrKb, and the random tokens outside the word use the same $k$.
For the native size we took the results of these \nwHrN signs from the Qwen3-VL-8B evaluation of Tab.~2 of the paper.
To confirm that both sizes use one implementation, we ran the twice-size implementation at the native size on the first \nwHrChkIds of these signs.
It selected the same tokens as that evaluation in all \nwHrChkRows pairs of sign and condition.
It also gave the same four-way answer in \nwHrChkW and the same free-form outcome in \nwHrChkF of them.
Intervals are 95\% bootstrap intervals over images, paired across conditions.

At twice the side, own-token deletion left the word written in free form on \nwHrOwnFb\% more signs than occlusion did, against \nwHrOwnFa\% at the native size.
The four-way retention difference between the two rose from \nwHrOwnRa to \nwHrOwnRb (\cref{tab:s-hr}).
There, readers closed \nwHrGFb of the free-form gap and \nwHrGRb of the four-way gap, whereas random tokens closed \nwHrRandGFb and \nwHrRandGRb.

\begin{table}[!htbp]
\centering\footnotesize\setlength{\tabcolsep}{5pt}
\begin{tabular}{@{}lcccc@{}}
\toprule
& \multicolumn{2}{c}{native size} & \multicolumn{2}{c}{twice the side} \\
\cmidrule(lr){2-3}\cmidrule(l){4-5}
condition & four-way $R$ & free form $F$ & four-way $R$ & free form $F$ \\
\midrule
unmodified & 1.00 {\footnotesize [1.00,~1.00]} & 0.98 {\footnotesize [0.97,~1.00]} & 1.00 {\footnotesize [1.00,~1.00]} & 0.98 {\footnotesize [0.96,~0.99]} \\
own deletion & 0.83 {\footnotesize [0.77,~0.89]} & 0.47 {\footnotesize [0.41,~0.55]} & 0.98 {\footnotesize [0.95,~1.00]} & 0.72 {\footnotesize [0.66,~0.78]} \\
own deletion + readers & 0.04 {\footnotesize [$-$0.05,~0.12]} & 0.00 {\footnotesize [0.00,~0.00]} & 0.18 {\footnotesize [0.09,~0.27]} & 0.01 {\footnotesize [0.00,~0.04]} \\
own deletion + random & 0.78 {\footnotesize [0.71,~0.85]} & 0.39 {\footnotesize [0.32,~0.46]} & 0.98 {\footnotesize [0.95,~1.00]} & 0.70 {\footnotesize [0.64,~0.77]} \\
pixel occlusion & 0.06 {\footnotesize [$-$0.03,~0.15]} & 0.00 {\footnotesize [0.00,~0.00]} & 0.03 {\footnotesize [$-$0.05,~0.11]} & 0.00 {\footnotesize [0.00,~0.00]} \\
\midrule
own $-$ occlusion & 0.77 {\footnotesize [0.69,~0.87]} & 0.47 {\footnotesize [0.41,~0.55]} & 0.95 {\footnotesize [0.86,~1.03]} & 0.72 {\footnotesize [0.66,~0.78]} \\
$G$ of readers & 1.03 {\footnotesize [0.94,~1.12]} & 1.00 {\footnotesize [1.00,~1.00]} & 0.85 {\footnotesize [0.76,~0.93]} & 0.98 {\footnotesize [0.95,~1.00]} \\
$G$ of random & 0.07 {\footnotesize [0.02,~0.12]} & 0.18 {\footnotesize [0.09,~0.27]} & 0.00 {\footnotesize [0.00,~0.00]} & 0.03 {\footnotesize [$-$0.01,~0.07]} \\
\midrule
image tokens $N$, mean & \multicolumn{2}{c}{273.8} & \multicolumn{2}{c}{1{,}099.5} \\
word's own tokens, mean & \multicolumn{2}{c}{32.4} & \multicolumn{2}{c}{104.1} \\
readers $k$, mean & \multicolumn{2}{c}{48} & \multicolumn{2}{c}{192.4} \\
$k/N$ & \multicolumn{2}{c}{0.179} & \multicolumn{2}{c}{0.179} \\
 
\bottomrule
\end{tabular}
\caption{\textbf{Deletion at twice the image side.} At twice the side own-token deletion leaves more of the word, and readers at the same token share still remove it. $R$ is four-way retention, $F$ the free-form writing rate and $G$ the gap closed (paper Eqs.~1 and~2), for Qwen3-VL-8B on \nwHrN held-out signs with 95\% bootstrap intervals over images.}
\label{tab:s-hr}
\end{table}

\Needspace{16\baselineskip}
\section{Reader Tokens at a Second Sign Position}
\label{sec:s-pos}
For four copying encoders, we drew each held-out sign's word in one rectangle at its own position A and again at a position B on the same background.
Position B lies inside the image, does not overlap A and is at least \nwCpCells token cells from A along the horizontal or the vertical axis.
In each model's own token grid the nearest cells of the two boxes were at least \nwCpGapMin cells apart.
Of the first \nwCpBg held-out backgrounds, \nwCpSkip admit no such position, so we used the other \nwCpN.
Each model's frozen signs rule chose $k$ readers on each of the two images, and we report the Jaccard index of the two reader sets.
On image B we deleted the word's own tokens by mean replacement, together with B's readers, A's readers or $k$ random tokens outside the word.
We compared each condition with pixel occlusion of B's cells through $G$ (Eq.~2 of the paper) on four-way naming, with 95\% bootstrap intervals over images.

The two reader sets of a sign had a Jaccard index of \nwCpJacLo to \nwCpJacHi across the four models (\cref{tab:s-pos}).
A's readers closed at most \nwCpBAHi of B's four-way gap, whereas B's own readers closed \nwCpBBLo to \nwCpBBHi and random tokens at most \nwCpRandHi.
The readers therefore move with the sign, and the rule finds them at its new position.

\begin{table}[!htbp]
\centering\footnotesize\setlength{\tabcolsep}{4.0pt}
\begin{tabular}{@{}lcccccccc@{}}
\toprule
& & & & \multicolumn{2}{c}{accuracy at B} & \multicolumn{3}{c}{$G$ at B, own deletion plus} \\
\cmidrule(lr){5-6}\cmidrule(l){7-9}
model & $k$ & gap & Jaccard of A and B & own & occl. & B's readers & A's readers & random \\
\midrule
Qwen3-VL-8B & 48 & 4 & 0.20 {\footnotesize [0.19,~0.21]} & 0.90 & 0.29 & 0.98 {\footnotesize [0.89,~1.07]} & 0.21 {\footnotesize [0.13,~0.30]} & 0.04 {\footnotesize [0.00,~0.09]} \\
Qwen3.5-9B & 32 & 4 & 0.09 {\footnotesize [0.08,~0.10]} & 0.76 & 0.21 & 0.93 {\footnotesize [0.83,~1.02]} & 0.01 {\footnotesize [$-$0.10,~0.10]} & 0.07 {\footnotesize [$-$0.01,~0.16]} \\
Qwen2.5-VL-7B & 32 & 4 & 0.14 {\footnotesize [0.13,~0.15]} & 0.94 & 0.23 & 0.82 {\footnotesize [0.74,~0.89]} & 0.11 {\footnotesize [0.05,~0.16]} & 0.01 {\footnotesize [$-$0.02,~0.03]} \\
PaliGemma-2-3B & 96 & 6 & 0.23 {\footnotesize [0.22,~0.24]} & 0.81 & 0.24 & 0.97 {\footnotesize [0.93,~1.02]} & 0.10 {\footnotesize [0.05,~0.15]} & 0.01 {\footnotesize [0.00,~0.03]} \\
 
\bottomrule
\end{tabular}
\caption{\textbf{Readers at two sign positions.} Readers chosen before the sign moves leave most of the word, whereas readers chosen at its new position remove it. Four-way naming, \nwCpN held-out signs per model, 95\% bootstrap intervals over images. Gap is the smallest box distance in token cells, and accuracy at B follows own-token deletion or pixel occlusion.}
\label{tab:s-pos}
\end{table}

\Needspace{16\baselineskip}
\section{Placement of Reader Tokens}
\label{sec:s-place}
We located the readers of Qwen3-VL-8B's frozen signs rule ($k = \nwRpK$, Eq.~3 score over blocks \nwHrBlkLo--\nwHrBlkHi) on the \nwRpN held-out signs at position A of \cref{sec:s-pos}.
Position B served as a replicate.
A token cell covers \nwRpCell by \nwRpCell pixels of the image at the processor's input size.
We compared each reader with a reference token outside the word and outside the reader set, at the same Chebyshev distance from the box in token cells.
We drew reference tokens without replacement for each sign, and each reference statistic is the mean over \nwRpDraws draws.
For each token we measured whether it shares a token row or column with the box, and the standard deviation of luminance and the mean Sobel gradient magnitude over its patch.
We also measured the percentile of its feature norm at the language-model input among the image's tokens outside the box.
The norms come from a separate forward pass, whose readers matched the sets of the other measurements with a mean Jaccard index of \nwRpJacE.
Each ratio divides, per sign, the median over readers by the reference median, and we report the median of these ratios over signs.
Intervals are percentile bootstrap intervals over signs with \nwRpBoot resamples.

Of the readers, \nwRpRowR\% lay in a token row or column of the box, against \nwRpRowM\% of reference tokens and \nwRpRowAll\% of all tokens outside the box, a ratio of \nwRpRow \nwRpRowCI (\cref{tab:s-place}).
Readers sat on flatter patches, with a median luminance standard deviation of \nwRpLumPxR grey levels against \nwRpLumPxM, a ratio of \nwRpLum \nwRpLumCI, and a Sobel ratio of \nwRpEdge \nwRpEdgeCI.
With reference tokens matched on both distance and row or column membership we obtained ratios of \nwRpLumTwo and \nwRpEdgeTwo, so the flatter patches do not follow from the preference for the box's rows and columns.
The readers' norms at the language-model input had a mean percentile of \nwRpNormR within the image, against \nwRpNormM for reference tokens.
Half of the readers lay within \nwRpDistMed cells of the box and three quarters within \nwRpDistQc.
Position B gave ratios of \nwRpBRow for rows and columns, \nwRpBLum for luminance spread and \nwRpBEdge for Sobel magnitude.

To separate the background from the word, we drew the words of \nwRpThreeN held-out signs (word A), each with a second word (word B), in one shared rectangle at the same position on three backgrounds.
These were the sign's own background and two held-out backgrounds outside those of \cref{sec:s-pos}.
We resized \nwRpResized of the \nwRpOther added backgrounds to the sign's background size, so that the box and the token grid are identical across the six images.
For two reader sets of equal size $k$ with Jaccard index $J$, the shared fraction $|A \cap B|/k$ equals $2J/(1+J)$.
Per sign we averaged it over the sign's three pairs, and intervals use \nwRpSfBoot bootstrap draws over signs.
Across backgrounds, the same word in the same box kept \nwRpSfBgA\% \nwRpSfBgACI of its readers for word A and \nwRpSfBgB\% for word B.
Distance-matched reference sets of the same size shared \nwRpSfNull\% \nwRpSfNullCI across backgrounds.
The other word on the same background kept \nwRpSfWord\% \nwRpSfWordCI (\cref{tab:s-shared}), and on average \nwRpCore readers per sign were common to all three backgrounds.
We conclude that the readers depend on the background around the box and change little with the word.

\begin{table}[!htbp]
\centering\footnotesize\setlength{\tabcolsep}{5pt}
\begin{tabular}{@{}lcccc@{}}
\toprule
statistic & readers & reference & ratio & ratio at B \\
\midrule
in the box's token rows or columns (\%) & 83 & 58 & 1.41 {\footnotesize [1.37,~1.46]} & 1.50 \\
luminance standard deviation, median (grey levels) & 14.3 & 26.4 & 0.62 {\footnotesize [0.56,~0.70]} & 0.71 \\
Sobel magnitude, median & -- & -- & 0.68 {\footnotesize [0.62,~0.74]} & 0.72 \\
luminance standard deviation, percentile in the image & 38 & 51 & -- & -- \\
norm at the language-model input, percentile in the image & 43 & 51 & -- & -- \\
\midrule
\multicolumn{5}{@{}l}{\textit{reference tokens matched on distance and on row or column membership}} \\
luminance standard deviation, median & -- & -- & 0.62 {\footnotesize [0.57,~0.69]} & 0.69 \\
Sobel magnitude, median & -- & -- & 0.67 {\footnotesize [0.62,~0.73]} & 0.72 \\
 
\bottomrule
\end{tabular}
\caption{\textbf{Placement of Qwen3-VL-8B readers.} Readers lie in the box's rows and columns more often than reference tokens at the same distance from the box, on flatter patches and at lower norms. We used \nwRpN held-out signs with 95\% bootstrap intervals over signs, and the last column repeats the ratio at position B.}
\label{tab:s-place}
\end{table}

\begin{table}[!htbp]
\centering\footnotesize\setlength{\tabcolsep}{6pt}
\begin{tabular}{@{}lc@{}}
\toprule
reader sets compared & shared fraction (\%) \\
\midrule
word A, its box, on the other backgrounds & 45 {\footnotesize [43, 46]} \\
word B, the same box, on the other backgrounds & 45 {\footnotesize [44, 47]} \\
the other word, the same box and background & 88 {\footnotesize [87, 89]} \\
distance-matched reference sets, across backgrounds & 27 {\footnotesize [26, 28]} \\
 
\bottomrule
\end{tabular}
\caption{\textbf{Readers shared across backgrounds and words.} The same word in the same box keeps under half of its readers on other backgrounds, whereas another word on the same background keeps most of them. Shared fraction $|A \cap B|/k$ of Qwen3-VL-8B reader sets on \nwRpThreeN held-out signs, each drawn on three backgrounds, with 95\% bootstrap intervals over signs.}
\label{tab:s-shared}
\end{table}

\end{document}